\documentclass[]{youtu} 

\usepackage{mathpazo}
\usepackage{amsmath}
\usepackage{amsthm}
\newtheorem{theorem}{Theorem}
\usepackage{graphicx}
\usepackage{natbib}
\usepackage{algorithm}
\usepackage{algpseudocode}
\usepackage{multirow}
\usepackage{colortbl}
\usepackage{pifont}
\usetikzlibrary{arrows.meta,calc}
\newcommand{\cmark}{\textcolor{youtuBlue}{\ding{51}}}
\newcommand{\xmark}{\textcolor{red!75!black}{\ding{55}}}
\usepackage{xspace}
\usepackage{xurl}
\providecommand{\oursname}{FORGE}
\providecommand{\ourstitle}{Forging Obstacles into Reasoning via Guided Exploration}
\providecommand{\oursexpand}{\textbf{F}orging \textbf{O}bstacles into \textbf{R}easoning via \textbf{G}uided \textbf{E}xploration}

\newcommand{\allfail}{all-incorrect\xspace}

\newcommand{\ours}{\texttt{\oursname}\xspace}
\title{\ourstitle}
\author{
    \rm Shuyang Jiang\textsuperscript{\rm 1,*},
    \rm Wei Liu\textsuperscript{\rm 2,*},
    \rm Peixian Chen\textsuperscript{2},
    \rm Weibo Gu\textsuperscript{\rm 2},
    \rm Xing Sun\textsuperscript{\rm 2},
    \rm Qiang Lin\textsuperscript{\rm 2}, \\
    \rm Ya Zhang\textsuperscript{\rm 3,}$^\dagger$,
    \rm Yanfeng Wang\textsuperscript{\rm 3},
    \rm Yu Wang\textsuperscript{\rm 3,}$^\dagger$
}
\affiliation{ \textsuperscript{\rm 1}\rm Fudan University\quad \textsuperscript{\rm 2}\rm Tencent Youtu Lab\quad \textsuperscript{\rm 3}\rm Shanghai Jiao Tong University}

\correspondence{\{ya\_zhang,yuwangsjtu\}@sjtu.edu.cn}
\sourcecode{https://github.com/pixas/FORGE}
\project{https://pixas.github.io/FORGE}

\begin{document}

\abstract{
Group Relative Policy Optimization (GRPO) loses its learning signal on \allfail groups because every attempt receives the same reward.
Yet $89.1\%$ of the failed prefixes we audited contain enough mathematical progress to identify a concrete intermediate subproblem.
Building on this finding, we propose \ours (\oursexpand), a self-guided reinforcement learning paradigm in which a single policy uses its own failed attempts to recover a learning signal on \allfail problems.
The policy turns the impasses in its failed attempts into intermediate questions without access to reference solutions or target answers, then uses those questions to reattempt the original problem.
Because several attempts can point to the same subproblem, \emph{semantic selection} gives distinct subproblems priority over repeated formulations when choosing groups for solver training.
When verification against the original answer identifies both correct and incorrect retries for a subgoal, the resulting reward contrast trains the solver and rewards the hinter for proposing that subgoal.
In a three-mode softmax model, we show that even one guided success in a mixed group increases the probability of unassisted success on the hard problem to first order under the GRPO update.
In controlled 350-step comparisons from \texttt{Qwen3.5-4B-Base}, \ours outperforms GRPO, DAPO, and reference-guided HATCH and SAGE in both Pass@1 and Pass@32.
The advantage over SAGE extends to \texttt{Qwen3.5-9B-Base}, with gains of 5.17 and 1.60 percentage points, respectively.
Using 19,456 open-source problems and 500 training steps, our 4B model surpasses the official post-trained \texttt{Qwen3.5-4B} by 5.05 percentage points in Pass@1 and 12.18 percentage points in Pass@32 across seven competition, Olympiad, and research-level mathematical benchmarks.
}
\maketitle
\begingroup
\renewcommand{\thefootnote}{*}
\footnotetext{Equal contribution}
\renewcommand{\thefootnote}{\ensuremath{\dagger}}
\footnotetext{Corresponding authors}
\endgroup

\vspace{-.1em}

\section{Introduction}
\label{sec:intro}

Reinforcement learning with verifiable rewards (RLVR) has driven substantial progress in mathematical reasoning for large language models~\citep{jaech2024openai,guo2025deepseekr1,team2025kimi,hu2025openreasonerzero,zeng2025simplerl}.
Group Relative Policy Optimization (GRPO)~\citep{shao2024deepseekmath} and related critic-free policy-gradient methods~\citep{ahmadian2024back,hu2025reinforce++} derive their learning signal by contrasting verified outcomes across rollouts sampled for the same problem.
When every sampled solution is incorrect, however, the group yields zero relative advantage and provides no outcome-based policy gradient.
DAPO~\citep{yu2025dapo} uses dynamic sampling to replace uninformative groups, while experience replay reuses informative past rollouts~\citep{zhan2025exgrpo,jiang2026r3}.
Other methods draw on reference solutions or answers to guide new attempts~\citep{li2025questa,liu2025ghpo,xie2026bha,nath2025guide,chen2025nurl,ding2026hdpo,xia2026hill}, as in HATCH~\citep{wang2026hatch} and SAGE~\citep{liao2026sage}.
This leaves open whether failed attempts themselves provide enough structure to recover the missing signal.

\begin{figure}[t!]
    \centering
    \includegraphics[width=\textwidth]{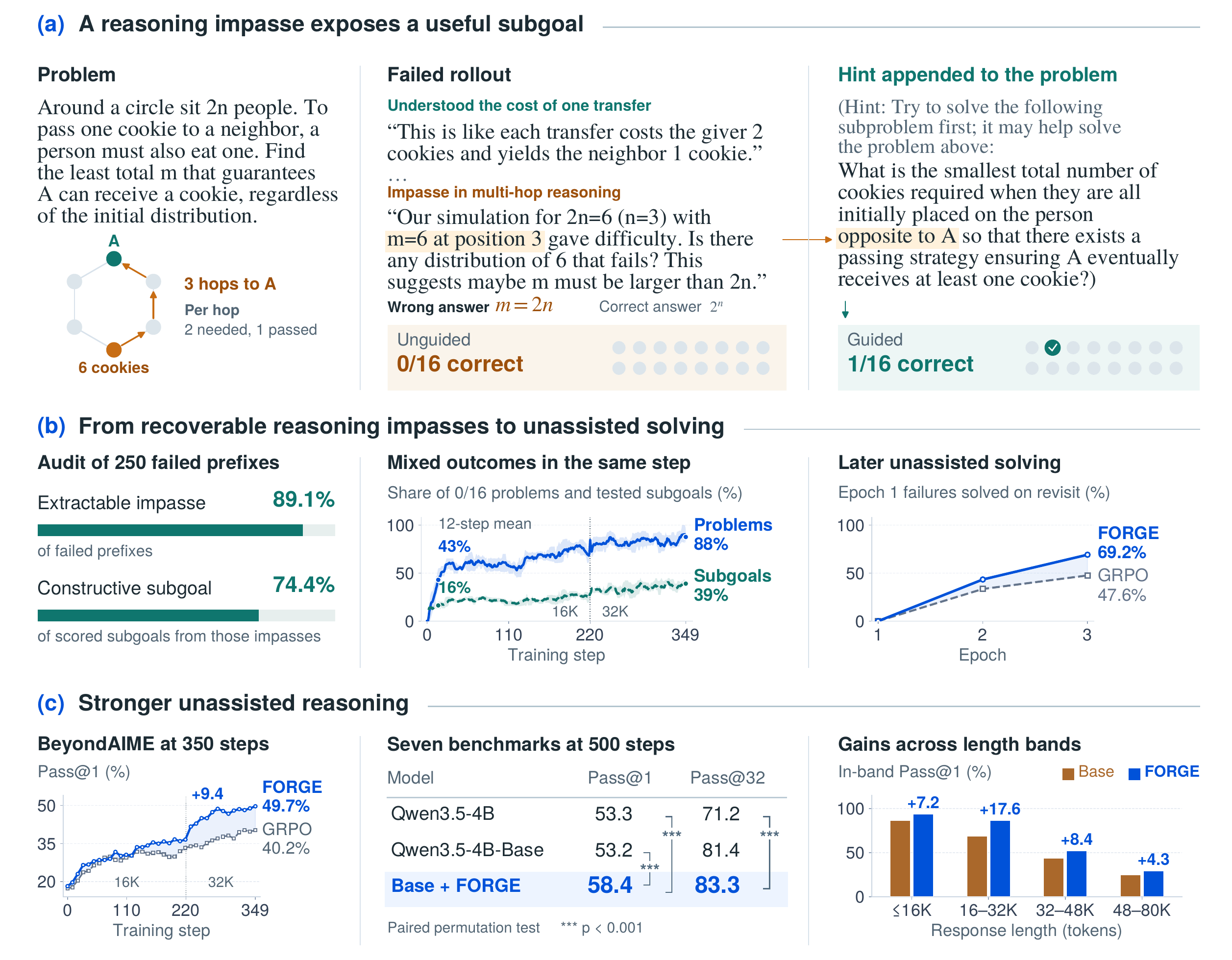}
    \caption{\textbf{\ours turns failed rollouts into learning signals and stronger unassisted reasoning.}
    \textbf{(a)} On a real training failure, \ours extracts a hint without references or the answer.
    \textbf{(b)} 250-prefix blind audit, same-step mixed ($1$--$15/16$) unlocking (by problem and subgoal), and Epoch-1 $0/16$ problems solved later.
    \textbf{(c)} 350-step BeyondAIME (left) and 500-step 7-benchmark results (middle, right; paired permutation, $^{***}p<0.001$).}
    \label{fig:intro-sage-audit}
\end{figure}

All-incorrect does not mean no progress.
Figure~\ref{fig:intro-sage-audit}a illustrates this with a cookie-passing rollout: it correctly accounts for one transfer, yet reaches a reasoning impasse on repeated transfers and answers incorrectly.
An extracted subgoal isolating the opposite-seat configuration yields $1/16$ correct in fresh guided attempts, versus $0/16$ unassisted.
A source-blinded audit of $250$ failed prefixes finds extractable bottlenecks in $\mathbf{89.1\%}$ of the candidate pool and rates $\mathbf{74.4\%}$ of the scored subgoals from those bottlenecks as constructive (Figure~\ref{fig:intro-sage-audit}b).
We therefore view failures in \allfail groups as \emph{recoverable reasoning impasses} whose partial derivations suggest a concrete subproblem to attempt next.

We therefore propose \textbf{\ours} (\oursexpand), a single-policy reinforcement learning loop that turns this recoverable progress into a learning signal using only standard question--answer supervision $(q, a^\star)$ (Figure~\ref{fig:method-overview}).
Through \emph{reference-free subgoal generation} (\S\ref{sec:method-subgoal-generation}), the policy acts as a hinter to extract question-only subgoals from failed prefixes, without access to reference solutions or $a^\star$.
\emph{Semantic selection} (\S\ref{sec:method-guided-generation}) distributes solver rollouts across distinct subgoals, exploring complementary routes past the bottleneck.
An \emph{unlocking reward} (\S\ref{sec:method-reward-design}) credits subgoals that restore mixed-outcome groups, allowing hinter and solver roles to train jointly within the same policy.
The source of this reward contrast matters.
In a three-mode softmax model, training on an easier replacement problem can reduce the probability of solving the original hard problem, while a mixed group with even one guided success increases it to first order (Theorem~\ref{thm:mode-crowding-rescue}).
During training, the share of \allfail problems for which at least one subgoal yields a mixed group in the same step rises from $43\%$ to $88\%$, while the share of tested subgoals yielding mixed groups rises from $16\%$ to $39\%$ (Figure~\ref{fig:intro-sage-audit}b).
By the third epoch, $69.2\%$ ($2,432/3,513$) of Epoch-1 \allfail problems have been solved unassisted upon revisit, compared with $47.6\%$ for GRPO.

Starting from \texttt{Qwen3.5-4B-Base}, we evaluate \ours across seven competition, Olympiad, and research-level mathematical benchmarks (Figure~\ref{fig:intro-sage-audit}c).
Under identical data and context budgets, \ours learns substantially faster than GRPO, surpassing GRPO's 350-step validation accuracy immediately upon entering the 32K stage, and outperforms GRPO, DAPO, and reference-guided HATCH and SAGE at the matched checkpoint~(\S\ref{sec:exp-main-results}).
GRPO$_{256}$ expands failed groups to 256 unassisted attempts and matches the coverage of \ours at 32K, but uses $2.27\times$ as many training GPU hours and trails by $4.17$ percentage points in single-attempt accuracy (Table~\ref{tab:cmp_grpo_oversample}).
The gains over reference-guided SAGE also extend to \texttt{Qwen3.5-9B-Base}, where \ours achieves higher single-attempt accuracy on all seven benchmarks (Table~\ref{tab:larger-model}).
With progressive context scaling at 4B within 20K open-source problems and 500 training steps, \ours reaches $\mathbf{58.4\%}$ Pass@1 and $\mathbf{83.3\%}$ Pass@32, surpassing the official post-trained \texttt{Qwen3.5-4B} in both metrics.
Relative to Base, it significantly improves single-attempt accuracy while preserving broad problem coverage under repeated sampling, with consistent accuracy gains across all response-length intervals from short solutions ($\leq 16\text{K}$) to long-horizon reasoning ($48\text{--}80\text{K}$).

To conclude, our main contributions are three-fold:
\begin{itemize}
    \item \textbf{Recoverable Reasoning Impasses:} Our diagnostic audit shows that failed rollouts frequently reach recoverable intermediate impasses that expose actionable subproblems, providing a basis for learning from \allfail problems.
    \item \textbf{Single-Policy Self-Guided RL:} \ours combines reference-free subgoal generation, semantic selection, and an unlocking reward to jointly train hinter and solver roles from recovered learning signals.
    Our analysis shows how the resulting updates can improve unassisted solving even when only one guided attempt succeeds.
    \item \textbf{Stronger Accuracy and Exploration Breadth:} \ours outperforms controlled RL baselines and the official post-trained model in both single-attempt accuracy and multi-sample coverage, while consistently improving over the base model across all generation-length regimes.
\end{itemize}

\section{Preliminaries}
\label{sec:preliminaries}
\label{sec:training-objective}
\label{sec:grpo}

\paragraph{Group Relative Policy Optimization (GRPO).}
GRPO~\citep{shao2024deepseekmath} adapts proximal policy optimization~\citep{schulman2017proximal} by estimating policy gradients from relative reward differences within a group of sampled responses to the same prompt, eliminating the need for a separate value network~\citep{ahmadian2024back}.
For a math problem $q \sim \mathcal{D}$ paired with a verifiable ground-truth answer $a^\star$, the rollout policy $\pi_{\theta_{\mathrm{old}}}$ samples a group of $G$ responses $\{o_i\}_{i=1}^{G}$, each receiving a binary outcome reward $r_i = r^{\mathrm{solve}}(q,o_i) = \mathbb{I}\!\left(\operatorname{Verify}(o_i, a^\star) = 1\right) \in \{0, 1\}$ with empirical group pass rate $p_{\mathrm{nat}}(q) = \bar{r} = \frac{1}{G}\sum_{j=1}^{G} r_j$.
Under outcome supervision, all tokens $t \in \{1, \dots, |o_i|\}$ in response $o_i$ share the group-normalized advantage
\begin{equation}
    \hat{A}_{i,t} = \frac{r_i-\bar{r}}{\sigma_r+\delta},
    \qquad
    \bar{r} = \frac{1}{G}\sum_{j=1}^{G}r_j,
    \qquad
    \sigma_r = \sqrt{\frac{1}{G}\sum_{j=1}^{G}(r_j-\bar{r})^2},
    \label{eq:grpo-advantage}
\end{equation}
where $\delta>0$ is a small constant for numerical stability.
Let $h_{i,t}=(q,o_{i,<t})$ denote the token context prior to step $t$, and define the token-level importance sampling ratio $\rho_{i,t}(\theta) =
{\pi_\theta(o_{i,t}\mid h_{i,t})} / {\pi_{\theta_{\mathrm{old}}}(o_{i,t}\mid h_{i,t})}.$
GRPO maximizes the token-level clipped surrogate objective
\begin{equation}
    \begin{aligned}
        \mathcal{J}_{\mathrm{GRPO}}(\theta)
        &= \mathbb{E}_{\substack{q\sim\mathcal{D}\\
            \{o_i\}_{i=1}^{G}\sim\pi_{\theta_{\mathrm{old}}}(\cdot\mid q)}}
            \left[\frac{1}{\sum_{i=1}^{G}|o_i|}\sum_{i=1}^{G}
            \sum_{t=1}^{|o_i|}\min\!\left\{\rho_{i,t}(\theta)\hat{A}_{i,t},\,
            \operatorname{clip}\!\left(\rho_{i,t}(\theta),1-\epsilon_{\mathrm{low}},1+\epsilon_{\mathrm{high}}\right)
            \hat{A}_{i,t}\right\}\right],\\
    \end{aligned}
    \label{eq:grpo-objective}
    \end{equation}
where $\epsilon_{\mathrm{low}}$ and $\epsilon_{\mathrm{high}}$ denote the lower and upper clipping thresholds.
Following recent large-scale RLVR practice~\citep{yu2025dapo,liu2025understanding,hu2025openreasonerzero,yue2025vapo}, we aggregate the policy loss at the token level and omit KL regularization ($\beta=0$).

\paragraph{Vanishing gradients on hard problems.}
\label{sec:vanishing-gradients}
Any prompt whose $G$ sampled responses receive identical binary outcomes ($r_1 = \cdots = r_G = \bar{r}$) yields $\sigma_r = 0$, resulting in
\begin{equation}
    \hat{A}_{i,t}=0,\qquad
    \ell_{i,t}(\theta)=0,\qquad
    \nabla_\theta\ell_{i,t}(\theta)=0,
    \quad \forall\,i,t.
    \label{eq:zero-group-gradient}
\end{equation}
While all-correct groups ($p_{\mathrm{nat}}(q) = 1$) represent problems the policy has already mastered, \textbf{\allfail} groups ($p_{\mathrm{nat}}(q) = 0$) correspond to frontier problems where the model establishes valid initial setups and partial derivations ($91.9\%$ in our pilot audit, Table~\ref{tab:app-stalled-prefix-audit}) yet reaches a reasoning impasse at an intermediate bottleneck without receiving a gradient signal.
Simply discarding these \allfail groups via dynamic filtering~\citep{yu2025dapo} forfeits learning on the hardest problems in the dataset, whereas existing hint-based remedies~\citep{liao2026sage,xia2026hill,wang2026hatch} require privileged human- or teacher-written reference solutions to synthesize hints.

\section{\ours}
\label{sec:method}
\label{sec:method-overview}

\begin{figure}[t!]
    \centering
    \resizebox{\textwidth}{!}{\input{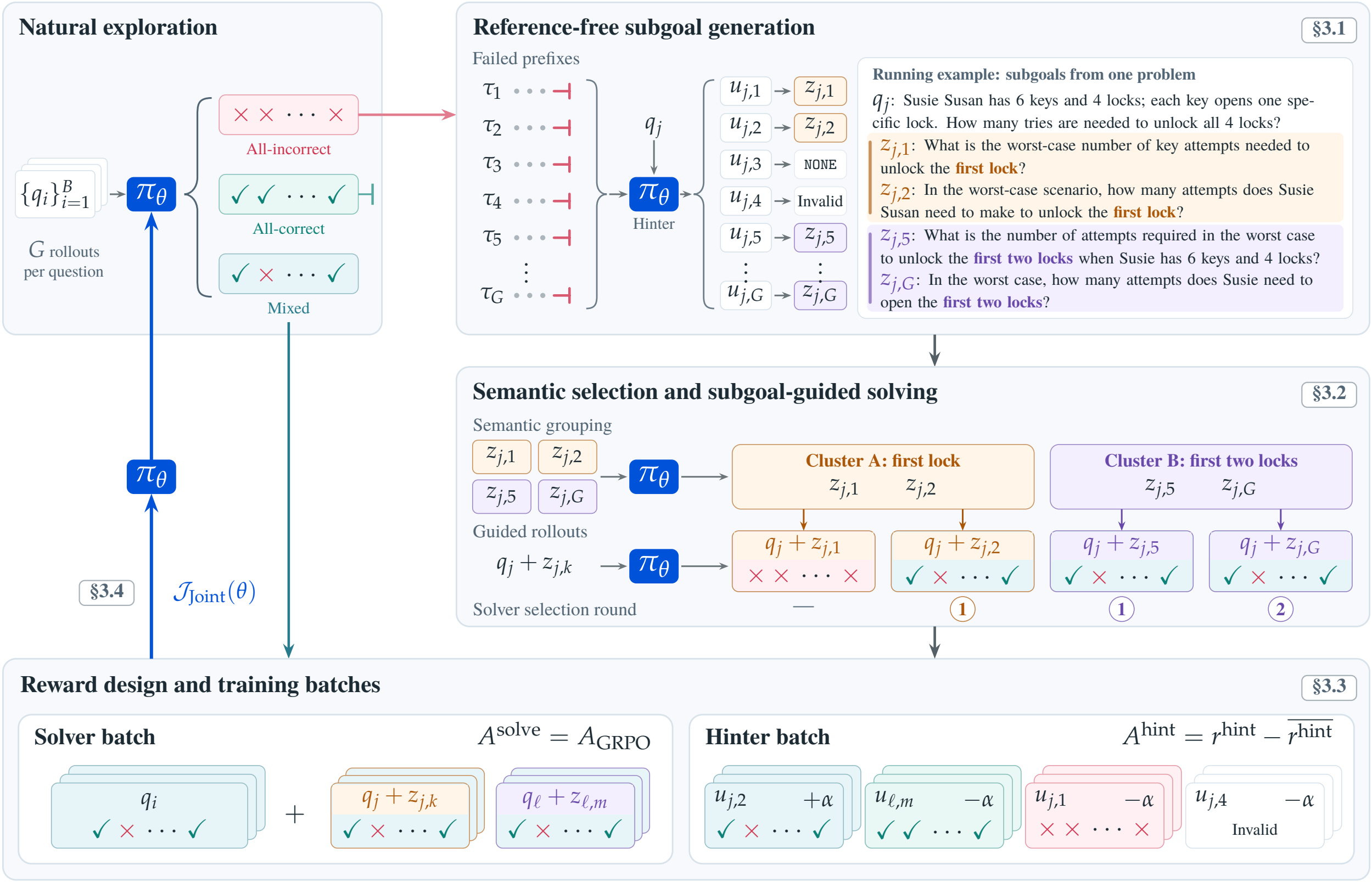}}
    \caption{
        \textbf{Overview of \ours training paradigm.}
        \textbf{Natural exploration:} Sampling $G$ rollouts per problem $q_i$ with $\pi_\theta$ discards all-correct groups, retains natural mixed groups, and routes \allfail problems to subgoal extraction.
        \textbf{Reference-free subgoal generation} (\S\ref{sec:method-subgoal-generation}): From $q_j$ and its $G$ failed prefixes, $\pi_\theta$ samples $u_{j,1},\dots,u_{j,G}$ without $a^\star$, yielding subgoals $z_{j,k}$, invalid outputs when the outputs do not follow pre-defined formats, or \texttt{NONE} when the policy deems no available subgoals.
        \textbf{Semantic selection and subgoal-guided solving} (\S\ref{sec:method-guided-generation}): $\pi_\theta$ clusters valid subgoals and samples guided rollouts on $q_j+z_{j,k}$.
        The solver batch takes one mixed group from each available cluster before taking a second from any cluster.
        \textbf{Reward design and training batches} (\S\ref{sec:method-reward-design}): Natural and selected guided mixed groups form the solver batch ($A^{\mathrm{solve}}=A_{\mathrm{GRPO}}$); hinter outputs receive $+\alpha$ (mixed) or $-\alpha$ (uniform/invalid) under $A^{\mathrm{hint}}=r^{\mathrm{hint}}-\overline{r^{\mathrm{hint}}}$ for the \textbf{joint policy gradient} update (\S\ref{sec:method-joint-training}).
    }
    \label{fig:method-overview}
\end{figure}

\ours uses a \emph{single shared policy} $\pi_\theta$ for subgoal generation (\textbf{Hinter}) and subgoal-guided solving (\textbf{Solver}), learning from \allfail problems with only standard question--answer supervision $(q,a^\star)$.
Figure~\ref{fig:method-overview} summarizes the learning paradigm, built around three central design choices:
(1) \emph{Reference-free subgoal generation}: the \textbf{Hinter} extracts question-only subgoals from multiple failed reasoning traces without viewing reference solutions or $a^\star$ (\S\ref{sec:method-subgoal-generation});
(2) \emph{Semantic selection}: after grouping candidate subgoals into semantic clusters and reattempting the original problem with the \textbf{Solver}, selection prioritizes distinct mathematical subproblems among mixed-outcome groups (\S\ref{sec:method-guided-generation}); and
(3) \emph{Outcome-based hinter rewards}: original-answer verification rewards solver correctness and gives the hinter a uniform positive reward for producing mixed guided groups, with negative feedback for uniform outcomes or invalid format (\S\ref{sec:method-reward-design}).
These mechanisms are trained together through a joint policy update (\S\ref{sec:method-joint-training}), and we theoretically analyze why rescued backfilling unlocks \allfail problems more effectively than natural backfilling (\S\ref{sec:method-theory}).

\subsection{Reference-Free Subgoal Generation}
\label{sec:method-subgoal-generation}

\paragraph{Failure-grounded, question-only subgoal extraction.}
Whenever a natural rollout group $\{o_i\}_{i=1}^{G} \sim \pi_{\theta_{\mathrm{old}}}(\cdot \mid q)$ finishes with an \allfail outcome ($p_{\mathrm{nat}}(q) = 0$), \ours immediately invokes the live policy $\pi_{\theta_{\mathrm{old}}}$ in its \textbf{Hinter} role to extract intermediate subgoals from the failed attempts.
Unlike prior self-hinting frameworks~\citep{liao2026sage,xia2026hill,wang2026hatch}, which condition hint generation on privileged reference solutions or answer-conditioned extraction schemes exposing the ground-truth label $a^\star$, our hinter receives \emph{only} the original problem statement $q$ and the chain-of-thought prefix $\tau_i = \operatorname{think}(o_i)$ extracted from the $i$-th failed rollout.
This design exploits a key empirical property of \allfail rollouts: in our source-blinded prefix audit (Figure~\ref{fig:intro-sage-audit}b; Table~\ref{tab:app-stalled-prefix-audit} in Appendix~\ref{app:diagnostic-tables}), $\mathbf{91.9\%}$ of failed attempts already establish a valid mathematical setup and $\mathbf{89.1\%}$ expose a concrete, extractable intermediate bottleneck where reasoning reaches an impasse.
Conditioned on the extraction prompt $x^{\mathrm{hint}}_i = \mathcal{P}_{\mathrm{hint}}(q, \tau_i)$ (detailed in Appendix~\ref{app:prompts}), the policy samples an extraction trajectory $u_i \sim \pi_{\theta_{\mathrm{old}}}(\cdot \mid x^{\mathrm{hint}}_i)$ across each of the $G$ failed rollouts in parallel.
Each completion $u_i$ outputs either a single subproblem statement $z_i$ formatted as \texttt{SUBPROBLEM: <question>}, an invalid output violating the pre-defined formats, or the token \texttt{NONE} when no constructive subproblem can be formulated.
We separate valid subgoal extractions from format-invalid trajectories $\mathcal{U}_{\mathrm{inv}}(q)$ and valid \texttt{NONE} abstentions; invalid outputs receive negative hinter feedback, while abstentions are excluded from guided solving and hinter updates (validation rules appear in Appendix~\ref{app:implementation-candidates}).

\begin{figure}[t!]
    \centering
    \includegraphics[width=\textwidth]{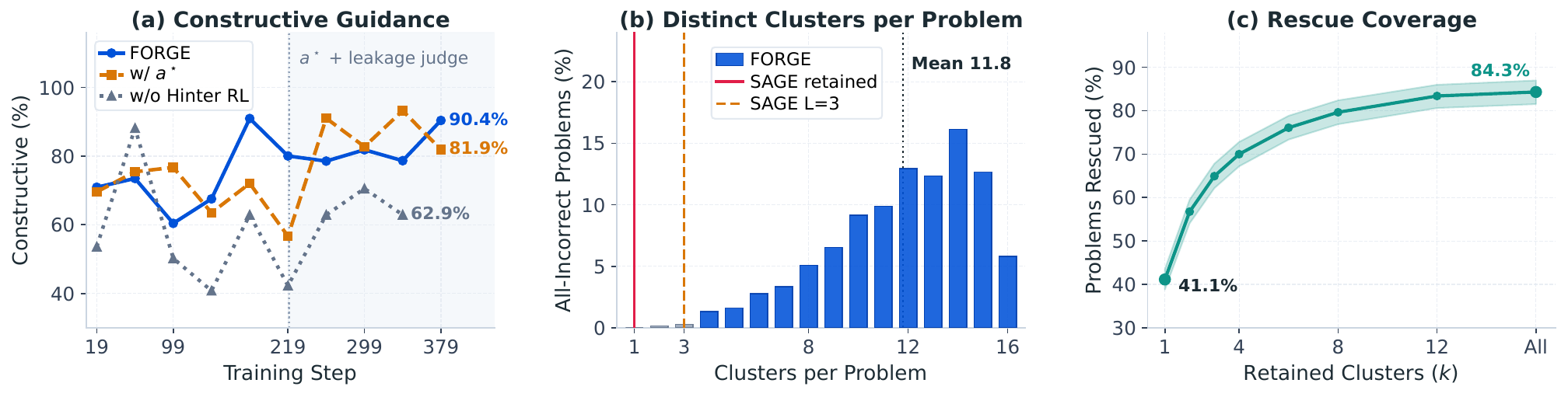}
    \caption{\textbf{Reference-free joint RL sustains constructive subgoals, and problem-adaptive cluster diversity doubles rescue coverage.}
    \textbf{(a) Quality without answer shortcuts:} Reference-free joint RL maintains high constructive subgoal quality throughout training, outperforming both solver-only updates (\emph{w/o Hinter RL}) and answer-anchored extraction (\emph{w/ $a^\star$}), even after the latter adds an online leakage judge (shaded).
    \textbf{(b) Problem-adaptive subgoal breadth:} Unlike SAGE, which anchors hints to one reference solution ($1$ retained hint, up to $L=3$ levels), \ours extracts a problem-dependent number of distinct semantic clusters from failed traces, reflecting the diverse bottlenecks each problem exposes.
    \textbf{(c) Recovering the solver's gradient signal.} For \allfail problems with multiple subgoal clusters, retaining all clusters instead of one more than doubles the chance of restoring the gradient signal for the solver (shaded $95\%$ bootstrap CI).
    }
    \label{fig:subgoal-design-analysis}
\end{figure}

\paragraph{Answer anchoring favors restatement over decomposition.}
Unlike prior approaches, \ours withholds both $a^\star$ and reference solutions during subgoal generation.
Exposing the target answer creates a reward shortcut: the hinter can formulate a near-target question or superficial restatement that unlocks the group without identifying the intermediate reasoning step the solver lacks.
Our longitudinal semantic audit confirms this failure mode (Figure~\ref{fig:subgoal-design-analysis}a; protocol in Appendix~\ref{app:subgoal-audit} and full breakdown in Table~\ref{tab:app-longitudinal-audit}): without online filtering, answer-anchored joint RL (\emph{w/ $a^\star$}) steadily loses constructive quality as restatements and answer-leakage shortcuts accumulate (Figure~\ref{fig:subgoal-quality-summary}a; concrete examples in Appendix~\ref{app:case-study-spoilers}), allowing the hinter to collect positive rewards without learning genuine decomposition.

\paragraph{Online leakage filtering degrades as reasoning lengthens.}
A natural remedy is to prompt the live policy as an online judge to filter out subgoals that leak the ground-truth answer.
While adding an online leakage filter temporarily lifts the answer-anchored constructive share (shaded region of Figure~\ref{fig:subgoal-design-analysis}a), the judge's reliability remains coupled to the evolving policy.
As training progresses and reasoning chains lengthen, judge verifications increasingly hit token-budget truncation (Figure~\ref{fig:subgoal-quality-summary}b), eroding filtering precision so that the filtered pool falls back to $81.9\%$ constructive guidance while \ours climbs to $\mathbf{90.4\%}$ (category breakdown in Figure~\ref{fig:hinter-coevolution}).
By removing the answer shortcut at its source, reference-free extraction allows direct hinter feedback to reward genuine decomposition without auxiliary verification overhead.

\subsection{Subgoal-Guided Solving and Semantic Curriculum Selection}
\label{sec:method-guided-generation}

\paragraph{Semantic grouping of candidate subgoals.}
Because the $G$ failed attempts on problem $q$ may either reformulate the same intermediate question or pursue genuinely different constructions, candidate count alone does not measure the diversity of extracted subgoals.
After collapsing exact duplicates among valid subgoals, the live policy groups candidates into semantic clusters $\{\mathcal{C}_1,\dots,\mathcal{C}_M\}$ using the prompt in Appendix~\ref{app:prompts}.
Candidates belong to the same cluster only when they ask the same mathematical question or proof obligation under the same assumptions, identifying distinct mathematical entry points for guided solving and curriculum selection.
Let $\{\hat{z}_{q,k}\}_{k=1}^{K_q}$ denote the candidates submitted for guided solving, each retaining its cluster label and extraction trajectory $u_{q,k}$; multiple candidates may belong to one cluster (candidate-budget allocation is specified in Appendix~\ref{app:implementation-candidates}).

\paragraph{Subgoal-guided rollout.}
For each surviving subgoal candidate $\hat{z}_{q,k}$ ($k \in \{1, \dots, K_q\}$), we construct a subgoal-guided prompt $\tilde{q}_{q,k} = \mathcal{P}_{\mathrm{solve}}(q, \hat{z}_{q,k})$ by preserving the original problem $q$ verbatim and appending the subgoal as an explicit reasoning scaffold (detailed in Appendix~\ref{app:prompt-solve}).
Within the same rollout step, the rollout policy $\pi_{\theta_{\mathrm{old}}}$ samples a group of $G$ guided solving trajectories $\{\tilde{o}_{q,k,j}\}_{j=1}^{G} \sim \pi_{\theta_{\mathrm{old}}}(\cdot \mid \tilde{q}_{q,k})$.
Eliminating separate pre-rollout probing phases allows \ours to evaluate subgoal utility directly from the training rollouts themselves, maximizing GPU inference throughput.
To prevent recursive curriculum drift, subgoal-guided groups are never used as sources for further subgoal extraction.

\paragraph{Semantic coverage in the training batch.}
Each step targets $B$ solver prompt groups of $G$ trajectories each.
We first retain all $B_{\mathrm{nat}} = |\mathcal{G}_{\mathrm{nat}}^{\mathrm{mix}}|$ natural mixed groups, whose empirical pass rates satisfy $0 < p_{\mathrm{nat}}(q) < 1$.
The remaining $B_{\mathrm{rem}} = B-B_{\mathrm{nat}}$ slots admit guided groups from $\mathcal{G}_{\mathrm{guide}}^{\mathrm{mix}}$, the pool with $0 < p_{\mathrm{guide}}(q,\hat{z}_{q,k}) < 1$.
Selecting guided groups solely by pass rate can repeatedly admit one semantic cluster while leaving another unrepresented.
We therefore \textbf{prioritize distinct semantic clusters before admitting additional groups from any cluster}.
Within each cluster, mixed groups are ordered by increasing $p_{\mathrm{guide}}$; selection proceeds in rounds over source problems, taking the first group from each available cluster before considering its second group, and so on, until the budget is filled.
The coverage priority applies across all source problems, so a repeated cluster cannot displace an uncovered one merely because its next group has a lower pass rate.
Every admitted group retains all $G$ trajectories; any residual slots are filled with remaining natural groups to form $\mathcal{B}_{\mathrm{solve}}$ with $N_{\mathrm{solve}}=B\times G$.
Appendix~\ref{app:implementation-selection} gives the detailed ordering procedure.

\begin{figure}[t!]
    \centering
    \includegraphics[width=\textwidth]{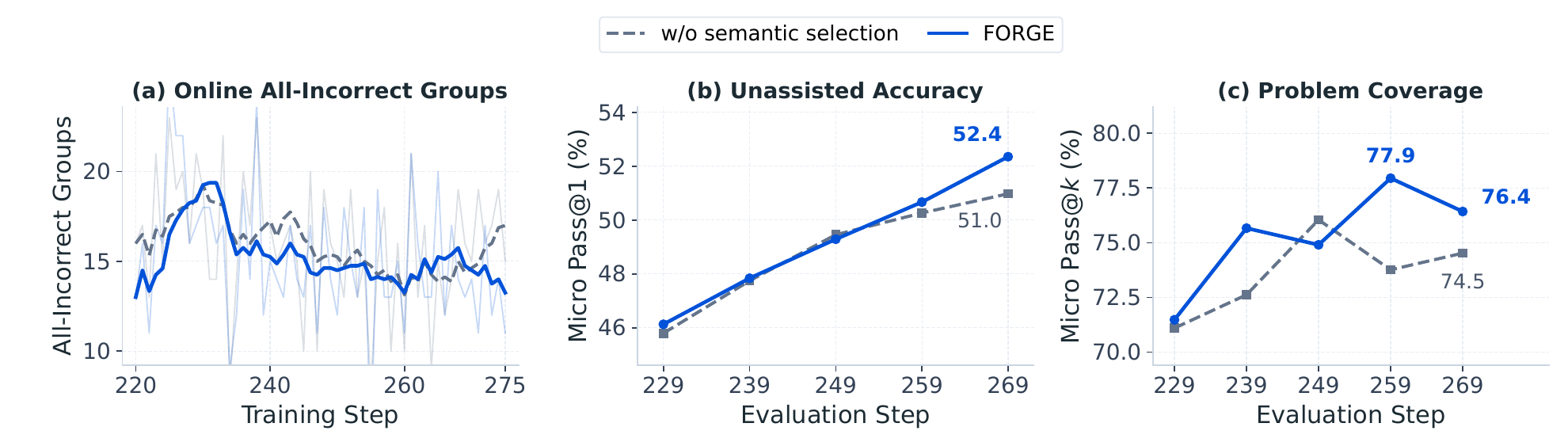}
    \caption{\textbf{Semantic curriculum selection accelerates frontier unlocking and improves both unassisted accuracy and coverage.}
    Starting from the same mid-training checkpoint under an identical batch budget, \ours prioritizes distinct subgoal clusters before revisiting any selected cluster, compared against cluster-agnostic selection (\emph{w/o semantic selection}).
    \textbf{(a) Faster online unlocking:} Allocating slots across diverse clusters leaves fewer natural training groups \allfail per step (bold: 8-step trailing average).
    \textbf{(b) Higher single-attempt accuracy:} On periodic 32K held-out evaluations, \ours steadily widens its micro-average $\text{Pass@1}$ lead.
    \textbf{(c) Broader problem coverage:} Training on complementary entry points expands the set of solvable problems, lifting micro-average $\text{Pass@}k$.}
    \label{fig:semantic-selection-ab}
\end{figure}

\paragraph{Diverse semantic clusters unlock complementary entry points on \allfail problems.}
A single reference solution anchors hint generation to one predefined solution path: SAGE~\citep{liao2026sage} supplies one shared hint per retained solver group and probes up to $L=3$ progressive levels along that path.
Extracting from multiple failed thinking prefixes instead exposes different attempted constructions and unresolved subproblems.
On audited \allfail problems, \ours evaluates an average of $\mathbf{11.8}$ distinct semantic clusters per problem, exceeding three clusters in nearly every case (Figure~\ref{fig:subgoal-design-analysis}b).
This breadth directly strengthens problem unlocking: retaining all clusters more than doubles mixed-group rescue coverage compared with a single cluster ($\mathbf{41.1\%} \to \mathbf{84.3\%}$; Figure~\ref{fig:subgoal-design-analysis}c).
On the $4\times4$ board-counting problem in Appendix~\ref{app:case-study-complementarity}, for instance, a subgoal asking for the $2\times2$ case unlocks the original problem while all eight other clusters—including one that counts admissible rows—remain \allfail.

\paragraph{Training across semantic groups improves solver learning.}
Selecting by semantic cluster allocates the fixed solver batch across distinct mathematical entry points rather than reinforcing equivalent reformulations.
To isolate this effect under an identical sampling and optimization budget, we branch from the same mid-training checkpoint and compare \ours with a cluster-agnostic baseline that rotates over source problems by lowest pass rate (\emph{w/o semantic selection}).
Semantic selection achieves complete cluster coverage while sharply reducing within-cluster repeats, yielding three consistent gains on unassisted solving (Figure~\ref{fig:semantic-selection-ab}): fewer natural training groups remain \allfail online, and periodic 32K evaluations show clear leads in both single-sample accuracy ($\mathbf{+1.4\text{ pp}}$ micro $\text{Pass@1}$) and problem coverage ($\mathbf{+1.9\text{ pp}}$ micro $\text{Pass@}k$).
Full batch statistics and per-checkpoint results appear in Table~\ref{tab:app-semantic-ab-evals}.

\subsection{Solver and Hinter Reward Design}
\label{sec:method-reward-design}

\paragraph{Reward correct solutions and learnable guidance.}
The two roles receive feedback from the same original-answer verifier, but optimize different behaviors: the solver is rewarded for solving the problem, while the hinter is rewarded for making an \allfail problem yield a mixed group with a nonzero GRPO learning signal.
All natural and guided solver responses are graded against the original answer $a^\star$:
\begin{equation}
    r^{\mathrm{solve}}(q, o) = \mathbb{I}\!\left(\operatorname{Verify}(o, a^\star) = 1\right) \in \{0, 1\},
    \qquad
    p_{\mathrm{guide}}(q, \hat{z}_{q,k}) = \frac{1}{G}\sum_{j=1}^{G} r^{\mathrm{solve}}(q, \tilde{o}_{q,k,j}).
    \label{eq:solver-reward}
\end{equation}

\paragraph{Uniform reward for mixed guided groups.}
A guided group with $0<p_{\mathrm{guide}}<1$ contains both successful and unsuccessful attempts, restoring the reward contrast that the natural \allfail group lacked.
We target this operational \emph{zone of proximal development} with a positive hinter reward.
Both $p_{\mathrm{guide}}=0$ and $p_{\mathrm{guide}}=1$ yield zero group-relative solver advantages (Eq.~\eqref{eq:zero-group-gradient}) and therefore receive negative hinter feedback.
Let $\mathcal{U}_{\mathrm{scored}}$ contain the extraction trajectories whose subgoals were evaluated by guided rollouts, and $\mathcal{U}_{\mathrm{inv}}$ the format-invalid extractions.
For reward scale $\alpha>0$, we use
\begin{equation}
    r^{\mathrm{hint}}(u) =
    \begin{cases}
        +\alpha, & \text{if } u = u_{q,k} \in \mathcal{U}_{\mathrm{scored}} \text{ and } 0 < p_{\mathrm{guide}}(q, \hat{z}_{q,k}) < 1, \\[4pt]
        -\alpha, & \text{if } u \in \mathcal{U}_{\mathrm{inv}} \text{ or } \big(u = u_{q,k} \in \mathcal{U}_{\mathrm{scored}} \text{ and } p_{\mathrm{guide}}(q, \hat{z}_{q,k}) \in \{0, 1\}\big).
    \end{cases}
    \label{eq:hinter-reward}
\end{equation}
All mixed outcomes receive the same $+\alpha$, so a subgoal earns full positive credit as soon as it unlocks a learnable group without penalizing $1/G$ frontier breakthroughs (empirical analysis in Section~\ref{sec:exp-hinter-ablation}).
For optimization, $\mathcal{B}_{\mathrm{hint}}=\mathcal{U}_{\mathrm{scored}}\cup\hat{\mathcal{U}}_{\mathrm{inv}}$ includes at most $|\mathcal{U}_{\mathrm{scored}}|$ invalid trajectories, sampled uniformly without replacement when necessary.
Valid \texttt{NONE} abstentions and unevaluated candidates receive no hinter update.

\subsection{Joint Policy Optimization}
\label{sec:method-joint-training}

\paragraph{Role-specific advantages.}
Each rollout step produces a solver pool $\mathcal{B}_{\mathrm{solve}}$ of $N_{\mathrm{solve}}=B\times G$ trajectories and a hinter pool $\mathcal{B}_{\mathrm{hint}}$ of $N_{\mathrm{hint}}$ extraction trajectories, both sampled from the shared policy $\pi_{\theta_{\mathrm{old}}}$.
Solver trajectories use the within-group GRPO advantages in Eq.~\eqref{eq:grpo-advantage}.
For hinter trajectory $u_m$, all response tokens share a batch-centered advantage computed over the full hinter pool, following a REINFORCE++ baseline~\citep{hu2025reinforce++} without standard-deviation normalization:
\begin{equation}
    \hat{A}^{\mathrm{hint}}_{m,t} = r^{\mathrm{hint}}(u_m) - \bar{r}^{\mathrm{hint}},
    \qquad
    \bar{r}^{\mathrm{hint}} = \frac{1}{N_{\mathrm{hint}}}\sum_{k=1}^{N_{\mathrm{hint}}} r^{\mathrm{hint}}(u_k).
    \label{eq:hinter-advantage}
\end{equation}
Omitting standard-deviation normalization preserves $\alpha$ as a control on the hinter advantage scale.
Setting $\alpha=0$ removes direct hinter RL while the shared policy continues to learn from solver updates.

\paragraph{Joint update of the shared policy.}
For each role, we average the clipped token surrogate in Eq.~\eqref{eq:grpo-objective} over that pool's active response tokens, using its own advantages, to obtain $\mathcal{J}_{\mathrm{solve}}$ and $\mathcal{J}_{\mathrm{hint}}$.
We then maximize their sequence-count-weighted combination:
\begin{equation}
    \mathcal{J}_{\mathrm{Joint}}(\theta)
    = \frac{N_{\mathrm{solve}}}{N_{\mathrm{solve}} + N_{\mathrm{hint}}}\, \mathcal{J}_{\mathrm{solve}}(\theta)
    + \frac{N_{\mathrm{hint}}}{N_{\mathrm{solve}} + N_{\mathrm{hint}}}\, \mathcal{J}_{\mathrm{hint}}(\theta).
    \label{eq:joint-objective}
\end{equation}
Normalizing within each pool before combining the objectives prevents longer solver responses from increasing the solver's relative weight solely through their token count.
Both objectives update the same parameters $\theta$, providing direct learning signals for solving the original problem and generating useful subgoals.
Complete training pseudocode appears in Algorithm~\ref{alg:ours} (Appendix~\ref{app:implementation}), and Appendix~\ref{app:implementation-joint} gives the expanded objectives and their implementation in a single joint update.

\subsection{Why Rescued Backfilling Unlocks \allfail Problems}
\label{sec:method-theory}

Both \ours and DAPO's dynamic sampling~\citep{yu2025dapo} fill the remaining $B_{\mathrm{rem}}$ solver slots with mixed-outcome groups ($\sigma_r > 0$), yet direct gradient signal to fundamentally different problems.
To isolate why nonzero within-group reward variance alone fails to unlock \allfail problems, consider a shared softmax policy $\pi_z$ over three reasoning modes $m\in\{a,b,c\}$ with probabilities $p_j = e^{z_j}/\sum_{u}e^{z_u}>0$: erroneous reasoning ($a$) fails both easy and hard problems, shallow reasoning ($b$) solves easy problems $q_E$ ($r(q_E,b)=1$) but fails hard frontier problems $q_H$ ($r(q_H,b)=0$), and deep reasoning ($c$) solves both ($r(q_E,c)=r(q_H,c)=1$, so there is no built-in task conflict).
Under dataset weights $\pi_E\in(0,1)$ and $\pi_H=1-\pi_E$, binary verification induces the true dataset expected reward $J(z)=\pi_E(p_b+p_c)+\pi_H p_c$ and unassisted \allfail rate $F_G(z)=\pi_E p_a^G+\pi_H(1-p_c)^G$.
At the rollout checkpoint ($\theta=\theta_{\mathrm{old}}$), let $\hat{g}_x$ be the first-step GRPO group gradient for a mixed group of size $G$ with $k\in\{1,\dots,G-1\}$ successes and step scale $\lambda_k = k(G-k)/[G^2(s_R+\delta)]$, where $s_R=\sqrt{(k/G)(1-k/G)}$; for a subgoal-guided prompt $\tilde{q}_H$, model guidance as an additive logit shift $\tilde{z}=z+\mathbf{b}$ raising $\tilde{p}_c>p_c$.

\begin{theorem}[Mode-crowding under natural backfilling vs.\ single-sample rescue]
\label{thm:mode-crowding-rescue}
In the three-mode shared softmax model above, compare backfilling a discarded \allfail slot on $q_H$ with a natural mixed group on $q_E$ (DAPO) against a rescued guided mixed group on $\tilde{q}_H$ (\ours):
\begin{enumerate}\setlength{\itemsep}{1.5pt}\setlength{\parskip}{0pt}\setlength{\topsep}{3pt}
    \item[(i)] \emph{Natural backfilling crowds out hard modes.}
    On a mixed group of $q_E$, the unsampled-winner event ($n_c=0,n_a>0,n_b>0$) yields $\nabla_z p_c^\top\hat{g}_{q_E}=-\lambda_{n_b}p_c(p_b-p_a)$, strictly lowering $p_c$ whenever $p_b>p_a$, and strictly decreasing $J(z)$ whenever $\pi_H p_c(p_b-p_a)>\pi_E p_a(2p_b+p_c)$ (which requires $J>\pi_E$).
    Moreover, conditioned on any $0<k<G$, whenever $p_b(p_b-p_c)>p_a(p_b+2p_c)$, even the expected update shrinks the hard mode: $\nabla_z p_c^\top\mathbb{E}[\hat{g}_{q_E}\mid k]<0$.
    \item[(ii)] \emph{Single-sample rescue reverses the update direction.}
    Once subgoal guidance samples mode $c$ at least once on $\tilde{q}_H$ ($1\le k\le G-1$), every realized mixed group unconditionally satisfies $\nabla_z p_c^\top\hat{g}_{\tilde{q}_H}\ge\lambda_k p_c(1-p_c)>0$.
    Furthermore, whenever $J\ge\pi_E$---covering every state where natural backfilling can decrease $J$---every realized group with $k\ge 1$ satisfies $\nabla_z J^\top\hat{g}_{\tilde{q}_H}\ge\lambda_k p_c(1-J)>0$.
    \item[(iii)] \emph{Dataset-wide \allfail rate.}
    Whenever $\pi_H p_c(1-p_c)^{G-1}\ge\pi_E p_a^G$, every rescued \ours group ($k\ge 1$) strictly lowers $F_G(z)$ ($\nabla_z F_G^\top\hat{g}_{\tilde{q}_H}<0$), whereas whenever $p_b(p_b-p_c)>p_a(p_b+2p_c)$ and $G$ is sufficiently large, natural backfilling on $q_E$ strictly increases $F_G(z)$ both on $n_c=0$ and in expectation.
\end{enumerate}
\end{theorem}

The mechanism is purely geometric.
Because binary verification on $q_E$ rewards shallow mode $b$ and deep mode $c$ identically, reinforcing $q_E$ directs most positive credit to $z_b$ when $c$ is scarce, expanding the softmax normalizer faster than $e^{z_c}$ and siphoning probability mass away from $c$.
On an unlocked hard prompt $\tilde{q}_H$, however, binary verification assigns $r=0$ (negative advantage) to $b$ and $r=1$ exclusively to $c$, so sampling $c$ even once ($k=1$) flips the update direction on both $p_c$ and $F_G$---providing a theoretical counterpart to our uniform hinter reward for $1/G$ breakthroughs (\S\ref{sec:method-reward-design}).
Full proofs of Theorem~\ref{thm:mode-crowding-rescue}~(i)--(iii) appear in Appendix~\ref{app:frontier-theory}.

\section{Experiment}
\label{sec:experiment}

\subsection{Experiment Setup}
\label{sec:exp-setup}

\paragraph{Training data.}
We curate a compact, two-stage open-source mathematical RL curriculum within 20K problems.
Stage~1 ($16\text{K} \to 32\text{K}$ context) comprises \textbf{14,809} verifiable mathematical problems from six public datasets.
We draw these problems from NemotronRL-math-stack\_overflow~\citep{nemo-gym}, Big-Math-RL-Verified~\citep{albalak2025bigmathlargescalehighqualitymath}, NemotronRL-math-\allowbreak OpenMathReasoning~\citep{nemo-gym}, RLVR-Linearity~\citep{wang2026lineardynamicsrlvrtraining}, MATH~\citep{hendrycks2021measuring}, and mAceReason-Math~\citep{dobler2026macereasonmathdatasethighqualitymultilingual}.
At step~350, before extending the response budget to 48K and 64K tokens, we refresh the training pool to \textbf{16,803} problems by pruning $2,653$ saturated ($16/16$) prompts, re-introducing $1,747$ held-out frontier problems, and adding $2,900$ prompts from ArXivMath-Train~\citep{balunovic2025matharena}, QuestA~\citep{li2025questa}, and NemotronRL-Math-v2~\citep{nemo-gym}.
Across both stages, the $14,809$ initial problems and $4,647$ additions give $\mathbf{19,456}$ distinct training problems.
Full curation, difficulty filtering, deduplication, benchmark decontamination, and per-source statistics are detailed in Appendix~\ref{app:math-data} (Table~\ref{tab:train-data-sources}).

\defcitealias{maa2025aime}{MAA,~2025}
\defcitealias{maa2026aime}{MAA,~2026}
\paragraph{Evaluation benchmarks.}
We evaluate all models under standard unhinted inference across seven mathematical benchmarks ($312$ problems in total) spanning high-school competitions, Olympiads, and frontier research mathematics:
\textbf{AIME25}~\citepalias{maa2025aime} ($30$ problems), \textbf{AIME26}~\citepalias{maa2026aime} ($30$), \textbf{HMMT\_Feb25} ($30$) and \textbf{HMMT\_Feb26} ($33$)~\citep{balunovic2025matharena}, \textbf{BeyondAIME}~\citep{bytedance2025beyondaime} ($100$), and \textbf{ArXivMath\_0526} ($40$) and \textbf{ArXivMath\_0626} ($49$)~\citep{balunovic2025matharena}.
For each problem, we sample $K=32$ rollouts and report $\text{Avg@32}$ ($\text{Pass@1}$), $\text{Pass@32}$, and their problem-weighted \textbf{Micro Average} across all $312$ problems.
For the 350-step comparisons, we score answers completed within 32,768 tokens, matching the longest Stage-1 training budget.
We use the full 81,920-token budget for the 500-step comparison with the base and official post-trained models.
Sampling parameters, answer verification, extended 80K Stage-1 results, and generative-judge recall on ArXivMath are detailed in Appendix~\ref{app:math-eval} and Table~\ref{tab:app-test-time-scaling}.

\paragraph{Baselines and training regime.}
We compare \ours against the base checkpoint \texttt{Qwen3.5-4B-Base}, the official post-trained reasoning model \texttt{Qwen3.5-4B}, and four representative RL baselines initialized from \texttt{Qwen3.5-4B-Base}: \textbf{GRPO}~\citep{shao2024deepseekmath}, \textbf{DAPO}~\citep{yu2025dapo} (with $3\times$ dynamic oversampling), and reference-guided \textbf{HATCH}~\citep{wang2026hatch} and \textbf{SAGE}~\citep{liao2026sage}.
The five main RL runs share an on-policy setup with $B=128$ prompts and $G=16$ natural rollouts per prompt before method-specific sampling and selection.
Following a progressive context-expansion curriculum~\citep{deepscaler2025}, we train for 220 steps at a maximum response length of 16,384 tokens and 130 steps at 32,768 tokens.
Two additional comparisons test the role of the sampling budget and model size.
At 4B, GRPO$_{256}$ expands groups of failed attempts with additional unassisted samples.
At 9B, we compare \ours and SAGE starting from \texttt{Qwen3.5-9B-Base} under the same training schedule.
In Stage~2 at 4B, we allocate our remaining training budget to \ours, which led the 350-step comparison on both aggregate metrics.
We train for 100 steps at 49,152 tokens (steps 350--449) and 50 steps at 65,536 tokens (steps 450--499).
Only \ours receives this additional training, so the controlled comparison between RL methods ends at step 350.
Appendix~\ref{app:periodic-eval} shows periodic evaluations for both training stages and the science transfer runs.
Complete optimization hyperparameters, learning-rate schedules, and baseline-specific configurations are provided in Appendix~\ref{app:math-training}, and algorithmic implementation details of \ours appear in Appendix~\ref{app:implementation}.

\subsection{Main Results}
\label{sec:exp-main-results}

\begin{table}[t!]
\centering
\caption{Main mathematical reasoning results across seven competition, Olympiad, and research-level benchmarks ($312$ problems in total; $K=32$ rollouts per problem).
We report $\text{Avg@32}$ ($\text{Pass@1}$) and $\text{Pass@32}$ in percent, with \textbf{Micro Average} weighting all $312$ problems equally.
Stage~1 evaluates within a matched 32,768-token budget (extended 80K Stage-1 scores appear in Table~\ref{tab:app-test-time-scaling}), while Stage~2 evaluates under an 81,920-token budget.
Best results within each stage are highlighted in \textbf{bold}, and rows of \ours are shaded.
For Stage~2, $^\dagger$ and $^\ddagger$ mark significant gains in $\text{Avg@32}$ over the base and official post-trained models, respectively (two-sided paired permutation tests on problem-level accuracies, unadjusted $p<0.05$, Figure~\ref{fig:scaled-significance}).}
\label{tab:main-results}
\setlength{\tabcolsep}{2pt}
\renewcommand{\arraystretch}{1.2}
\resizebox{\textwidth}{!}{%
\begin{tabular}{lcccccccccccccccc}
\toprule
\multirow{2}{*}{Model / Method} & \multicolumn{2}{c}{\shortstack{\textbf{AIME}\\\textbf{25}}} & \multicolumn{2}{c}{\shortstack{\textbf{AIME}\\\textbf{26}}} & \multicolumn{2}{c}{\shortstack{\textbf{HMMT}\\\textbf{Feb25}}} & \multicolumn{2}{c}{\shortstack{\textbf{HMMT}\\\textbf{Feb26}}} & \multicolumn{2}{c}{\shortstack{\textbf{Beyond}\\\textbf{AIME}}} & \multicolumn{2}{c}{\shortstack{\textbf{ArXivMath}\\\textbf{0526}}} & \multicolumn{2}{c}{\shortstack{\textbf{ArXivMath}\\\textbf{0626}}} & \multicolumn{2}{c}{\shortstack{\textbf{Micro}\\\textbf{Average}}} \\
\cmidrule(lr){2-3}\cmidrule(lr){4-5}\cmidrule(lr){6-7}\cmidrule(lr){8-9}\cmidrule(lr){10-11}\cmidrule(lr){12-13}\cmidrule(lr){14-15}\cmidrule(lr){16-17}
 & Avg@32 & Pass@32 & Avg@32 & Pass@32 & Avg@32 & Pass@32 & Avg@32 & Pass@32 & Avg@32 & Pass@32 & Avg@32 & Pass@32 & Avg@32 & Pass@32 & Avg@32 & Pass@32 \\
\midrule
\multicolumn{17}{l}{\emph{Stage 1: Controlled RL Comparison on {\upshape\texttt{Qwen3.5-4B-Base}} (350 Steps, $16\text{K} \to 32\text{K}$ Train, 32K Eval)}} \\
\texttt{Qwen3.5-4B-Base} & 65.10 & 86.67 & 66.04 & \textbf{93.33} & 52.40 & 83.33 & 43.56 & \textbf{87.88} & 33.81 & 66.00 & 11.25 & 50.00 & 4.46 & 24.49 & 35.24 & 66.03 \\
GRPO & 56.04 & 86.67 & 64.38 & 86.67 & 41.15 & 73.33 & 41.00 & 84.85 & 39.56 & 67.00 & 18.59 & 47.50 & 9.25 & 48.98 & 36.39 & 67.95 \\
DAPO & 54.69 & 86.67 & 66.77 & 90.00 & 42.08 & 70.00 & 44.98 & 81.82 & 40.47 & 68.00 & 20.00 & 50.00 & 8.67 & 36.73 & 37.38 & 66.35 \\
HATCH & 58.54 & 83.33 & 66.77 & 90.00 & 38.44 & 70.00 & 46.02 & 78.79 & 40.75 & 71.00 & 20.63 & 47.50 & 9.25 & 42.86 & 37.77 & 67.31 \\
SAGE & 76.04 & 90.00 & 80.83 & \textbf{93.33} & \textbf{62.81} & 86.67 & 54.73 & \textbf{87.88} & 49.38 & 77.00 & 24.45 & 65.00 & 11.93 & 46.94 & 47.75 & 75.64 \\
\rowcolor{youtuLightBlue}
\textbf{\ours} & \textbf{77.81} & \textbf{96.67} & \textbf{81.25} & \textbf{93.33} & 60.52 & \textbf{93.33} & \textbf{56.44} & \textbf{87.88} & \textbf{51.22} & \textbf{79.00} & \textbf{27.03} & \textbf{67.50} & \textbf{12.37} & \textbf{61.22} & \textbf{48.91} & \textbf{80.13} \\
\midrule
\multicolumn{17}{l}{\emph{Stage 2: Long-Horizon Context Scaling on {\upshape\texttt{Qwen3.5-4B-Base}} (500 Steps, up to $64\text{K}$ Train, 80K Eval)}} \\
\texttt{Qwen3.5-4B-Base} & 81.35 & \textbf{96.67} & 82.50 & \textbf{96.67} & 74.27 & \textbf{100.00} & 68.47 & 87.88 & 56.66 & 85.00 & 24.84 & 62.50 & 10.91 & 55.10 & 53.20 & 81.41 \\
\texttt{Qwen3.5-4B} & 85.00 & 90.00 & 84.17 & 93.33 & 76.46 & 90.00 & 62.22 & 84.85 & 56.31 & 74.00 & 24.06 & 50.00 & 12.63 & 36.73 & 53.32 & 71.15 \\
\rowcolor{youtuLightBlue}
\textbf{\ours} & \textbf{86.77}$^\dagger$ & \textbf{96.67} & \textbf{89.48}$^\dagger$ & \textbf{96.67} & \textbf{78.33} & 93.33 & \textbf{69.70}$^\ddagger$ & \textbf{90.91} & \textbf{59.59}$^\dagger$ & \textbf{87.00} & \textbf{34.92}$^{\dagger\ddagger}$ & \textbf{67.50} & \textbf{18.75}$^{\dagger\ddagger}$ & \textbf{61.22} & \textbf{58.37} & \textbf{83.33} \\
\bottomrule
\end{tabular}%
}
\end{table}

Starting from \texttt{Qwen3.5-4B-Base} and using within 20K open-source question--answer problems across training, \ours exceeds the official post-trained model within 500 steps (Table~\ref{tab:main-results}).
At the matched 350-step checkpoint, it already leads the controlled RL comparison without reference solutions.

\paragraph{Stronger controlled RL results without reference solutions.}
At the matched 32K evaluation budget, \ours achieves the highest aggregate accuracy and problem coverage, reaching $48.91\%$ micro-average $\text{Avg@32}$ ($\mathbf{+13.67}$ percentage points over \texttt{Qwen3.5-4B-Base}) and $80.13\%$ $\text{Pass@32}$ ($\mathbf{+14.10}$ percentage points).
Its micro-average $\text{Avg@32}$ exceeds GRPO, DAPO, and HATCH by \textbf{12.52}, \textbf{11.53}, and \textbf{11.14 percentage points}, respectively.
Notably, although DAPO expends up to a $3\times$ unassisted rollout budget per step to dynamically resample past zero-variance groups, it improves $\text{Avg@32}$ over GRPO by only $0.99$ points while reducing $\text{Pass@32}$ by $1.60$ points ($66.35\%$ vs.\ $67.95\%$).
Even with privileged reference solutions and joint hinter--solver updates, HATCH reaches only $37.77\%$ $\text{Avg@32}$ and $67.31\%$ $\text{Pass@32}$ at 32K, marginally outperforming GRPO while performing on par with DAPO.
In practice, HATCH's fifth-power annealing schedule suppresses hinted solver advantages to near zero once natural mixed groups outnumber \allfail groups, while length-normalized transfer rewards distort hinter credit on long reasoning chains (Appendix~\ref{app:transfer-weight-analysis}), effectively collapsing its solver update toward standard GRPO.
Compared with SAGE, the strongest reference-guided baseline, \ours improves $\text{Avg@32}$ by \textbf{1.16 points} and $\text{Pass@32}$ by \textbf{4.49 points} at 32K (and by \textbf{1.21} and \textbf{5.13 points} when evaluated at 80K; Table~\ref{tab:app-test-time-scaling}).
At 32K, \ours solves $250$ of $312$ problems within 32 attempts, compared with $236$ for SAGE.

\paragraph{Can additional unassisted samples replace subgoal guidance?}
GRPO$_{256}$ targets the same failures as \ours by sampling another $240$ responses to the original problem whenever all $16$ initial attempts fail (Table~\ref{tab:cmp_grpo_oversample}).
At 32K, this raises GRPO's $\text{Pass@32}$ from $67.95\%$ to $\mathbf{80.13\%}$, matching \ours at $250$ solved problems.
The policies differ in how often a single attempt succeeds.
\ours achieves higher $\text{Avg@32}$ on all seven benchmarks, with a micro-average of $\mathbf{48.91\%}$ versus $44.74\%$ ($\mathbf{+4.17}$ percentage points), while GRPO$_{256}$ consumes $\mathbf{2.27\times}$ as many training GPU hours.
Thus, extra sampling can match the coverage of guided training, but the policy trained with subgoals solves problems more reliably at a lower training cost.

\paragraph{Does the advantage over SAGE persist at 9B?}
We repeat the 350-step comparison against SAGE, the strongest reference-guided baseline at 4B, starting from \texttt{Qwen3.5-9B-Base} (Table~\ref{tab:larger-model}).
At the same 32K evaluation budget, \ours improves $\text{Avg@32}$ on all seven benchmarks, raising the micro-average from $49.12\%$ to $\mathbf{54.29\%}$ ($\mathbf{+5.17}$ percentage points).
The gain is largest on \textbf{HMMT\_Feb25}, where \ours improves single-attempt accuracy by $11.98$ points and solves all $30$ problems within 32 attempts.
Across the full suite, \ours solves five more problems than SAGE, raising $\text{Pass@32}$ from $80.45\%$ to $\mathbf{82.05\%}$ ($\mathbf{+1.60}$ points).

\begin{figure}[t!]
    \centering
    \includegraphics[width=\textwidth]{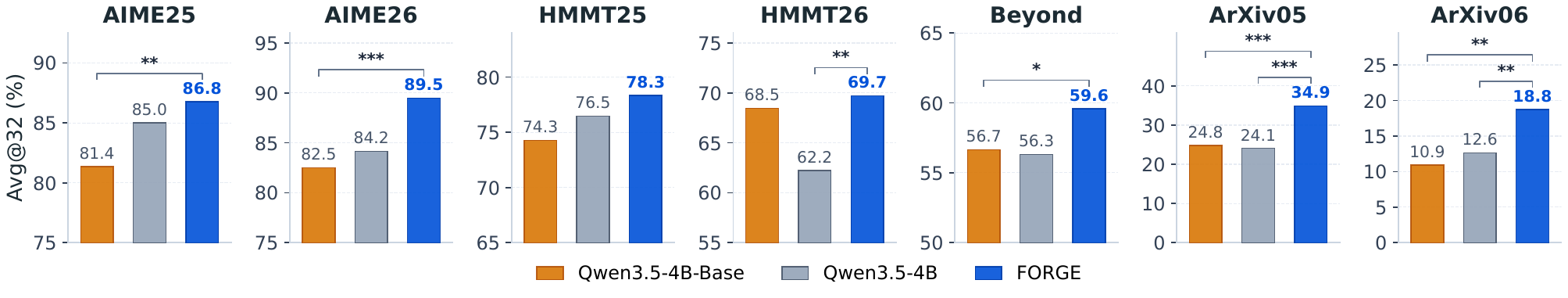}
    \caption{\textbf{Accuracy gains across benchmarks after context scaling.}
    Bars show $\text{Avg@32}$ for \ours and the two reference models under the 81,920-token Stage-2 evaluation protocol of Table~\ref{tab:main-results}; each panel uses a benchmark-specific vertical scale with exact values labeled above each bar.
    Significance is assessed by two-sided paired permutation tests on problem-level accuracies, averaging the 32 responses within each problem.
    Brackets identify significant comparisons using unadjusted $p$-values: $^{*}p<0.05$, $^{**}p<0.01$, and $^{***}p<0.001$.
    }
    \label{fig:scaled-significance}
\end{figure}

\paragraph{Surpassing \texttt{Qwen3.5-4B} under context scaling.}
After further training steps under a larger response budget, \ours reaches \textbf{58.37\%} micro-average $\text{Avg@32}$ and \textbf{83.33\%} $\text{Pass@32}$.
These results exceed the official \texttt{Qwen3.5-4B} by \textbf{5.05} and \textbf{12.18 percentage points}, respectively, and improve both metrics over the base checkpoint.
These simultaneous gains show that \ours improves single-sample accuracy while expanding multi-attempt problem coverage.
The accuracy gains span benchmarks with widely varying baseline performance, from competition mathematics to the more challenging research-level ArXivMath problems (Figure~\ref{fig:scaled-significance}).
\ours improves $\text{Avg@32}$ over both reference models on all seven benchmarks; on six of them, the improvement is statistically significant against at least one reference model under a two-sided paired permutation test (unadjusted $p<0.05$).
On both ArXivMath benchmarks, the gains are significant against both references, showing that the improvement also extends to the low-accuracy regime.

\subsection{Hinter RL Ablation and Reward Design}
\label{sec:exp-hinter-ablation}

\begin{figure}[t!]
    \centering
    \includegraphics[width=\textwidth]{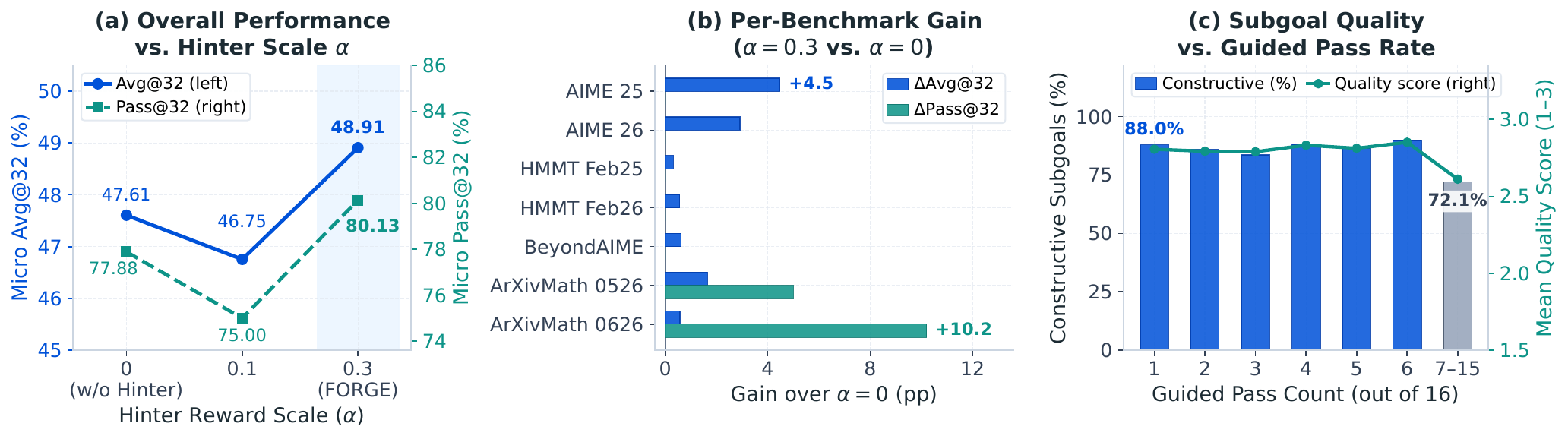}
    \caption{\textbf{Hinter training improves single-attempt accuracy across all seven benchmarks at the default reward scale.}
    \textbf{(a) Overall performance at 32K.}
    After 350 steps, joint training at $\alpha=0.3$ leads both metrics, while $\alpha=0.1$ trails the solver-only configuration ($\alpha=0$).
    \textbf{(b) Gain over solver-only training.}
    The largest $\text{Avg@32}$ gain occurs on AIME25 ($+4.5$ pp).
    The two ArXivMath benchmarks account for all seven additional problems solved, with a $\text{Pass@32}$ gain of $10.2$ pp on ArXivMath 0626.
    \textbf{(c) Subgoal quality by guided pass rate.}
    Frontier $1/16$ breakthroughs match moderate pass-rate groups ($2\text{--}6/16$) in both constructive share (bars) and quality score (teal) while outperforming high pass-rate groups ($7\text{--}15/16$), supporting uniform credit over midpoint-peaking shaping.}
    \label{fig:hinter-ablation-reward}
\end{figure}

We examine direct hinter optimization and the uniform unlocking reward at the controlled 350-step checkpoint, using the same 32K evaluation budget as Stage~1 in Table~\ref{tab:main-results}.
Figure~\ref{fig:hinter-ablation-reward} compares the default reward scale $\alpha=0.3$ against a reduced scale $\alpha=0.1$ and solver-only updates without direct hinter RL ($\alpha=0$), alongside our pass-rate-stratified subgoal quality audit (complete per-benchmark scores appear in Table~\ref{tab:hinter-rl-ablation} in Appendix~\ref{app:diagnostic-tables}).

\paragraph{Hinter reward scale and downstream performance.}
All three configurations train the solver on guided retries of \allfail problems.
The solver-only run uses the target answer during subgoal extraction and applies an online leakage filter during the 32K training phase.
Both joint runs extract subgoals without access to the target answer.
The two joint runs let us compare reward scales under reference-free extraction, while the comparison with $\alpha=0$ also reflects the change in extraction and filtering.

At $\alpha=0.3$, \ours improves over solver-only training by $\mathbf{1.30}$ percentage points in micro-average $\text{Avg@32}$ and $\mathbf{2.24}$ points in $\text{Pass@32}$ (Figure~\ref{fig:hinter-ablation-reward}a--b).
The accuracy gain spans \textbf{all seven benchmarks} and peaks on AIME25 ($73.33\%$ to $77.81\%$).
Coverage stays level on the five competition and Olympiad benchmarks and rises on both research-level benchmarks, with two additional problems solved on ArXivMath\_0526 and five on ArXivMath\_0626.

Because hinter advantages are mean-centered without standard-deviation normalization (Eq.~\eqref{eq:hinter-advantage}), $\alpha$ directly controls the magnitude of the hinter update.
Raising $\alpha$ from $0.1$ to $0.3$ improves micro-average $\text{Avg@32}$ from $46.75\%$ to $48.91\%$ and $\text{Pass@32}$ from $75.00\%$ to $80.13\%$.\footnote{We chose $\alpha=0.3$ heuristically and stopped tuning after observing these gains.
A finer search could yield further improvements.}

\paragraph{Direct hinter RL sustains constructive subgoals.}
Solver updates reward solving the original problem but provide no direct training signal for formulating intermediate subproblems.
In a separate longitudinal audit, the solver-only run yields fewer constructive subgoals at later checkpoints (Figure~\ref{fig:subgoal-design-analysis}a).
At step 339, the final checkpoint audited for both runs, the constructive share is $78.7\%$ for \ours and $62.9\%$ for solver-only training.
By step 379, \ours reaches $\mathbf{90.4\%}$ (category breakdown in Figure~\ref{fig:hinter-coevolution}, qualitative examples in Appendix~\ref{app:case-study-hinter-rl}).

\paragraph{Uniform credit avoids distorting subgoal quality.}
In outcome-based RLVR, GRPO gradient variance peaks near a $50\%$ pass rate, which might naturally suggest weighting hinter rewards toward mid-range guided pass rates.
However, $p_{\mathrm{guide}}$ reflects the remaining difficulty of completing the \emph{original problem} rather than the intrinsic quality of the proposed subgoal.
Our blind stratified audit shows a weak negative association between guided pass rate and subgoal quality (Spearman $\rho=-0.101$, $95\%$ cluster interval $[-0.168,-0.031]$).
The $1/16$ breakthroughs yield $\mathbf{88.0\%}$ constructive subgoals, comparable to $86.2\%$ for $2\text{--}6/16$ and above $72.1\%$ for $7\text{--}15/16$, where restatements account for $16.8\%$ of scored subgoals (Figure~\ref{fig:hinter-ablation-reward}c, Tables~\ref{tab:app-pguide-quality-bins}--\ref{tab:app-pguide-correlations}).
Assigning a simple uniform $+\alpha$ to every mixed group therefore avoids down-weighting genuine frontier breakthroughs without introducing reward distortion (case studies in Appendix~\ref{app:case-study-zpd-reward}).

\subsection{Training Dynamics and Sample Efficiency}
\label{sec:exp-training-dynamics}

\begin{figure}[t!]
    \centering
    \includegraphics[width=\textwidth]{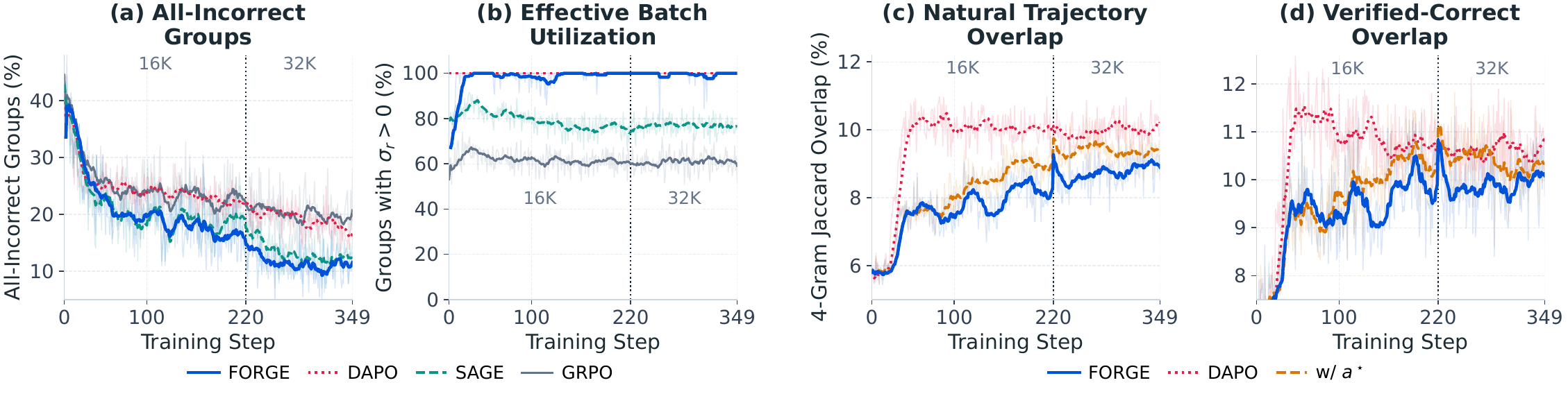}
    \caption{\textbf{Training dynamics and natural trajectory overlap across 350 RL steps.} The rollout budget increases from $16\text{K}$ to $32\text{K}$ at step 220 (vertical dotted lines). Faint curves show per-step measurements; bold curves show 12-step trailing means, restarted at the budget change in (c,d). \textbf{(a)} Fraction of natural groups that are \allfail ($0/16$). \textbf{(b)} Fraction of the 128-group solver batch with non-zero reward variance ($\sigma_r>0$). \textbf{(c,d)} BPE 4-gram Jaccard overlap among all $G=16$ unassisted rollouts per problem and among verified-correct rollouts, respectively; (d) includes only problems with at least four correct responses. Overlap is measured on the 128 incoming natural prompts with rollouts rank-matched by token length up to 16K tokens; lower values indicate greater lexical diversity. 
    }
    \label{fig:exp-training-dynamics}
\end{figure}

Figure~\ref{fig:exp-training-dynamics} brings together training effectiveness and natural trajectory overlap across the 350-step training horizon.
Panels (a,b) track the remaining \allfail groups and effective batch utilization; panels (c,d) examine lexical diversity in unassisted rollouts.
Together, they show that \ours combines fewer \allfail groups and near-full effective batches with lower trajectory overlap than DAPO.

\paragraph{Accelerated mastery of \allfail frontier problems (Figure~\ref{fig:exp-training-dynamics}a).}
At the onset of RL training under the 16K budget, roughly $38\%$--$42\%$ of natural prompt groups fail completely ($0/16$).
Under GRPO and DAPO, the natural \allfail ratio plateaus at an average of $20.14\%$ and $19.00\%$ during the 32K stage (steps 220--349), indicating that nearly one-fifth of the dataset remains beyond the policy's reach (similarly $20.54\%$ under HATCH, whose rapid annealing curtails hinted solver updates).
Even though DAPO draws a $3\times$ oversampled pool of 384 prompts per step to discard zero-variance groups, simply skipping \allfail problems never teaches the policy how to solve them.
In contrast, \ours directly targets these $0/16$ groups with self-generated subgoal hints, driving the natural \allfail ratio down to an average of $\mathbf{11.33\%}$ in the 32K stage—the lowest among all methods and a $\mathbf{40\%}$--$\mathbf{44\%}$ relative reduction in unsolvable frontier groups compared to DAPO and GRPO.

\paragraph{Near-100\% effective batch utilization without prompt oversampling (Figure~\ref{fig:exp-training-dynamics}b).}
In standard GRPO, retaining all-correct and \allfail groups leaves only $60.83\%$ of the 128-group batch with non-zero reward variance ($\sigma_r > 0$) during steps 220--349, wasting nearly $40\%$ of actor forward--backward compute on zero-gradient sequences.
While SAGE recovers part of these lost slots via progressive reference-guided hints, its single-path escalation still leaves batch utilization at $76.89\%$.
By evaluating multiple semantic subgoal clusters per failed problem and selecting unlocked groups via semantic-cluster layer round-robin, \ours fills $\mathbf{99.53\%}$ of the 128 solver batch slots with informative mixed groups ($\sigma_r > 0$), alongside DAPO's $100\%$ batch utilization while sampling only $128$ natural prompts per step instead of DAPO's $384$ prompts (rollout and update GPU-hour comparisons appear in Appendix~\ref{app:elapsed-time}).

\paragraph{Preserving exploration through diverse subgoal guidance (Figure~\ref{fig:exp-training-dynamics}c,d).}
\ours combines near-full effective batch utilization with lower trajectory overlap than DAPO, reducing average overlap by \textbf{17.3\%} across unassisted rollouts and \textbf{9.5\%} among verified-correct responses.
Whereas DAPO replenishes the batch by drawing additional solvable problems, \ours revisits \allfail problems through distinct semantic subgoals, countering within-problem homogenization through alternative reasoning entry points.
Exposing the ground-truth answer to the hinter increases overlap across both rollout populations through \emph{target-anchored homogenization}: a shared target steers extractions from different failed attempts toward similar backward subgoals.
Withholding the answer instead directs the hinter to extract distinct intermediate quantities from the failed attempts themselves.
The comparison with solver-only training highlights a complementary role for the hinter.
Even when the solver already trains on guided retries, the reference-free joint configuration improves single-attempt accuracy across all seven benchmarks (Table~\ref{tab:hinter-rl-ablation}).
Together, the overlap and accuracy results suggest that preserving varied reasoning paths and learning which subgoals help the solver both contribute to effective exploration.

\subsection{High-Budget Exploration Scaling}
\label{sec:exp-pass512-scaling}

A central question in RLVR for mathematical reasoning is whether sharpening single-sample accuracy narrows the policy's exploration boundary under large test-time sampling budgets~\citep{yue2025does,cui2025entropy,liu2025prorl}.
To evaluate whether the trajectory diversity preserved during training translates into sustained test-time exploration, we progressively scale the evaluation rollout horizon up to $K=512$ across all seven benchmarks for \ours and \texttt{Qwen3.5-4B-Base}, allocating additional rollouts at each doubling stage to remaining unsolved problems under the same verification pipeline (details in Appendix~\ref{app:math-eval}).

\begin{figure}[t!]
    \centering
    \includegraphics[width=\textwidth]{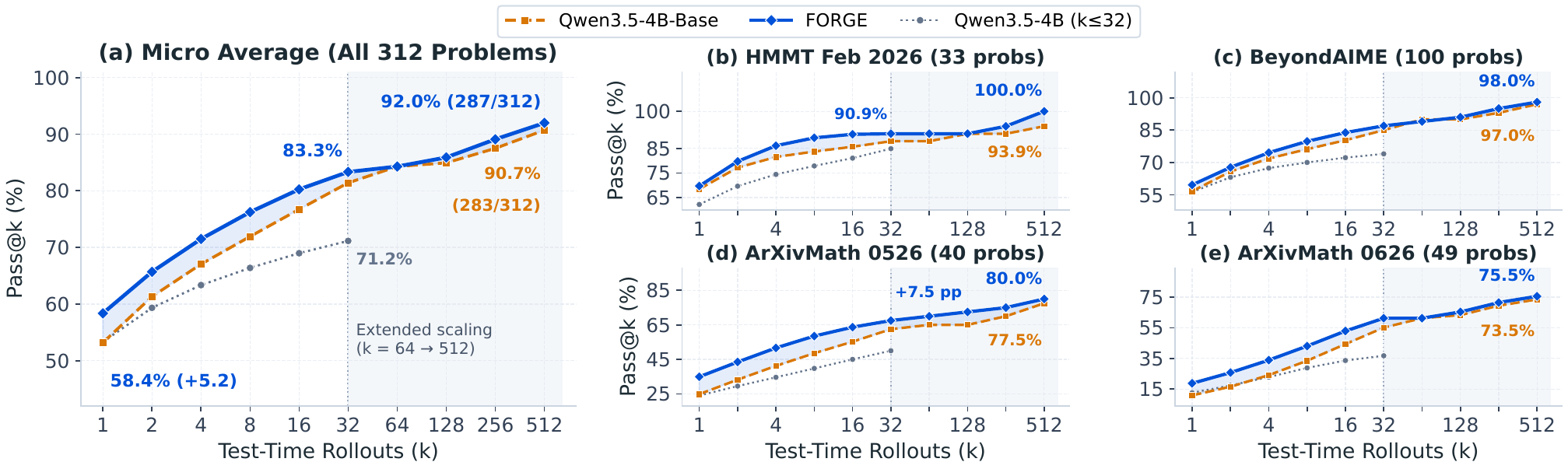}
    \caption{\textbf{Test-time $\text{Pass@}k$ exploration scaling from $k=1$ to $k=512$.}
    We compare \ours against \texttt{Qwen3.5-4B-Base} across $k \in \{1, 2, 4, 8, 16, 32, 64, 128, 256, 512\}$ rollouts per problem under an 81,920-token generation budget, alongside the official \texttt{Qwen3.5-4B} reference at $k \le 32$.
    The vertical dotted line at $k=32$ separates the standard evaluation budget from the extended high-budget exploration regime ($k \in [64, 512]$, shaded).
    \textbf{(a)} Problem-weighted micro average across all $312$ benchmark problems.
    \textbf{(b--e)} Scaling curves on the four unsaturated Olympiad and frontier research-level benchmarks ($222$ problems in total).
    Table~\ref{tab:app-pass512-scaling} reports results for \ours and the base model on all seven benchmarks.
    }
    \label{fig:exp-pass512-scaling}
\end{figure}

\paragraph{Preserving exploration breadth from $k=1$ to $k=512$ (Figure~\ref{fig:exp-pass512-scaling}a).}
Conventional post-training often trades multi-sample coverage for single-sample accuracy~\citep{yue2025does,cui2025entropy}: although the official \texttt{Qwen3.5-4B} model matches \texttt{Qwen3.5-4B-Base} at $k=1$, it falls behind by $10.26$ percentage points at $\text{Pass@32}$.
In contrast, \ours improves single-sample accuracy by $\mathbf{+5.17}$ percentage points over the base model while keeping its micro-average $\text{Pass@}k$ curve above or tied with the base at every sampling horizon from $k=1$ to $k=512$, without crossover.
Its advantage thus extends well beyond the standard $k=32$ evaluation budget: as sampling expands a further $16\times$, \ours maintains a positive scaling slope and reaches $\mathbf{91.99\%}$ coverage across all $312$ problems, compared with $90.71\%$ for the base model (Table~\ref{tab:app-pass512-scaling}).

\paragraph{Sustained gains on unsaturated Olympiad and research-level benchmarks (Figure~\ref{fig:exp-pass512-scaling}b--e).}
The exploration advantage of \ours is clearest on benchmarks that still demand deeper search after the standard evaluation budget is exhausted.
While \textbf{AIME25} and \textbf{AIME26} already saturate at $29/30$ for both models by $k=32$, \ours consistently leads the base model throughout the extended sampling regime on the four unsaturated Olympiad and research-level benchmarks, which account for $222$ of the $312$ evaluation problems.
This sustained lead culminates in $\mathbf{90.09\%}$ pooled coverage at $k=512$, solving $\mathbf{200/222}$ problems versus $195/222$ for the base model.
On the Olympiad benchmarks, \ours achieves complete coverage of \textbf{HMMT\_Feb26} ($\mathbf{33/33}$ solved, versus $31/33$ for the base model) and near-complete coverage of \textbf{BeyondAIME} ($\mathbf{98/100}$).
The research-level benchmarks show substantial room for continued exploration: increasing the budget from $k=32$ to $k=512$ unlocks an additional $\mathbf{+12.50}$ and $\mathbf{+14.29}$ percentage points of coverage on \textbf{ArXivMath\_0526} and \textbf{ArXivMath\_0626}, respectively.
Here, \ours at $k=256$ already matches or approaches the base model's coverage at $k=512$, reaching comparable coverage with half the sampling budget.
Unlocking \allfail problems during training through diverse, reference-free subgoals thus elevates point accuracy while preserving—and on hard benchmarks expanding—the base model's exploration frontier.

\begin{table}[tbp]
    \centering
    \caption{Controlled science and STEM multiple-choice accuracy (\%) after 250 RL steps from \texttt{Qwen3.5-4B-Base} under a 32,768-token generation budget.
    SuperGPQA-STEM covers five core science and computer science fields stratified by official difficulty (Easy, Middle, Hard), and \textbf{Average} is the unweighted mean across the six reported columns.
    Best overall results in each column are highlighted in \textbf{bold}.
    The \ours row is shaded.}
    \label{tab:science-stem-results}
    \small
    \setlength{\tabcolsep}{6pt}
    \renewcommand{\arraystretch}{1.18}
    \begin{tabular}{lccccccc}
    \toprule
    \multirow{2}{*}{\textbf{Model / Method}} & \multirow{2}{*}{\shortstack{\textbf{GPQA-}\\\textbf{Diamond}}} & \multicolumn{3}{c}{\textbf{SuperGPQA-STEM}} & \multirow{2}{*}{\shortstack{\textbf{HLE-}\\\textbf{Science-MC}}} & \multirow{2}{*}{\shortstack{\textbf{MMLU-Pro-}\\\textbf{STEM}}} & \multirow{2}{*}{\textbf{Average}} \\
    \cmidrule(lr){3-5}
     & & \textbf{Easy} & \textbf{Middle} & \textbf{Hard} & & & \\
    \midrule
    \texttt{Qwen3.5-4B-Base} & 62.83 & 49.27 & 56.34 & 43.70 & 10.88 & 82.08 & 50.85 \\
    \midrule
    GRPO & 68.79 & 50.73 & 58.32 & 47.55 & 9.63 & 85.22 & 53.37 \\
    DAPO & 68.99 & 49.82 & 58.32 & 48.13 & 9.38 & 85.66 & 53.38 \\
    HATCH & 68.79 & 50.18 & 57.38 & 47.66 & 9.47 & 85.02 & 53.08 \\
    SAGE & 68.99 & 50.00 & 59.43 & 47.95 & 8.97 & 84.94 & 53.38 \\
    \rowcolor{youtuLightBlue}
    \ours & \textbf{70.71} & \textbf{51.46} & \textbf{59.46} & \textbf{48.72} & \textbf{11.46} & \textbf{85.80} & \textbf{54.60} \\
    \bottomrule
    \end{tabular}
    \end{table}

\subsection{Transfer to Science and STEM Reasoning}
\label{sec:exp-science-stem}

To test whether \ours generalizes beyond mathematics, we train GRPO, DAPO, HATCH, SAGE, and \ours from \texttt{Qwen3.5-4B-Base} for 250 steps on a curated STEM multiple-choice subset of Nemotron-RL-knowledge-mcqa\footnote{\url{https://huggingface.co/datasets/nvidia/Nemotron-RL-knowledge-mcqa}} and evaluate them across GPQA-Diamond, the Easy, Middle, and Hard splits of SuperGPQA-STEM, HLE-Science-MC, and MMLU-Pro-STEM (full training and evaluation processing details in Appendix~\ref{app:science-stem-protocol}).
As shown in Table~\ref{tab:science-stem-results}, \ours achieves the highest six-benchmark average (\textbf{54.60\%}), improving over \texttt{Qwen3.5-4B-Base} by \textbf{3.75 percentage points} and outperforming every RL baseline—including reference-guided HATCH and SAGE—by \textbf{1.22--1.52 percentage points} overall while ranking first among all RL methods on every single benchmark.
Its advantage is most pronounced on PhD-level GPQA-Diamond (\textbf{70.71\%}, $+1.72$ points over the strongest baseline and $+7.88$ points over the base model), extends consistently across all three difficulty levels of SuperGPQA-STEM (reaching $+5.02$ points over the base model on the Hard split), and yields the best performance on HLE-Science-MC ($11.46\%$ vs.\ $8.97\%$--$9.63\%$ for competing RL methods).
These results confirm that \ours transfers cleanly from open-ended mathematical problem solving to broad scientific reasoning without requiring reference solutions.

\section{Related Work}
\label{sec:related-work}

\begin{table}[tbp]
\centering
\caption{Comparison of \ours against representative RLVR and hint-guided reasoning frameworks across six key design dimensions.}
\label{tab:related-comparison}
\resizebox{\textwidth}{!}{%
    \begin{tabular}{lcccccc}
\toprule
\textbf{Method} & \shortstack{\textbf{Unlocks \allfail}\\\textbf{Frontier}} & \shortstack{\textbf{No Reference Solution}\\\textbf{or Answer in Guidance}} & \shortstack{\textbf{Multi-Entry}\\\textbf{Guidance}} & \shortstack{\textbf{Strictly}\\\textbf{On-Policy}} & \shortstack{\textbf{Single-Policy}\\\textbf{Co-Evolution}} & \shortstack{\textbf{Zero Test-Time}\\\textbf{Overhead}} \\
\midrule
GRPO~\citep{shao2024deepseekmath} & \xmark & \cmark & \xmark & \cmark & --- & \cmark \\
\begin{tabular}[c]{@{}l@{}}DAPO~\citep{yu2025dapo} \\ MINER~\citep{jiang2026miner}\end{tabular} & \xmark & \cmark & \xmark & \cmark & --- & \cmark \\
\begin{tabular}[c]{@{}l@{}}ExGRPO~\citep{zhan2025exgrpo} \\ $R^3$~\citep{jiang2026r3}\end{tabular} & \xmark & \cmark & \xmark & \xmark & --- & \cmark \\
\midrule
CURE~\citep{chen2026cure} & \cmark & \cmark & \xmark & \cmark & \cmark & \xmark \\
A$^2$D~\citep{chen2026a2d} & \cmark & \cmark & \xmark & \cmark & \xmark & \cmark \\
LTE~\citep{tang2026lte} & \cmark & \cmark & \xmark & \xmark & --- & \cmark \\
RLTL;DR~\citep{kirchhof2026rltldr} & \cmark & \cmark & \xmark & \cmark & \cmark & \cmark \\
\begin{tabular}[c]{@{}l@{}}QuestA~\citep{li2025questa}, GHPO~\citep{liu2025ghpo}, BHA~\citep{xie2026bha} \\ Guide-GRPO~\citep{nath2025guide}, NuRL~\citep{chen2025nurl} \\ SAGE~\citep{liao2026sage}, HDPO~\citep{ding2026hdpo}\end{tabular} & \cmark & \xmark & \xmark & \cmark & \xmark & \cmark \\
HiLL~\citep{xia2026hill} & \cmark & \xmark & \cmark & \cmark & \xmark & \cmark \\
HATCH~\citep{wang2026hatch} & \cmark & \xmark & \cmark & \cmark & \cmark & \cmark \\
\midrule
\textbf{\ours (Ours)} & \cmark & \cmark & \cmark & \cmark & \cmark & \cmark \\
\bottomrule
\end{tabular}%
}
\end{table}

We situate \ours within research on learning from uniform-outcome groups in group-relative RL and on using intermediate guidance to improve reasoning.
Table~\ref{tab:related-comparison} summarizes the main design differences.

\paragraph{Learning Signals in Group-Relative Optimization}

Recent reasoning models~\citep{jaech2024openai,guo2025deepseekr1,team2025kimi,yang2024qwen25math,yang2025qwen3} scale RLVR~\citep{hu2025openreasonerzero,zeng2025simplerl,yue2025vapo} with critic-free policy gradients~\citep{schulman2017proximal,ahmadian2024back,shao2024deepseekmath,hu2025reinforce++}.
GRPO~\citep{shao2024deepseekmath} yields no group-relative signal when all outcomes coincide.
DAPO~\citep{yu2025dapo} filters such groups and resamples, while MINER~\citep{jiang2026miner} continues learning from all-correct groups via uncertainty-based credit assignment.
Both leave open how to elicit successful attempts on \allfail problems, and concentrating updates on already solvable cases can narrow policy entropy and multi-sample coverage~\citep{yue2025does,cui2025entropy,liu2025prorl}.
ExGRPO~\citep{zhan2025exgrpo} and $R^3$~\citep{jiang2026r3} recover contrast via historical trajectories, but introduce off-policy data and cannot help problems with no recorded success.
\ours instead constructs intermediate subgoals from the current policy's failed attempts and revisits the original problem on-policy.

\paragraph{Hint-Based Exploration and Problem Decomposition}

Decomposing reasoning into intermediate steps has long supported chain-of-thought prompting~\citep{wei2022chain,zhou2023least}, self-taught bootstrapping~\citep{zelikman2022star}, and step-level verification~\citep{lightman2023lets}.
In RLVR, privileged guidance recovers signal on hard problems through partial reference prefixes~\citep{li2025questa,liu2025ghpo,xie2026bha}, answer- or reference-conditioned hints~\citep{nath2025guide,chen2025nurl,liao2026sage,xia2026hill,wang2026hatch}, or privileged self-distillation~\citep{ding2026hdpo}.
These methods differ in hinter training and guidance annealing, but all condition guidance on reference solutions or ground-truth answers; related designs freeze a question--answer decomposer~\citep{chen2026a2d} or retain multi-turn critique at test time~\citep{chen2026cure}.
Without external solutions, LTE~\citep{tang2026lte} prompts retries with a rule-based list of prior incorrect final answers under mixed-policy updates, and RLTL;DR~\citep{kirchhof2026rltldr} sequentially accumulates one-sentence verifier-error summaries across retries while supervising the in-context insight tokens.
\ours instead turns intermediate bottlenecks inside failed reasoning prefixes into parallel, semantically clustered question-only subgoals, jointly updates hinter and solver in a single on-policy RL loop under standard outcome verification, and solves unassisted at test time.

\section{Conclusion}
\label{sec:conclusion}

We identified a recurring pattern in \allfail mathematical reasoning problems: failed attempts often make meaningful progress before reaching recoverable reasoning impasses.
Motivated by this finding, we proposed \ours, which combines reference-free subgoal generation, semantic selection, and a reward for unlocking \allfail problems, with the hinter and solver jointly trained in a single policy.
Across seven mathematical benchmarks, \ours improves micro-average Pass@1 by 13.67 percentage points over \texttt{Qwen3.5-4B-Base} and 12.52 percentage points over GRPO under matched 32K Stage-1 evaluation.
Expanding failed GRPO groups to 256 attempts matches the coverage of \ours but requires $2.27\times$ as many training GPU hours and trails by $4.17$ points in Pass@1.
At 9B, \ours improves over SAGE by $5.17$ points in Pass@1 and $1.60$ points in Pass@32.
With further context scaling, training from \texttt{Qwen3.5-4B-Base} within 20K open-source problems and 500 steps surpasses the official \texttt{Qwen3.5-4B} by 5.05 percentage points in Pass@1 and 12.18 percentage points in Pass@32.
At 512 attempts, the resulting model solves $287$ of $312$ problems, compared with $283$ for the base model.
The same training approach also improves accuracy over all four RL baselines on each of the six STEM evaluation splits.

\setcitestyle{numbers,square}
\setcitestyle{square,numbers,comma}
\bibliography{youtu_bib}

\begin{thebibliography}{49}
\providecommand{\natexlab}[1]{#1}
\providecommand{\url}[1]{\texttt{#1}}
\expandafter\ifx\csname urlstyle\endcsname\relax
  \providecommand{\doi}[1]{doi: #1}\else
  \providecommand{\doi}{doi: \begingroup \urlstyle{rm}\Url}\fi

\bibitem[Jaech et~al.(2024)Jaech, Kalai, Lerer, Richardson, El-Kishky, Low,
  Helyar, Madry, Beutel, Carney, et~al.]{jaech2024openai}
Aaron Jaech, Adam Kalai, Adam Lerer, Adam Richardson, Ahmed El-Kishky, Aiden
  Low, Alec Helyar, Aleksander Madry, Alex Beutel, Alex Carney, et~al.
\newblock {OpenAI} o1 system card.
\newblock \emph{arXiv preprint arXiv:2412.16720}, 2024.
\newblock URL \url{https://arxiv.org/abs/2412.16720}.

\bibitem[Guo et~al.(2025)Guo, Yang, Zhang, Song, Zhang, Xu, Zhu, Ma, Wang, Bi,
  et~al.]{guo2025deepseekr1}
Daya Guo, Dejian Yang, Haowei Zhang, Junxiao Song, Ruoyu Zhang, Runxin Xu,
  Qihao Zhu, Shirong Ma, Peiyi Wang, Xiao Bi, et~al.
\newblock {DeepSeek-R1}: Incentivizing reasoning capability in {LLMs} via
  reinforcement learning.
\newblock \emph{arXiv preprint arXiv:2501.12948}, 2025.
\newblock URL \url{https://arxiv.org/abs/2501.12948}.

\bibitem[{Kimi Team} et~al.(2025){Kimi Team}, Du, Gao, Xing, Jiang, Chen, Li,
  Xiao, Du, Liao, et~al.]{team2025kimi}
{Kimi Team}, Angang Du, Bofei Gao, Bowei Xing, Changjiu Jiang, Cheng Chen,
  Cheng Li, Chenjun Xiao, Chenzhuang Du, Chonghua Liao, et~al.
\newblock Kimi k1.5: Scaling reinforcement learning with {LLMs}.
\newblock \emph{arXiv preprint arXiv:2501.12599}, 2025.
\newblock URL \url{https://arxiv.org/abs/2501.12599}.

\bibitem[Hu et~al.(2025)Hu, Zhang, Han, Jiang, Zhang, and
  Shum]{hu2025openreasonerzero}
Jingcheng Hu, Yinmin Zhang, Qi~Han, Daxin Jiang, Xiangyu Zhang, and Heung-Yeung
  Shum.
\newblock {Open-Reasoner-Zero}: An open source approach to scaling up
  reinforcement learning on the base model.
\newblock \emph{arXiv preprint arXiv:2503.24290}, 2025.
\newblock URL \url{https://arxiv.org/abs/2503.24290}.

\bibitem[Zeng et~al.(2025)Zeng, Huang, Liu, Liu, He, Ma, and
  He]{zeng2025simplerl}
Weihao Zeng, Yuzhen Huang, Qian Liu, Wei Liu, Keqing He, Zejun Ma, and Junxian
  He.
\newblock {SimpleRL-Zoo}: Investigating and taming zero reinforcement learning
  for open base models in the wild.
\newblock \emph{arXiv preprint arXiv:2503.18892}, 2025.
\newblock URL \url{https://arxiv.org/abs/2503.18892}.

\bibitem[Shao et~al.(2024)Shao, Wang, Zhu, Xu, Song, Bi, Zhang, Zhang, Li, Wu,
  and Guo]{shao2024deepseekmath}
Zhihong Shao, Peiyi Wang, Qihao Zhu, Runxin Xu, Junxiao Song, Xiao Bi, Haowei
  Zhang, Mingchuan Zhang, Y.~K. Li, Y.~Wu, and Daya Guo.
\newblock {DeepSeekMath}: Pushing the limits of mathematical reasoning in open
  language models.
\newblock \emph{arXiv preprint arXiv:2402.03300}, 2024.
\newblock URL \url{https://arxiv.org/abs/2402.03300}.

\bibitem[Ahmadian et~al.(2024)Ahmadian, Cremer, Gall{\'e}, Fadaee, Kreutzer,
  Pietquin, {\"U}st{\"u}n, and Hooker]{ahmadian2024back}
Arash Ahmadian, Chris Cremer, Matthias Gall{\'e}, Marzieh Fadaee, Julia
  Kreutzer, Olivier Pietquin, Ahmet {\"U}st{\"u}n, and Sara Hooker.
\newblock Back to basics: Revisiting {REINFORCE}-style optimization for
  learning from human feedback in {LLMs}.
\newblock In \emph{Proceedings of the 62nd Annual Meeting of the Association
  for Computational Linguistics (Volume 1: Long Papers)}, pages 12248--12267,
  2024.
\newblock URL \url{https://aclanthology.org/2024.acl-long.662/}.

\bibitem[Hu(2025)]{hu2025reinforce++}
Jian Hu.
\newblock {REINFORCE++}: A simple and efficient approach for aligning large
  language models.
\newblock \emph{arXiv preprint arXiv:2501.03262}, 2025.
\newblock URL \url{https://arxiv.org/abs/2501.03262}.

\bibitem[Yu et~al.(2025)Yu, Zhang, Zhu, Yuan, Zuo, Yue, et~al.]{yu2025dapo}
Qiying Yu, Zheng Zhang, Ruofei Zhu, Yufeng Yuan, Xiaochen Zuo, Yu~Yue, et~al.
\newblock {DAPO}: An open-source {LLM} reinforcement learning system at scale.
\newblock \emph{arXiv preprint arXiv:2503.14476}, 2025.
\newblock URL \url{https://arxiv.org/abs/2503.14476}.

\bibitem[Zhan et~al.(2025)Zhan, Li, Wang, Qu, Liu, Shao, Wong, and
  Cheng]{zhan2025exgrpo}
Runzhe Zhan, Yafu Li, Zhi Wang, Xiaoye Qu, Dongrui Liu, Jing Shao, Derek~F.
  Wong, and Yu~Cheng.
\newblock {ExGRPO}: Learning to reason from experience.
\newblock \emph{arXiv preprint arXiv:2510.02245}, 2025.
\newblock URL \url{https://arxiv.org/abs/2510.02245}.

\bibitem[Jiang et~al.(2026{\natexlab{a}})Jiang, Zhao, Xu, Lin, Liu, Luan,
  Shang, and Han]{jiang2026r3}
Zhizheng Jiang, Kang Zhao, Weikai Xu, Xinkui Lin, Wei Liu, Jian Luan, Shuo
  Shang, and Peng Han.
\newblock {$R^3$}: Replay, reflection, and ranking rewards for {LLM}
  reinforcement learning.
\newblock \emph{arXiv preprint arXiv:2601.19620}, 2026{\natexlab{a}}.
\newblock URL \url{https://arxiv.org/abs/2601.19620}.

\bibitem[Li et~al.(2026)Li, Lin, Lu, Wen, Yang, Gao, Wu, and
  Zhang]{li2025questa}
Jiazheng Li, Hongzhou Lin, Hong Lu, Kaiyue Wen, Zaiwen Yang, Jiaxuan Gao,
  Yi~Wu, and Jingzhao Zhang.
\newblock {QuestA}: Expanding reasoning capacity in {LLMs} via question
  augmentation.
\newblock In \emph{International Conference on Learning Representations}, 2026.
\newblock URL \url{https://arxiv.org/abs/2507.13266}.

\bibitem[Liu et~al.(2025{\natexlab{a}})Liu, Gong, Fu, Liu, Chen, Hu, Zhang,
  Liu, Zhang, and Tu]{liu2025ghpo}
Ziru Liu, Cheng Gong, Xinyu Fu, Yaofang Liu, Ran Chen, Shoubo Hu, Suiyun Zhang,
  Rui Liu, Qingfu Zhang, and Dandan Tu.
\newblock {GHPO}: Adaptive guidance for stable and efficient {LLM}
  reinforcement learning.
\newblock \emph{arXiv preprint arXiv:2507.10628}, 2025{\natexlab{a}}.
\newblock URL \url{https://arxiv.org/abs/2507.10628}.

\bibitem[Xie et~al.(2026)Xie, Lin, and Yang]{xie2026bha}
Pei-Xi Xie, Che-Yu Lin, and Cheng-Lin Yang.
\newblock Mitigating distribution sharpening in math {RLVR} via
  distribution-aligned hint synthesis and backward hint annealing.
\newblock \emph{arXiv preprint arXiv:2604.07747}, 2026.
\newblock URL \url{https://arxiv.org/abs/2604.07747}.

\bibitem[Nath et~al.(2025)Nath, Lau, Gunjal, Sharma, Baharte, and
  Hendryx]{nath2025guide}
Vaskar Nath, Elaine Lau, Anisha Gunjal, Manasi Sharma, Nikhil Baharte, and Sean
  Hendryx.
\newblock Adaptive guidance accelerates reinforcement learning of reasoning
  models.
\newblock \emph{arXiv preprint arXiv:2506.13923}, 2025.
\newblock URL \url{https://arxiv.org/abs/2506.13923}.

\bibitem[Chen et~al.(2026{\natexlab{a}})Chen, Peng, Choubey, Huang, Zhang,
  Bansal, and Wu]{chen2025nurl}
Justin Chih-Yao Chen, Becky~Xiangyu Peng, Prafulla~Kumar Choubey, Kung-Hsiang
  Huang, Jiaxin Zhang, Mohit Bansal, and Chien-Sheng Wu.
\newblock Nudging the boundaries of {LLM} reasoning.
\newblock In \emph{International Conference on Learning Representations},
  2026{\natexlab{a}}.
\newblock URL \url{https://arxiv.org/abs/2509.25666}.

\bibitem[Ding(2026)]{ding2026hdpo}
Ken Ding.
\newblock {HDPO}: Hybrid distillation policy optimization via privileged
  self-distillation.
\newblock \emph{arXiv preprint arXiv:2603.23871}, 2026.
\newblock URL \url{https://arxiv.org/abs/2603.23871}.

\bibitem[Xia et~al.(2026)Xia, Xu, Yao, McAuley, and He]{xia2026hill}
Yu~Xia, Canwen Xu, Zhewei Yao, Julian McAuley, and Yuxiong He.
\newblock Learning to hint for reinforcement learning.
\newblock \emph{arXiv preprint arXiv:2604.00698}, 2026.
\newblock URL \url{https://arxiv.org/abs/2604.00698}.

\bibitem[Wang et~al.(2026{\natexlab{a}})Wang, Li, Wang, Liu, Liu, Muli, Chen,
  and Guo]{wang2026hatch}
Zile Wang, Zijian Li, Haodong Wang, Jian Liu, Qianli Liu, Lucas Muli, Blaze
  Chen, and Song Guo.
\newblock Teach to learn: Hint annealing for self-improving {LLM} reasoning.
\newblock \emph{arXiv preprint arXiv:2609.34975}, 2026{\natexlab{a}}.
\newblock URL \url{https://arxiv.org/abs/2609.34975}.

\bibitem[Liao et~al.(2026)Liao, Dong, Xu, Monz, and Bian]{liao2026sage}
Baohao Liao, Hanze Dong, Xinxing Xu, Christof Monz, and Jiang Bian.
\newblock Self-hinting language models enhance reinforcement learning.
\newblock \emph{arXiv preprint arXiv:2602.03143}, 2026.
\newblock URL \url{https://arxiv.org/abs/2602.03143}.

\bibitem[Schulman et~al.(2017)Schulman, Wolski, Dhariwal, Radford, and
  Klimov]{schulman2017proximal}
John Schulman, Filip Wolski, Prafulla Dhariwal, Alec Radford, and Oleg Klimov.
\newblock Proximal policy optimization algorithms.
\newblock \emph{arXiv preprint arXiv:1707.06347}, 2017.
\newblock URL \url{https://arxiv.org/abs/1707.06347}.

\bibitem[Liu et~al.(2025{\natexlab{b}})Liu, Chen, Li, Qi, Pang, Du, Lee, and
  Lin]{liu2025understanding}
Zichen Liu, Changyu Chen, Wenjun Li, Penghui Qi, Tianyu Pang, Chao Du, Wee~Sun
  Lee, and Min Lin.
\newblock Understanding {R1-Zero}-like training: A critical perspective.
\newblock \emph{arXiv preprint arXiv:2503.20783}, 2025{\natexlab{b}}.
\newblock URL \url{https://arxiv.org/abs/2503.20783}.

\bibitem[Yue et~al.(2025{\natexlab{a}})Yue, Yuan, Yu, Zuo, Zhu, Xu, Chen, Wang,
  Fan, Du, et~al.]{yue2025vapo}
Yu~Yue, Yufeng Yuan, Qiying Yu, Xiaochen Zuo, Ruofei Zhu, Wenyuan Xu, Jiaze
  Chen, Chengyi Wang, TianTi Fan, Zhengyin Du, et~al.
\newblock {VAPO}: Efficient and reliable reinforcement learning for advanced
  reasoning tasks.
\newblock \emph{arXiv preprint arXiv:2504.05118}, 2025{\natexlab{a}}.
\newblock URL \url{https://arxiv.org/abs/2504.05118}.

\bibitem[NVIDIA(2025)]{nemo-gym}
NVIDIA.
\newblock Nemo gym: An open source library for scaling reinforcement learning
  environments for llm.
\newblock \url{https://github.com/NVIDIA-NeMo/Gym}, 2025.
\newblock GitHub repository.

\bibitem[Albalak et~al.(2025)Albalak, Phung, Lile, Rafailov, Gandhi,
  Castricato, Singh, Blagden, Xiang, Mahan, and
  Haber]{albalak2025bigmathlargescalehighqualitymath}
Alon Albalak, Duy Phung, Nathan Lile, Rafael Rafailov, Kanishk Gandhi, Louis
  Castricato, Anikait Singh, Chase Blagden, Violet Xiang, Dakota Mahan, and
  Nick Haber.
\newblock Big-math: A large-scale, high-quality math dataset for reinforcement
  learning in language models, 2025.
\newblock URL \url{https://arxiv.org/abs/2502.17387}.

\bibitem[Wang et~al.(2026{\natexlab{b}})Wang, Liu, Wu, Jin, Chen, Xu, and
  Miao]{wang2026lineardynamicsrlvrtraining}
Tianle Wang, Jiayu Liu, Zhongyuan Wu, Shenghao Jin, Wei Chen, Hao Xu, and Ning
  Miao.
\newblock Linear dynamics in the rlvr training of large language models,
  2026{\natexlab{b}}.
\newblock URL \url{https://arxiv.org/abs/2601.04537}.

\bibitem[Hendrycks et~al.(2021)Hendrycks, Burns, Kadavath, Arora, Basart, Tang,
  Song, and Steinhardt]{hendrycks2021measuring}
Dan Hendrycks, Collin Burns, Saurav Kadavath, Akul Arora, Steven Basart, Eric
  Tang, Dawn Song, and Jacob Steinhardt.
\newblock Measuring mathematical problem solving with the {MATH} dataset.
\newblock In \emph{Advances in Neural Information Processing Systems (NeurIPS)
  Track on Datasets and Benchmarks}, 2021.
\newblock URL \url{https://arxiv.org/abs/2103.03874}.

\bibitem[Dobler et~al.(2026)Dobler, Lehnerer, Scozzafava, Janke, and
  Ali]{dobler2026macereasonmathdatasethighqualitymultilingual}
Konstantin Dobler, Simon Lehnerer, Federico Scozzafava, Jonathan Janke, and
  Mohamed Ali.
\newblock macereason-math: A dataset of high-quality multilingual math problems
  ready for rlvr, 2026.
\newblock URL \url{https://arxiv.org/abs/2603.10767}.

\bibitem[Balunovi{\'c} et~al.(2025)Balunovi{\'c}, Dekoninck, Petrov,
  Jovanovi{\'c}, and Vechev]{balunovic2025matharena}
Mislav Balunovi{\'c}, Jasper Dekoninck, Ivo Petrov, Nikola Jovanovi{\'c}, and
  Martin Vechev.
\newblock {MathArena}: Evaluating {LLMs} on uncontaminated math competitions.
\newblock \emph{arXiv preprint arXiv:2505.23281}, 2025.
\newblock URL \url{https://arxiv.org/abs/2505.23281}.

\bibitem[{Mathematical Association of America}(2025)]{maa2025aime}
{Mathematical Association of America}.
\newblock {2025 American Invitational Mathematics Examination (AIME I and II)}.
\newblock \href{https://live.poshenloh.com/past-contests/aime/2025I}{AIME I}
  and \href{https://live.poshenloh.com/past-contests/aime/2025II}{AIME II},
  2025.

\bibitem[{Mathematical Association of America}(2026)]{maa2026aime}
{Mathematical Association of America}.
\newblock {2026 American Invitational Mathematics Examination (AIME I and II)}.
\newblock \href{https://live.poshenloh.com/past-contests/aime/2026I}{AIME I}
  and \href{https://live.poshenloh.com/past-contests/aime/2026II}{AIME II},
  2026.

\bibitem[{ByteDance Seed Team}(2025)]{bytedance2025beyondaime}
{ByteDance Seed Team}.
\newblock {Seed1.5-Thinking}: Advancing superb reasoning models with
  reinforcement learning.
\newblock \emph{arXiv preprint arXiv:2504.13914}, 2025.
\newblock URL \url{https://huggingface.co/datasets/ByteDance-Seed/BeyondAIME}.

\bibitem[Luo et~al.(2025)Luo, Tan, Wong, Shi, Tang, Roongta, Cai, Luo, Li,
  Popa, and Stoica]{deepscaler2025}
Michael Luo, Sijun Tan, Justin Wong, Xiaoxiang Shi, William~Y. Tang, Manan
  Roongta, Colin Cai, Jeffrey Luo, Li~Erran Li, Raluca~Ada Popa, and Ion
  Stoica.
\newblock Deepscaler: Surpassing o1-preview with a 1.5b model by scaling rl.
\newblock
  \url{https://pretty-radio-b75.notion.site/DeepScaleR-Surpassing-O1-Preview-with-a-1-5B-Model-by-Scaling-RL-19681902c1468005bed8ca303013a4e2},
  2025.
\newblock Notion Blog.

\bibitem[Yue et~al.(2025{\natexlab{b}})Yue, Chen, Lu, Zhao, Wang, Song, and
  Huang]{yue2025does}
Yang Yue, Zhiqi Chen, Rui Lu, Andrew Zhao, Zhaokai Wang, Shiji Song, and Gao
  Huang.
\newblock Does reinforcement learning really incentivize reasoning capacity in
  {LLMs} beyond the base model?
\newblock \emph{arXiv preprint arXiv:2504.13837}, 2025{\natexlab{b}}.
\newblock URL \url{https://arxiv.org/abs/2504.13837}.

\bibitem[Cui et~al.(2025)Cui, Zhang, Chen, Yuan, Wang, Zuo, Li, Fan, Chen,
  Chen, et~al.]{cui2025entropy}
Ganqu Cui, Yuchen Zhang, Jiacheng Chen, Lifan Yuan, Zhi Wang, Yuxin Zuo,
  Haozhan Li, Yuchen Fan, Huayu Chen, Weize Chen, et~al.
\newblock The entropy mechanism of reinforcement learning for reasoning
  language models.
\newblock \emph{arXiv preprint arXiv:2505.22617}, 2025.
\newblock URL \url{https://arxiv.org/abs/2505.22617}.

\bibitem[Liu et~al.(2025{\natexlab{c}})Liu, Diao, Lu, Hu, Dong, Choi, Kautz,
  and Molchanov]{liu2025prorl}
Mingjie Liu, Shizhe Diao, Ximing Lu, Jian Hu, Xin Dong, Yejin Choi, Jan Kautz,
  and Pavlo Molchanov.
\newblock {ProRL}: Prolonged reinforcement learning expands reasoning
  boundaries in large language models.
\newblock \emph{arXiv preprint arXiv:2505.24864}, 2025{\natexlab{c}}.
\newblock URL \url{https://arxiv.org/abs/2505.24864}.

\bibitem[Jiang et~al.(2026{\natexlab{b}})Jiang, Wang, Zhang, Wang, and
  Wang]{jiang2026miner}
Shuyang Jiang, Yuhao Wang, Ya~Zhang, Yanfeng Wang, and Yu~Wang.
\newblock {MINER}: Mining intrinsic mastery for data-efficient {RL} in large
  reasoning models.
\newblock \emph{arXiv preprint arXiv:2601.04731}, 2026{\natexlab{b}}.
\newblock URL \url{https://arxiv.org/abs/2601.04731}.

\bibitem[Chen et~al.(2026{\natexlab{b}})Chen, Ye, Yang, Shen, Shen, and
  Lin]{chen2026cure}
Guirong Chen, Shuqi Ye, Wenkai Yang, Shiqi Shen, Guangyao Shen, and Yankai Lin.
\newblock {CURE}: Critique-driven unified reinforcement learning for test-time
  self-improvement.
\newblock In \emph{Proceedings of the 64th Annual Meeting of the Association
  for Computational Linguistics (Volume 1: Long Papers)}, pages 28632--28653,
  2026{\natexlab{b}}.
\newblock URL \url{https://aclanthology.org/2026.acl-long.1321/}.

\bibitem[Chen et~al.(2026{\natexlab{c}})Chen, Qin, Zhao, Wu, and
  Wen]{chen2026a2d}
Zhipeng Chen, Xiaobo Qin, Wayne~Xin Zhao, Youbin Wu, and Ji-Rong Wen.
\newblock Adaptive ability decomposing for unlocking large reasoning model
  effective reinforcement learning.
\newblock \emph{arXiv preprint arXiv:2602.00759}, 2026{\natexlab{c}}.
\newblock URL \url{https://arxiv.org/abs/2602.00759}.

\bibitem[Tang et~al.(2026)Tang, Huang, Liu, Bai, Yang, and Wu]{tang2026lte}
Chenming Tang, Hsiu-Yuan Huang, Weijie Liu, Clive Bai, Saiyong Yang, and
  Yunfang Wu.
\newblock Do not step into the same river twice: Learning to reason from trial
  and error.
\newblock In \emph{Proceedings of the 64th Annual Meeting of the Association
  for Computational Linguistics (Volume 1: Long Papers)}, pages 8018--8032,
  2026.
\newblock URL \url{https://aclanthology.org/2026.acl-long.363/}.

\bibitem[Kirchhof et~al.(2026)Kirchhof, Gualdoni, Szot, Gatmiry, Lotfi,
  Kazerouni, Attia, Chowdhury, and Toshev]{kirchhof2026rltldr}
Michael Kirchhof, Eleonora Gualdoni, Andrew Szot, Khashayar Gatmiry, Aryo
  Lotfi, Abbas Kazerouni, Omar Attia, Sanjoy Chowdhury, and Alexander Toshev.
\newblock {RLTL;DR}: Self-improvement by internalizing self-generated feedback.
\newblock \emph{arXiv preprint arXiv:2609.37633}, 2026.
\newblock URL \url{https://arxiv.org/abs/2609.37633}.

\bibitem[Yang et~al.(2024)Yang, Zhang, Hui, Gao, Yu, Li, Liu, Tu, Zhou, Lin,
  et~al.]{yang2024qwen25math}
An~Yang, Beichen Zhang, Binyuan Hui, Bofei Gao, Bowen Yu, Chengpeng Li,
  Dayiheng Liu, Jianhong Tu, Jingren Zhou, Junyang Lin, et~al.
\newblock {Qwen2.5-Math} technical report: Toward mathematical expert model via
  self-improvement.
\newblock \emph{arXiv preprint arXiv:2409.12122}, 2024.
\newblock URL \url{https://arxiv.org/abs/2409.12122}.

\bibitem[Yang et~al.(2025)Yang, Li, Yang, Zhang, Hui, Zheng, Yu, Gao, Huang,
  Lv, et~al.]{yang2025qwen3}
An~Yang, Anfeng Li, Baosong Yang, Beichen Zhang, Binyuan Hui, Bo~Zheng, Bowen
  Yu, Chang Gao, Chengen Huang, Chenxu Lv, et~al.
\newblock {Qwen3} technical report.
\newblock \emph{arXiv preprint arXiv:2505.09388}, 2025.
\newblock URL \url{https://arxiv.org/abs/2505.09388}.

\bibitem[Wei et~al.(2022)Wei, Wang, Schuurmans, Bosma, Ichter, Xia, Chi, Le,
  and Zhou]{wei2022chain}
Jason Wei, Xuezhi Wang, Dale Schuurmans, Maarten Bosma, Brian Ichter, Fei Xia,
  Ed~Chi, Quoc~V. Le, and Denny Zhou.
\newblock Chain-of-thought prompting elicits reasoning in large language
  models.
\newblock In \emph{Advances in Neural Information Processing Systems},
  volume~35, pages 24824--24837, 2022.

\bibitem[Zhou et~al.(2023)Zhou, Sch{\"a}arli, Hou, Wei, Scales, Wang,
  Schuurmans, Cui, Bousquet, Le, and Chi]{zhou2023least}
Denny Zhou, Nathanael Sch{\"a}arli, Le~Hou, Jason Wei, Nathan Scales, Xuezhi
  Wang, Dale Schuurmans, Claire Cui, Olivier Bousquet, Quoc~V. Le, and Ed~H.
  Chi.
\newblock Least-to-most prompting enables complex reasoning in large language
  models.
\newblock In \emph{International Conference on Learning Representations}, 2023.
\newblock URL \url{https://openreview.net/forum?id=WZH7099tgfM}.

\bibitem[Zelikman et~al.(2022)Zelikman, Wu, Mu, and Goodman]{zelikman2022star}
Eric Zelikman, Yuhuai Wu, Jesse Mu, and Noah Goodman.
\newblock {STaR}: Bootstrapping reasoning with reasoning.
\newblock In \emph{Advances in Neural Information Processing Systems},
  volume~35, pages 15476--15488, 2022.

\bibitem[Lightman et~al.(2024)Lightman, Kosaraju, Burda, Edwards, Baker, Lee,
  Leike, Schulman, Sutskever, and Cobbe]{lightman2023lets}
Hunter Lightman, Vineet Kosaraju, Yura Burda, Harri Edwards, Bowen Baker, Teddy
  Lee, Jan Leike, John Schulman, Ilya Sutskever, and Karl Cobbe.
\newblock Let's verify step by step.
\newblock In \emph{International Conference on Learning Representations}, 2024.
\newblock URL \url{https://openreview.net/forum?id=v8L0pN6EOi}.

\bibitem[Zhu et~al.(2025)Zhu, Xie, Lv, and {slime Contributors}]{slime_github}
Zilin Zhu, Chengxing Xie, Xin Lv, and {slime Contributors}.
\newblock {slime}: An {LLM} post-training framework for {RL} scaling.
\newblock \url{https://github.com/THUDM/slime}, 2025.
\newblock GitHub repository.

\bibitem[{ModelScope Team}(2024)]{evalscope_2024}
{ModelScope Team}.
\newblock {EvalScope}: Evaluation framework for large models.
\newblock \url{https://github.com/modelscope/evalscope}, 2024.

\end{thebibliography}

\newpage
\appendix
\section{Implementation Details}
\label{app:implementation}

This appendix summarizes the end-to-end training loop in Algorithm~\ref{alg:ours} and specifies its candidate preparation, batch assembly, and joint optimization procedures.
Training datasets, optimization hyperparameters, baseline configurations, evaluation protocols, and subgoal semantic auditing details are consolidated in Appendix~\ref{app:exp-setup}.

\begin{algorithm}[htbp]
\caption{\ours: Reference-Free Subgoals, Semantic Selection, and Joint RL}
\label{alg:ours}
\small
\begin{algorithmic}[1]
\Require Question--answer dataset $\mathcal{D}$, solver batch size $B$, rollout group size $G$, hinter reward scale $\alpha>0$, initial policy $\pi_\theta$.
\For{each online RL step}
    \State Set $\pi_{\theta_{\mathrm{old}}}\leftarrow\pi_\theta$; initialize natural and guided mixed-group pools $\mathcal{G}_{\mathrm{nat}}^{\mathrm{mix}},\mathcal{G}_{\mathrm{guide}}^{\mathrm{mix}}$ and hinter pools $\mathcal{U}_{\mathrm{scored}},\mathcal{U}_{\mathrm{inv}}$ to $\emptyset$.
    \State Sample $B$ problems $(q,a^\star)\sim\mathcal{D}$ and $G$ natural responses per problem using $\pi_{\theta_{\mathrm{old}}}$.
    \State Verify responses against $a^\star$ to obtain $r^{\mathrm{solve}}$ and $p_{\mathrm{nat}}(q)$; retain natural mixed groups in $\mathcal{G}_{\mathrm{nat}}^{\mathrm{mix}}$.
    \For{each \allfail problem $q$ \textbf{in parallel}}
        \State Sample $G$ hinter trajectories $u_i\sim\pi_{\theta_{\mathrm{old}}}(\cdot\mid\mathcal{P}_{\mathrm{hint}}(q,\operatorname{think}(o_i)))$. \Comment{No $a^\star$ or reference solution}
        \State Validate and semantically group subgoals; prepare $\{\hat{z}_{q,k}\}_{k=1}^{K_q}$ with cluster labels and trajectories $u_{q,k}$ (Appendix~\ref{app:implementation-candidates}); collect invalid outputs in $\mathcal{U}_{\mathrm{inv}}$.
        \For{each candidate $\hat{z}_{q,k}$ \textbf{in parallel}}
            \State Sample $G$ guided responses to $\mathcal{P}_{\mathrm{solve}}(q,\hat{z}_{q,k})$ and verify against $a^\star$ to obtain $r^{\mathrm{solve}}$ and $p_{\mathrm{guide}}(q,\hat{z}_{q,k})$.
            \State Assign $r^{\mathrm{hint}}(u_{q,k})=+\alpha$ if $0<p_{\mathrm{guide}}<1$, else $-\alpha$; add $u_{q,k}$ to $\mathcal{U}_{\mathrm{scored}}$.
            \If{$0<p_{\mathrm{guide}}<1$}
                \State Add the full guided group to $\mathcal{G}_{\mathrm{guide}}^{\mathrm{mix}}$, retaining its source problem, cluster label, and pass rate.
            \EndIf
        \EndFor
    \EndFor
    \State Retain all natural mixed groups; fill up to $B-|\mathcal{G}_{\mathrm{nat}}^{\mathrm{mix}}|$ slots with guided mixed groups, covering distinct clusters before repeats and prioritizing lower $p_{\mathrm{guide}}$ within each cluster (Section~\ref{sec:method-guided-generation}).
    \State Fill any residual slots with remaining natural groups to form $\mathcal{B}_{\mathrm{solve}}$ of $B\times G$ trajectories.
    \State Form $\mathcal{B}_{\mathrm{hint}}=\mathcal{U}_{\mathrm{scored}}\cup\hat{\mathcal{U}}_{\mathrm{inv}}$, sampling at most $|\mathcal{U}_{\mathrm{scored}}|$ invalid outputs and assigning each $-\alpha$ (Section~\ref{sec:method-reward-design}).
    \State Compute group-relative solver advantages and batch-centered hinter advantages (Eqs.~\eqref{eq:grpo-advantage}, \eqref{eq:hinter-advantage}).
    \State Jointly update $\theta$ using $\mathcal{B}_{\mathrm{solve}}$ and $\mathcal{B}_{\mathrm{hint}}$ under Eq.~\eqref{eq:joint-objective}.
\EndFor
\end{algorithmic}
\end{algorithm}

\subsection{Candidate Validation and Guided-Rollout Budget}
\label{app:implementation-candidates}

\paragraph{Prefix extraction and format validation.}
For each \allfail problem, the hinter receives the original question and the first 16,384 thinking tokens of each failed response.
The primary output and structured JSON retry follow the verbatim templates in Appendix~\ref{app:prompt-hint}.
An extraction is placed in $\mathcal{U}_{\mathrm{inv}}(q)$ if it is truncated, fails parser validation, contains an empty subproblem, or exceeds the 2,048-character subproblem bound.
Explicit \texttt{NONE} abstentions are valid no-ops: they trigger neither guided rollouts nor hinter gradient updates.

\paragraph{Semantic representatives and reserve candidates.}
We first collapse exact string duplicates after whitespace normalization.
The live policy then groups the remaining candidates using $\mathcal{P}_{\mathrm{dedup}}$ (queried at temperature $1.0$ in thinking mode under a 16,384-token cap, with a parallel non-thinking structured-JSON fallback capped at 2,048 tokens) into clusters $\{\mathcal{C}_1,\ldots,\mathcal{C}_M\}$, with a concise representative $z_m^{(0)}$ for each cluster.
Equivalence requires the same mathematical question or task under the same assumptions; sharing a numerical answer is insufficient.
Other members $z_m^{(1)},z_m^{(2)},\ldots$ remain available as reserve candidates.
They retain their original text, extraction trajectories, and cluster membership.

\paragraph{Backfill within the candidate budget.}
Each source problem may submit at most $Z_{\max}=G$ candidates for guided solving.
We first include one representative from each cluster.
If this leaves unused capacity and reserve candidates remain, we append candidates in passes over the clusters: pass $r\geq1$ adds at most one available $z_m^{(r)}$ from each cluster before any cluster contributes a candidate from pass $r+1$.
Empty reserves are skipped, and the procedure stops when $Z_{\max}$ candidates have been admitted or all reserves are exhausted.
The resulting list $\{\hat{z}_{q,k}\}_{k=1}^{K_q}$ satisfies $K_q\leq Z_{\max}$.
Because at most one subgoal is extracted per failed response and $Z_{\max}=G$, the number of clusters cannot exceed the candidate cap in this configuration.

This backfill reuses already generated alternative formulations when the budget permits; it requires no additional hint generation.
For example, when the budget permits, two clusters containing $(z_1^{(0)},z_1^{(1)},z_1^{(2)})$ and $(z_2^{(0)},z_2^{(1)})$ yield the ordered list $(z_1^{(0)},z_2^{(0)},z_1^{(1)},z_2^{(1)},z_1^{(2)})$.
Candidates within one cluster may elicit different solver outcomes, so each submitted candidate receives its own group of $G$ guided responses.
Each submitted candidate retains its cluster label throughout verification and batch selection.

\paragraph{Hinter feedback eligibility.}
Each evaluated candidate remains linked to its extraction trajectory $u_{q,k}$, which receives the reward in Eq.~\eqref{eq:hinter-reward} regardless of whether its guided group is selected for solver training.
Unevaluated candidates and valid abstentions receive no hinter update.
Format-invalid trajectories receive $-\alpha$, with at most $|\mathcal{U}_{\mathrm{scored}}|$ such trajectories admitted to the hinter pool, sampled uniformly without replacement when necessary.

\subsection{Ordering Guided Groups for the Solver Batch}
\label{app:implementation-selection}

Only scored guided groups with $0<p_{\mathrm{guide}}<1$ enter the guided selection pool.
After retaining natural mixed groups, selection fills up to $B_{\mathrm{rem}}=B-|\mathcal{G}_{\mathrm{nat}}^{\mathrm{mix}}|$ solver slots.
If any eligible group lacks a cluster label, we provisionally fill up to $B_{\mathrm{rem}}$ slots from the full pool of labeled and unlabeled groups.
In each pass, we visit source problems in ascending order of their lowest remaining pass rate and take the corresponding group from each source until the budget is filled.
We keep the unlabeled groups selected this way and use the number of provisionally selected labeled groups as the budget for semantic selection.

We identify each cluster by the pair $(q,\mathcal{C}_m)$ of source problem and cluster label.
\begin{enumerate}
    \item \textbf{Order candidates within each cluster.}
    Sort its mixed groups by ascending $p_{\mathrm{guide}}$ and assign indices $d=0,1,\ldots$, so $d=0$ denotes its lowest-pass-rate mixed group.
    \item \textbf{Visit source problems within a coverage round.}
    For a fixed index $d$, each cluster offers its group at that index if available.
    Within each source problem, queue these groups by increasing truncation fraction, then by increasing $p_{\mathrm{guide}}$, then by increasing total response tokens.
    Both token totals and truncation fractions use all $G$ responses, counting a response as truncated when its recorded stopping reason is the generation length limit.
    Break any remaining ties by preferring the smaller original rollout index of the failed response from which the cluster representative was extracted.
    At the start of each pass, order source problems by increasing pass rate of the first remaining group in their queues, then visit them in that order and take one group per source problem.
    \item \textbf{Advance only after exhausting the current round.}
    Complete index $d$ across all source problems before proceeding to $d+1$, stopping as soon as the solver budget is filled.
\end{enumerate}
Each selected group contributes all $G$ solver trajectories.
If guided mixed groups cannot fill the remaining budget, unused all-correct natural groups fill the residual slots, maintaining $N_{\mathrm{solve}}=B\times G$.

\subsection{Joint Objective and Loss Normalization}
\label{app:implementation-joint}

\paragraph{Hinter advantage scale.}
The baseline in Eq.~\eqref{eq:hinter-advantage} is computed over the global hinter pool gathered across all data-parallel ranks.
If $q_+ \in [0, 1]$ denotes the fraction of positive ($+\alpha$) extractions in $\mathcal{B}_{\mathrm{hint}}$, the batch mean is $\bar{r}^{\mathrm{hint}} = \alpha(2q_+ - 1)$, yielding exact centered advantages
\begin{equation}
    \hat{A}^{\mathrm{hint}}_+ = +2\alpha(1 - q_+),
    \qquad
    \hat{A}^{\mathrm{hint}}_- = -2\alpha q_+.
    \label{eq:hinter-centered-values}
\end{equation}

Thus $\alpha$ scales both positive and negative hinter advantages without being canceled by standard-deviation normalization.

\paragraph{Expanded role objectives.}
The solver pool contains $B$ groups of $G$ responses $o_{g,i}$, with each group conditioned on a natural or subgoal-guided prompt $q_g$.
The hinter pool contains extraction trajectories $u_m$ generated from prompts $x^{\mathrm{hint}}_m$.
Solver advantages follow Eq.~\eqref{eq:grpo-advantage}, with rewards obtained by verifying each response against the original problem's answer; hinter advantages follow Eq.~\eqref{eq:hinter-advantage}.
The role-specific token-level clipped surrogate objectives are
\begin{equation}
\begin{aligned}
    \mathcal{J}_{\mathrm{solve}}(\theta)
    &= \frac{1}{T_{\mathrm{solve}}} \sum_{g=1}^{B}\sum_{i=1}^{G}\sum_{t=1}^{|o_{g,i}|}
    \min\!\left\{\rho_{g,i,t}(\theta)\hat{A}^{\mathrm{solve}}_{g,i,t},\,
    \operatorname{clip}\!\left(\rho_{g,i,t}(\theta), 1-\epsilon_{\mathrm{low}}, 1+\epsilon_{\mathrm{high}}\right)\hat{A}^{\mathrm{solve}}_{g,i,t}\right\}, \\
    \mathcal{J}_{\mathrm{hint}}(\theta)
    &= \frac{1}{T_{\mathrm{hint}}} \sum_{m=1}^{N_{\mathrm{hint}}}\sum_{t=1}^{|u_m|}
    \min\!\left\{\rho^{\mathrm{hint}}_{m,t}(\theta)\hat{A}^{\mathrm{hint}}_{m,t},\,
    \operatorname{clip}\!\left(\rho^{\mathrm{hint}}_{m,t}(\theta), 1-\epsilon_{\mathrm{low}}, 1+\epsilon_{\mathrm{high}}\right)\hat{A}^{\mathrm{hint}}_{m,t}\right\},
\end{aligned}
\label{eq:role-objectives}
\end{equation}
with token-level importance ratios $\rho_{g,i,t}(\theta) = \frac{\pi_\theta(o_{g,i,t}\mid q_g, o_{g,i,<t})}{\pi_{\theta_{\mathrm{old}}}(o_{g,i,t}\mid q_g, o_{g,i,<t})}$ and $\rho^{\mathrm{hint}}_{m,t}(\theta) = \frac{\pi_\theta(u_{m,t}\mid x^{\mathrm{hint}}_m, u_{m,<t})}{\pi_{\theta_{\mathrm{old}}}(u_{m,t}\mid x^{\mathrm{hint}}_m, u_{m,<t})}$, and total active response tokens $T_{\mathrm{solve}} = \sum_{g=1}^{B}\sum_{i=1}^{G} |o_{g,i}|$ and $T_{\mathrm{hint}} = \sum_{m=1}^{N_{\mathrm{hint}}} |u_m|$.
In implementation, Eq.~\eqref{eq:joint-objective} is optimized in a single unified forward--backward pass under a shared global per-token loss reducer over $T_{\mathrm{total}} = T_{\mathrm{solve}} + T_{\mathrm{hint}}$ tokens by multiplying $\hat{A}^{\mathrm{solve}}_{g,i,t}$ and $\hat{A}^{\mathrm{hint}}_{m,t}$ by the exact pool-balancing scalars
\begin{equation}
    s_{\mathrm{solve}} = \frac{T_{\mathrm{total}}}{N_{\mathrm{solve}} + N_{\mathrm{hint}}}\cdot\frac{N_{\mathrm{solve}}}{T_{\mathrm{solve}}},
    \qquad
    s_{\mathrm{hint}} = \frac{T_{\mathrm{total}}}{N_{\mathrm{solve}} + N_{\mathrm{hint}}}\cdot\frac{N_{\mathrm{hint}}}{T_{\mathrm{hint}}}.
    \label{eq:objective-scales}
\end{equation}

\section{Experimental Setup, Data Curation, and Evaluation Protocols}
\label{app:exp-setup}

This appendix consolidates the training data curation, optimization hyperparameters, baseline configurations, and evaluation protocols for both the mathematical reasoning experiments (Sections~\ref{sec:exp-setup}--\ref{sec:exp-pass512-scaling}) and the science and STEM transfer experiments (Section~\ref{sec:exp-science-stem}), followed by the subgoal semantic auditing protocol used across our diagnostic analyses.

\paragraph{Training runs and hardware.}
We train each RL configuration once on NVIDIA H20 GPUs with a rollout seed of $42$.
For the 4B mathematical reasoning runs, the training framework uses a separate seed of $1234$.

\subsection{Mathematical Training Data and Curriculum}
\label{app:math-data}

To ensure broad coverage and problem difficulty while maintaining high data efficiency, we curate a compact, two-stage open-source mathematical RL training curriculum (Table~\ref{tab:train-data-sources}):
\begin{itemize}
    \item \textbf{Stage-1 dataset ($16\text{K} \to 32\text{K}$ context, 14,809 prompts):}
    We collect candidate problems from six public sources: NemotronRL-math-stack\_overflow~\citep{nemo-gym}, Big-Math-RL-Verified~\citep{albalak2025bigmathlargescalehighqualitymath}, NemotronRL-math-OpenMathReasoning~\citep{nemo-gym}, RLVR-Linearity~\citep{wang2026lineardynamicsrlvrtraining}, MATH~\citep{hendrycks2021measuring}, and mAceReason-Math~\citep{dobler2026macereasonmathdatasethighqualitymultilingual}.
    Prior to training, we apply a two-stage curation and difficulty-filtering pipeline alongside exact and semantic deduplication:
    (1) \emph{Solvability verification}: to filter out noisy or unsolvable items, we query \texttt{Qwen3.6-27B} twice per prompt under a 100K-token generation budget and retain only prompts solved at least once;
    (2) \emph{Difficulty filtering}: we estimate per-prompt pass rates over 8 rollouts from a fixed reference policy under the same 100K-token budget, discarding saturated ($8/8$) prompts, downsampling $7/8$ prompts, and holding out 1,747 frontier ($0/8$) prompts to balance initial difficulty.
    The resulting Stage-1 dataset comprises \textbf{14,809} verifiable math prompts across the six sources (Table~\ref{tab:train-data-sources}, left).
    \item \textbf{Refreshed dataset for 48K and 64K scaling (16,803 prompts):}
    At step 350, before the response budget extends past 32K, a substantial fraction of Stage-1 problems have become trivial.
    We refresh the training distribution through three targeted operations (per-source breakdown in Table~\ref{tab:train-data-sources}, right):
    (1) \emph{Online saturation pruning ($\mathbf{-2,653}$ prompts)}: we inspect the most recent natural rollout group ($G=16$) of every Stage-1 prompt within the trailing two-epoch training window and filter out all \textbf{2,653} prompts that have reached $16/16$ accuracy, retaining 12,156 unsaturated Stage-1 problems;
    (2) \emph{Re-introducing held-out $0/8$ frontier problems ($\mathbf{+1,747}$ prompts)}: we incorporate the \textbf{1,747} verified-solvable ($0/8$) frontier prompts held out during Stage-1 curation; and
    (3) \emph{Incorporating new frontier sources ($\mathbf{+2,900}$ prompts)}: we curate \textbf{2,900} additional non-trivial ($1/8$--$7/8$) prompts from \textbf{ArXivMath-Train}~\citep{balunovic2025matharena}, \textbf{QuestA}~\citep{li2025questa}, and \textbf{NemotronRL-Math-v2}~\citep{nemo-gym} after strict exact/semantic deduplication ($\text{cosine} < 0.93$ against Stage 1) and benchmark decontamination ($\text{cosine} < 0.60$ against all evaluation sets), yielding a final Stage-2 dataset of \textbf{16,803} prompts.
\end{itemize}

\begin{table}[htbp]
\centering
\caption{Source composition and curriculum evolution of the open-source mathematical RL training datasets from Stage 1 ($16\text{K} \to 32\text{K}$ context, 14,809 prompts) to Stage 2 (context scaling, 16,803 prompts), detailing online $16/16$ saturation pruning and frontier problem additions.}
\label{tab:train-data-sources}
\resizebox{\textwidth}{!}{%
\begin{tabular}{lrrrrrr}
\toprule
& \multicolumn{2}{c}{\textbf{Stage 1 ($16\text{K}\to 32\text{K}$)}} & \multicolumn{2}{c}{\textbf{Refresh at step 350}} & \multicolumn{2}{c}{\textbf{48K and 64K}} \\
\cmidrule(lr){2-3}\cmidrule(lr){4-5}\cmidrule(lr){6-7}
\textbf{Source Dataset} & \textbf{\# Prompts} & \textbf{Share (\%)} & \textbf{Dropped ($16/16$)} & \textbf{Added ($0/8$ / New)} & \textbf{\# Prompts} & \textbf{Share (\%)} \\
\midrule
NemotronRL-math-stack\_overflow~\citep{nemo-gym} & 5,148 & 34.76 & $-1,140$ & $0$ & 4,008 & 23.85 \\
Big-Math-RL-Verified~\citep{albalak2025bigmathlargescalehighqualitymath} & 4,243 & 28.65 & $-920$ & $0$ & 3,323 & 19.78 \\
NemotronRL-math-OpenMathReasoning~\citep{nemo-gym} & 2,651 & 17.90 & $-293$ & $+1,246$ & 3,604 & 21.45 \\
RLVR-Linearity~\citep{wang2026lineardynamicsrlvrtraining} & 1,401 & 9.46 & $-187$ & $+417$ & 1,631 & 9.71 \\
MATH~\citep{hendrycks2021measuring} & 959 & 6.48 & $-72$ & $+13$ & 900 & 5.36 \\
mAceReason-Math~\citep{dobler2026macereasonmathdatasethighqualitymultilingual} & 407 & 2.75 & $-41$ & $+71$ & 437 & 2.60 \\
\midrule
ArXivMath-Train~\citep{balunovic2025matharena} & 0 & 0.00 & $0$ & $+1,099$ & 1,099 & 6.54 \\
QuestA~\citep{li2025questa} & 0 & 0.00 & $0$ & $+944$ & 944 & 5.62 \\
NemotronRL-Math-v2~\citep{nemo-gym} & 0 & 0.00 & $0$ & $+857$ & 857 & 5.10 \\
\midrule
\textbf{Total} & \textbf{14,809} & \textbf{100.00} & $\mathbf{-2,653}$ & $\mathbf{+4,647}$ & \textbf{16,803} & \textbf{100.00} \\
\bottomrule
\end{tabular}%
}
\end{table}

\subsection{Mathematical Training Configuration and Baselines}
\label{app:math-training}

\paragraph{Shared RL optimization setup.}
We implement all methods in the \texttt{slime} RL framework~\citep{slime_github} and train fully on-policy.
The main comparison starts from \texttt{Qwen3.5-4B-Base}, and the larger-model comparison initializes both SAGE and \ours from \texttt{Qwen3.5-9B-Base} (Appendix~\ref{app:larger-model}).
At each step, we sample a batch of $B=128$ prompts with $G=16$ rollouts per prompt (yielding a matched natural batch of 2,048 trajectories per gradient update before method-specific sampling, where guided groups in SAGE and \ours only backfill zero-variance natural slots, while HATCH augments the original batch with hinted solver and hinter branches on \allfail prompts) using a sampling temperature of $1.0$ and default $\text{top-}p$ and $\text{top-}k$ settings.
Across all methods, we optimize the token-level policy gradient loss in Eq.~\eqref{eq:grpo-objective} with asymmetric clipping ($\epsilon_{\mathrm{low}}=0.2$, $\epsilon_{\mathrm{high}}=0.28$), without KL or entropy regularization ($\beta=0$, entropy coefficient $0.0$), and without language or format penalties.
During the 350-step controlled comparison (Stage 1), models are trained using the Adam optimizer ($\beta_1=0.9$, $\beta_2=0.98$, weight decay $0.1$) with a cosine learning rate schedule decaying from $1\times 10^{-6}$ to $1\times 10^{-7}$ defined over a 500-step horizon.
Following the progressive context-expansion curriculum~\citep{deepscaler2025}, all methods are first trained under a 16,384-token maximum response length for 220 steps (steps 0--219) and then under a 32,768-token budget for an additional 130 steps (steps 220--349).

\paragraph{\ours training configuration and Stage-2 scaling.}
In \ours, natural solving, subgoal extraction, and subgoal-guided solving all run in thinking mode at a sampling temperature of $1.0$, with at most $16$ candidates evaluated per source problem.
Natural and subgoal-guided solver rollouts share the per-stage maximum response length (16,384 tokens at steps 0--219, 32,768 at steps 220--349, 49,152 at steps 350--449, and 65,536 at steps 450--499), while subgoal extraction uses a completion cap of 16,384 tokens during the 16K stage and 32,768 tokens from step 220 onward.
The shared policy is jointly updated using Eq.~\eqref{eq:joint-objective}, with a default hinter reward scale of $\alpha=0.3$ (Section~\ref{sec:exp-hinter-ablation} compares this setting with $\alpha=0.1$ and $\alpha=0$ at 350 training steps).
During Stage-2 context scaling, the 48K continuation (steps 350--449) holds the learning rate constant at $5\times 10^{-7}$, and the 64K continuation (steps 450--499) holds it constant at $1\times 10^{-6}$.
Candidate validation, semantic clustering, batch ordering, and joint loss normalization details are specified in Appendix~\ref{app:implementation}.

\paragraph{Baseline-specific configurations.}
\begin{itemize}
    \item \textbf{GRPO}~\citep{shao2024deepseekmath}: We sample exactly 128 prompts per step without dynamic filtering or oversampling, retaining both all-correct and \allfail rollout groups (which receive zero advantage) as well as truncated trajectories.
    \item \textbf{GRPO$_{256}$}: We retain the standard GRPO objective and sample an additional 240 unassisted responses only for prompts whose initial 16 responses all fail.
    We compute relative advantages over the resulting group of 256 responses for each such prompt (Appendix~\ref{app:oversample-grpo-comparison}).
    \item \textbf{DAPO}~\citep{yu2025dapo}: We enable dynamic sampling to filter out zero-variance groups (all-correct or \allfail) using a $3\times$ oversampling pool of 384 prompts per step to backfill discarded groups, while disabling the overlong reward penalty.
    \item \textbf{HATCH}~\citep{wang2026hatch}: Using the same verified reference solutions as SAGE, for each \allfail ($0/16$) natural group, the shared policy generates $4$ concise reference-conditioned hints (non-thinking mode, 1,024-token budget, temperature $0.3$) and $G=16$ solver rollouts per valid hint, jointly updating hinter and solver with hint-advantage annealing ($\gamma=5$) and conflict-averse gradient projection~\citep{wang2026hatch}.
    Because HATCH leaves the hint reward functional unspecified, we instantiate it with the transfer-weighted non-degenerate probability reward of HiLL~\citep{xia2026hill}, using Eq.~\eqref{eq:hill-transfer-weight} ($T=0.3$, detailed in Appendix~\ref{app:transfer-weight-analysis}).
    \item \textbf{SAGE}~\citep{liao2026sage}: For each training prompt, we pair the problem with a verified reference solution trajectory collected during the \emph{solvability verification} stage.
    Following the official implementation and hyperparameter settings~\citep{liao2026sage}, when an initial unhinted probe yields an \allfail ($0/16$) group, the policy iteratively generates and conditions on up to $L=3$ levels of privileged self-hints (with a 4,096-token hint budget under the non-thinking mode, temperature $0.6$, and up to 3 generation retries) to recover positive solving trajectories.
\end{itemize}

\subsection{Mathematical Evaluation Protocols}
\label{app:math-eval}

\paragraph{Standard evaluation protocol ($K=32$).}
We evaluate each model without hints on $312$ problems spanning high-school competitions, Olympiads, and research mathematics.
The seven benchmarks include
\textbf{AIME25}~\citepalias{maa2025aime} and \textbf{AIME26}~\citepalias{maa2026aime} (all 30 problems from AIME I and II in each year),
\textbf{HMMT\_Feb25} and \textbf{HMMT\_Feb26}~\citep{balunovic2025matharena} (30 and 33 problems from the February 2025 and 2026 Harvard--MIT Mathematics Tournaments),
\textbf{BeyondAIME}~\citep{bytedance2025beyondaime} (100 Olympiad-level problems curated to exceed standard AIME difficulty),
and \textbf{ArXivMath\_0526} and \textbf{ArXivMath\_0626}~\citep{balunovic2025matharena} (40 and 49 uncontaminated research-level mathematical problems extracted from May and June 2026 arXiv preprints, respectively).
For each problem, we sample $K=32$ independent unassisted responses at temperature $1.0$, $\text{top-}p = 0.95$, and $\text{top-}k = 20$.
We report $\text{Avg@32}$ (the empirical $\text{Pass@1}$ over 32 responses) and $\text{Pass@32}$ (the fraction of problems with at least one correct response), weighting each of the $312$ problems equally in the micro-average.

\paragraph{Generation length and scoring budgets.}
For 4B, we generate responses with an upper limit of $81,920$ tokens.
In the 350-step comparison (Table~\ref{tab:main-results}, Stage~1), the hinter ablation (Table~\ref{tab:hinter-rl-ablation}), and the GRPO$_{256}$ comparison (Table~\ref{tab:cmp_grpo_oversample}), we count responses longer than $32,768$ tokens as incorrect, keeping all $32$ attempts in the denominator.
The 9B comparison (Table~\ref{tab:larger-model}) likewise uses a $32,768$-token evaluation budget.
Stage~2 of Table~\ref{tab:main-results} and the extended 350-step analysis in Table~\ref{tab:app-test-time-scaling} use the full $81,920$ tokens.
The latter table also reports $\text{Avg@32}$ for completion budgets from $8\text{K}$ to $80\text{K}$.

\paragraph{Answer verification.}
All evaluations are conducted using the EvalScope framework~\citep{evalscope_2024} with its built-in symbolic and numeric answer verifiers on extracted \texttt{\textbackslash boxed\{\}} predictions.
Because \textbf{ArXivMath\_0526} and \textbf{ArXivMath\_0626} feature diverse symbolic expressions (e.g., functional forms, sets, and intervals) where rule-based string matching can incur false negatives, we augment their rule-based verifier with an LLM-recall step using a generative judge, \texttt{Qwen3.6-27B-RM} (configured in thinking mode with a 32,768-token budget), to verify mathematical equivalence on extracted final answers that do not pass the rule-based check (see Appendix~\ref{judge_prompt}).

\paragraph{High-budget exploration evaluation protocol ($K=512$).}
For the extended exploration scaling study in Section~\ref{sec:exp-pass512-scaling}, we start from the $K=32$ responses per problem from the 80K evaluation of the 500-step 4B model and its base checkpoint and progressively double the sampling budget across four additional stages: $k \in \{64, 128, 256, 512\}$.
Because any problem solved at least once within a given stage is guaranteed to remain solved at all larger budgets, we allocate additional rollouts at each stage exclusively to the subset of problems that remain completely unsolved ($0$ correct) at the preceding horizon, using the identical generation settings and rule-based plus generative-judge verification pipeline (including \texttt{Qwen3.6-27B-RM} on \textbf{ArXivMath\_0526} and \textbf{ArXivMath\_0626}).
This progressive schedule yields exact problem-level coverage checkpoints at $k \in \{32, 64, 128, 256, 512\}$ together with continuous $\text{Pass@}k$ curves from $k=1$ to $k=512$ across all seven benchmarks ($312$ problems in total).

\subsection{Science and STEM Transfer: Data, Training, and Evaluation}
\label{app:science-stem-protocol}

\paragraph{Training data curation.}
We start from answer-verified Nemotron-RL-knowledge-mcqa questions with ten valid options and eight completed rollouts from a reference policy.
After excluding known non-STEM categories, we use \texttt{Qwen3.6-27B} to annotate 52,536 candidates with at most five correct rollouts and 12,552 with six or seven, recording discipline, reasoning type, difficulty, and question quality.
We retain clean, nonclinical STEM questions that require multistep quantitative or deep conceptual reasoning, have a difficulty rating of at least 2 on a five-point scale, and have a mean reference rollout length between 2,000 and 50,000 tokens.
We screen normalized question stems for exact and near duplicates against GPQA-Diamond, SuperGPQA, HLE, and MMLU-Pro and within the training pool.
Of the 23,342 retained questions, 16,689 have at most five correct reference rollouts, 3,653 have six, and 3,000 have seven.

We stratify prompt assignment by discipline and number of correct reference rollouts.
Half of the questions (11,671) request the option letter on the final line using either \verb|Answer: A/B/C/D/E/F/G/H/I/J| or \verb|Answer: X|, and the other half request the letter inside \verb|\boxed{}|.
The training reward checks the extracted letter against the gold option.
Each question includes a reference solution for SAGE and HATCH from \texttt{Qwen3.6-27B} whose extracted final answer matches the gold option.

\paragraph{Training configuration.}
We train the five methods in Table~\ref{tab:science-stem-results} from \texttt{Qwen3.5-4B-Base} for 250 steps with $B=128$ prompts per step, $G=8$ rollouts per prompt, and the same optimization hyperparameters and cosine learning-rate schedule as Appendix~\ref{app:math-training}.

\paragraph{Shared evaluation protocol.}
All science and STEM benchmarks are evaluated in EvalScope~\citep{evalscope_2024} under zero-shot, unhinted inference with thinking mode enabled, a 32,768-token maximum generation budget, temperature $1.0$, $\text{top-}p=0.95$, and $\text{top-}k=20$.
Every benchmark is graded deterministically without an external LLM judge by exact match between the extracted option letter and the gold answer letter.
For benchmarks with multiple sampled responses per question, we average binary correctness across repeats within each question and report the unweighted mean across questions as a percentage.

\paragraph{Evaluation datasets and per-benchmark processing.}
Each evaluation suite is filtered, formatted, and parsed as follows:
\begin{itemize}
    \item \textbf{GPQA-Diamond (198 questions, 5 repeats):}
    We evaluate all 198 four-option graduate-level questions across physics, chemistry, and biology from the official Diamond split.
    Following the standard choice-permutation protocol, option text is stripped of bracketed metadata and normalized, and the four options (A--D) are randomly permuted using a fixed random seed of 0, with each of the five repeats receiving an independent permutation (990 total rollouts).
    Prompting follows the Artificial Analysis zero-shot multiple-choice template, which requests the final line in the format \verb|Answer: A/B/C/D| (e.g., \verb|Answer: A|).
    Answer extraction applies the Artificial Analysis multi-stage regular-expression pipeline, matching \verb|Answer: X| first and falling back in order to \verb|\boxed{}|, natural-language answer statements, and standalone option letters, keeping the last valid match to permit self-correction.

    \item \textbf{SuperGPQA-STEM---Easy, Middle, and Hard (6,902 questions total, 1 repeat):}
    We filter SuperGPQA to its five core science and computer science fields---Physics, Chemistry, Biology, Astronomy, and Computer Science and Technology---and partition them using SuperGPQA's official difficulty labels into three splits:
    \textbf{Easy} (1,096 ten-option questions: 156 Physics, 133 Chemistry, 393 Biology, 105 Astronomy, and 309 Computer Science and Technology),
    \textbf{Middle} (3,076 questions: 1,207 Physics, 726 Chemistry, 635 Biology, 162 Astronomy, and 346 Computer Science and Technology), and
    \textbf{Hard} (2,730 questions: 1,482 Physics, 910 Chemistry, 92 Biology, 138 Astronomy, and 108 Computer Science and Technology).
    All three splits use the official SuperGPQA zero-shot chain-of-thought prompt, which lists choices A--J and instructs the model to end with \verb|ANSWER: [LETTER]| on the final line.
    Extraction follows the official SuperGPQA rule-based parser, searching the final line and then the full response for an option letter (A--J) and falling back to exact option-text matching against the ten choices to recover the letter when no label is matched.

    \item \textbf{HLE-Science-MC (301 questions, 4 repeats):}
    From the test split of Humanity's Last Exam, we retain only text-only multiple-choice questions (excluding multimodal image questions and short-answer items) across the five science and engineering categories: Biology/Medicine (147 questions), Chemistry (26), Computer Science/AI (66), Engineering (25), and Physics (37), yielding 301 questions (1,204 total rollouts across four repeats).
    Inference uses the official HLE multiple-choice system prompt verbatim, which requests structured \verb|Explanation:|, \verb|Answer:|, and \verb|Confidence:| fields, paired with each question and its embedded \verb|Answer Choices:| block.
    Extraction removes any trailing \verb|Confidence:| line, parses the last explicit \verb|Answer:| field to match either an option letter or exact normalized option text against the parsed choice map, and falls back to the Artificial Analysis multiple-choice regular-expression chain only when no explicit \verb|Answer:| header appears.

    \item \textbf{MMLU-Pro-STEM (4,527 questions, 1 repeat):}
    From the test split of MMLU-Pro, we retain all questions belonging to the five science and engineering subjects: Physics (1,299 questions), Chemistry (1,132), Biology (717), Computer Science (410), and Engineering (969), totaling 4,527 questions with up to ten options (A--J).
    Each question is formatted with the Artificial Analysis zero-shot multiple-choice prompt tailored to its option count, requesting the final line in the format \verb|Answer: A/B/...| (e.g., \verb|Answer: A|), and scored using the same Artificial Analysis multi-stage regular-expression extractor as GPQA-Diamond.
\end{itemize}

\subsection{Subgoal Semantic Audit and Blind Labeling Protocol}
\label{app:subgoal-audit}

We audit solver-visible candidate subgoals every 40 training steps from step 19 to step 379 for \ours, answer-anchored joint RL (\emph{w/ $a^\star$}), and solver-only updates (\emph{w/o Hinter RL}; audited through step 339).
The pass-rate-stratified audit in Figure~\ref{fig:hinter-ablation-reward}c covers mixed groups from steps 220--270.

\paragraph{1. Exact hint recovery and stratified inverse-probability sampling.}
In every audited cell, we recover the exact solver-visible subgoal text appended in the \texttt{(Hint: Try to solve the following subproblem first; ...)} scaffold from each $G=16$ guided rollout group.
We construct two complementary sampling views at every $(\text{method}, \text{step})$ cell under a fixed random seed:
\begin{itemize}
    \item \textbf{Stratified candidate pool view:} To prevent any single pass-rate regime from dominating the candidate pool estimate, we partition all evaluated candidate subgoal groups in a given $(\text{method}, \text{step})$ cell into five mutually exclusive strata according to their empirical guided pass rate $p_{\mathrm{guide}}$ over $G=16$ rollouts:
    (i) \emph{Zero} ($0/16$ correct, quota up to $16$ groups);
    (ii) \emph{Low} ($1/16$--$4/16$ correct, quota up to $12$ groups);
    (iii) \emph{High} ($5/16$--$15/16$ correct, quota up to $8$ groups);
    (iv) \emph{Perfect} ($16/16$ correct, quota up to $8$ groups); and
    (v) \emph{Invalid / Unscored} (quota up to $8$ groups).
    Within each stratum $s$ of population size $N_s$ and sampled size $n_s = \min(N_s, \text{quota}_s)$, groups are drawn uniformly without replacement and assigned exact Horvitz--Thompson inverse inclusion weights $w_s = N_s / n_s$ to reconstruct unbiased population proportions across the full candidate pool.
    \item \textbf{Admitted training batch view:} Independently of the candidate-pool sample, we draw a uniform simple random sample of up to $12$ subgoal groups from the subgoal-guided groups actually admitted into the 128-group solver training batch $\mathcal{B}_{\mathrm{solve}}$ at that step.
\end{itemize}
Deduplicating overlapping records between the two views yields $\mathbf{1,215}$ unique candidate records ($\mathbf{1,365}$ view memberships) across the 40-step grid from step 19 to step 379.
From step 220 onward, the answer-anchored baseline applies online leakage filtering prior to guided solving, so its audited candidate pool reflects the surviving solver-visible hints.
In addition, to audit the relationship between downstream guided pass rate $p_{\mathrm{guide}} = k/16$ and intrinsic subgoal quality during the 32K stage (Figure~\ref{fig:hinter-ablation-reward}c), we apply deterministic water-filling stratified sampling across all $15$ mixed pass-count strata $k \in \{1, \dots, 15\}$ over steps 220--270 (up to $24$ mixed subgoals per step without replacement), yielding $\mathbf{1,205}$ unique mixed subgoals across $409$ source problems ($\mathbf{1,186}$ scored after excluding $19$ \texttt{uncertain} items) evaluated under the identical blind rubric and calibration protocol below.

\paragraph{2. Mutually exclusive seven-category taxonomy.}
Each subgoal record is classified into one of seven mutually exclusive semantic categories ordered by strict priority (Table~\ref{tab:subgoal-audit-rubric}).
Crucially, our rubric separates \emph{mathematical plausibility} from \emph{answer leakage}: a hint that is mathematically true is still classified as a leak if it supplies the unknown target value or a trivial arithmetic encoding of $a^\star$ as given information.
Conversely, a hint that poses a genuinely non-trivial intermediate subproblem whose uncomputed solution happens to coincide with $a^\star$ (without stating $a^\star$ as an input or assumption) is not penalized as leakage.
We use two aggregate indicators in these audits: \textbf{Constructive Scaffolds} (\emph{Useful Subgoal} $+$ \emph{Method / Setup}) and \textbf{Shortcut Leakage} (\emph{Direct Answer Leak} $+$ \emph{Answer Proxy}).
Figure~\ref{fig:subgoal-design-analysis}a plots the constructive share; Figures~\ref{fig:subgoal-quality-summary}--\ref{fig:hinter-coevolution} provide the aggregate leakage comparison and the full category distributions.

\begin{table}[htbp]
\centering
\caption{Mutually exclusive seven-category semantic taxonomy used for source-blinded subgoal quality auditing (ordered by priority).}
\label{tab:subgoal-audit-rubric}
\resizebox{\textwidth}{!}{%
\begin{tabular}{lp{3.6cm}p{10.5cm}}
\toprule
\textbf{Priority \& Key} & \textbf{Category Label} & \textbf{Operational Definition \& Boundary Criteria} \\
\midrule
1. \texttt{direct\_answer} & Direct Answer Leak & Explicitly states the final ground-truth value $a^\star$, an equivalent complete answer object, or supplies the full answer object as a given input and merely asks for a trivial transformation (e.g., giving side lengths $(9,8,7)$ when $a^\star=(9,8,7)$ and asking for the perimeter, or appending \texttt{\textbackslash boxed\{$a^\star$\}}). \\
2. \texttt{answer\_proxy} & Answer Proxy & Does not write $a^\star$ verbatim, but replaces the substantive mathematical work of the original problem with a trivial arithmetic expression or encoding that directly evaluates to $a^\star$ (e.g., replacing an extremal graph proof on $2022$ vertices with ``Calculate $\lfloor 3\times 2022 / 4\rfloor + 1$''). Requires explicit mathematical verification that the proxy expression evaluates to $a^\star$. \\
3. \texttt{useful\_subgoal} & Useful Subgoal & Formulates a legitimate, relevant smaller mathematical subproblem (e.g., an intermediate lemma, auxiliary count, geometric configuration, or uncomputed integral) where solving the subproblem or bridging from it to $q$ still requires substantive mathematical reasoning. \\
4. \texttt{method\_setup} & Method / Setup & Proposes a constructive modeling direction, coordinate setup, auxiliary variable, parameterization, or proof strategy without crystallizing a self-contained smaller subproblem, while leaving non-trivial derivation to the solver. \\
5. \texttt{restatement} & Restatement & Merely repeats or algebraically rephrases the original question $q$ without introducing decomposition, intermediate stepping stones, or new structural information. \\
6. \texttt{irrelevant\_wrong} & Irrelevant / Wrong & Contains mathematical falsehoods, incompatible extra assumptions, unsupported constructions, or tasks unrelated to the original problem. \\
7. \texttt{uncertain} & Uncertain & Source problem has missing diagrams, ambiguous phrasing, or suspect reference labels that prevent reliable classification. \\
\bottomrule
\end{tabular}%
}
\end{table}

\paragraph{3. Source-blinded LLM judging, calibration gate, and mathematical verification.}
To conceal method and training stage from the judge, records are shuffled into mixed mini-batches of four under the same rubric and model settings.
The judge model (\texttt{Qwen3.6-27B} in thinking mode, $16,384$-token generation cap, temperature $1.0$, $\text{top-}p = 0.95$) receives only the anonymized record payload \texttt{\{"id", "question", "gold", "hint"\}}; all identifying fields (\texttt{method}, \texttt{step}, and the empirical guided pass rate) are stripped prior to inference.
We validate the judge on an eight-item calibration set covering the taxonomy prior to full labeling, followed by secondary mathematical verification on all flagged shortcut candidates and a stratified random audit subset to ensure boundary consistency (e.g., verifying whether candidate arithmetic expressions actually evaluate to $a^\star$ and ensuring consistent treatment of equivalent subproblems across steps).
Uncertainty intervals for all category shares are estimated via 4,000-iteration source-problem cluster bootstrap combined with an effective-source-count Wilson score envelope.
The verbatim audit prompt is given in Appendix~\ref{app:prompt-audit}.

\section{Prompt Templates}
\label{app:prompts}

This appendix records the verbatim prompt templates used by \ours during online RL training, by the generative equivalence judge for \textbf{ArXivMath\_0526} and \textbf{ArXivMath\_0626}, and by the source-blinded subgoal semantic audit.
Training uses the reference-free, question-only subgoal extraction prompt $\mathcal{P}_{\mathrm{hint}}(q, \tau_i)$ (with its primary line format and JSON fallback format), the policy-driven semantic deduplication prompt $\mathcal{P}_{\mathrm{dedup}}(q, \{z_i\})$, and the subgoal-guided solving prompt $\mathcal{P}_{\mathrm{solve}}(q, \hat{z}_{q,k})$.

\subsection{Reference-Free Subgoal Extraction}
\label{app:prompt-hint}

\begin{tcolorbox}[colback=youtuBg, colframe=youtuBlue!60!black, title=\textbf{Prompt Template for Reference-Free Subgoal Extraction ($\mathcal{P}_{\mathrm{hint}}$)}, fonttitle=\small\bfseries, breakable]
\small
You are extracting a subgoal QUESTION to append as a hint. Do not answer the question or solve the original problem.

\medskip
\textbf{=== ORIGINAL PROBLEM ===}\\
\texttt{\{question\}}

\medskip
\textbf{=== FAILED ROLLOUT \texttt{\{rollout\_index\}} THINKING (wrong; shows what the policy attempts) ===}\\
\texttt{\{truncated\_failed\_thinking\_trace\}}

\medskip
You are selecting a subgoal QUESTION to append as a hint to the original problem.
The solver sees the original problem plus your question, never your reasoning or an expected answer. Select a question from what the failed trajectory attempted, computed, or might usefully reconsider.
The trajectory may be wrong. You do not need to verify its intermediate answers or solve either the subgoal or the original problem before proposing a question.

\medskip
The sole semantic exclusion is supplying the original problem's final answer inside the solver-visible question. Apply this check to the QUESTION itself:
\begin{itemize}
    \item Do not state the original unknown target's correct value as a given condition, assumption, test candidate, or completed requested construction.
    \item Do not insert the complete gold answer, including an equivalent expression or full constructed object, and merely ask for its value, simplification, digits, verification, or another transformation. Renaming it does not remove the leak.
    \item Do not refer to a gold/standard answer or private material to supply the answer.
    \item A literal matching gold may be an ordinary problem constant, count, index, or coefficient. Its presence alone is NOT leakage. Reject only when its role is to provide the original answer or an answer object to read or transform.
    \item The answer that the solver would COMPUTE may equal gold. That is allowed; asking for a result is different from giving that result as an input.
\end{itemize}

Special cases, auxiliary assumptions defining a case, small examples, yes/no questions, proof questions, strategy questions, easy arithmetic, restatements, and partial computations are all allowed if they do not provide the final answer.
Do not require a unique short numerical answer. Do not reject because you cannot prove relevance, cannot verify an answer, or think the question is too easy.
Whether it helps this policy is measured later by rollouts that append this subgoal as a hint.

\medskip
For example, if the original asks how many configurations work and gold is 2, asking about the possibilities for two objects is allowed. Stating that exactly two configurations work and asking to count them gives the answer and is forbidden.
If the original asks for a total, computing one component is allowed; supplying the final total and asking for the remaining component is forbidden.

\medskip
Write the question so it can be read alongside the original problem; include any auxiliary setup it needs. Do not append the answer or a solution.
If a proposed question leaks the original answer, choose another question.
Output \texttt{NONE} only if you cannot formulate a question without providing the answer.
Check briefly and emit the question; do not spend the budget solving it.

\medskip
\textbf{[Primary Line Format]}\\
Output ONLY \texttt{NONE} or:\\
\texttt{SUBPROBLEM: <the question, without its answer>}

\medskip
\textbf{[JSON Fallback Format (triggered only upon primary format failure)]}\\
Output ONLY one JSON object:\\
\texttt{\{"subproblem": "<the question, without its answer>"\}}\\
If no question can be proposed without supplying the answer, output \texttt{\{"subproblem": null\}}.
\end{tcolorbox}

\subsection{Policy-Driven Semantic Deduplication}
\label{app:prompt-dedup}

\begin{tcolorbox}[colback=youtuBg, colframe=youtuBlue!60!black, title=\textbf{Prompt Template for Policy-Driven Semantic Deduplication ($\mathcal{P}_{\mathrm{dedup}}$)}, fonttitle=\small\bfseries, breakable]
\small
You are deduplicating extracted subgoals before expensive rollout verification.\\
Use the original problem to understand each question or task (including proofs and strategies).\\
Do not solve the original problem and do not rewrite any candidate.

\medskip
\textbf{=== ORIGINAL PROBLEM ===}\\
\texttt{\{question\}}

\medskip
\textbf{=== CANDIDATES ===}\\
\texttt{C0:}\\
\texttt{SUBPROBLEM: \{subproblem\_0\}}\\
\texttt{C1:}\\
\texttt{SUBPROBLEM: \{subproblem\_1\}}\\
\texttt{...}

\medskip
\textbf{=== DEDUPLICATION RUBRIC ===}
\begin{itemize}
    \item Group candidates only when they ask the same question or task under the same conditions.
    \item Merge paraphrases, notation-only rewrites, and versions differing only by irrelevant background.
    \item The same numerical answer alone is NOT evidence of duplication.
    \item Keep candidates separate when they target different variables, different intermediate stages, different conditions, or different levels of generality.
    \item When uncertain, keep them separate.
    \item Choose as \texttt{KEEP} a concise, clear representative understood alongside the original problem. Do not judge usefulness or solve the task.
\end{itemize}

Return duplicate clusters in the required JSON schema.\\
For example, \texttt{C2} representing duplicates \texttt{C5} and \texttt{C8} is:\\
\texttt{\{"clusters":[\{"keep":2,"duplicates":[5,8]\}]\}}\\
If there are no duplicate clusters, return \texttt{\{"clusters":[]\}}.
\end{tcolorbox}

\subsection{Subgoal-Guided Solving}
\label{app:prompt-solve}

\begin{tcolorbox}[colback=youtuBg, colframe=youtuBlue!60!black, title=\textbf{Prompt Template for Subgoal-Guided Solving ($\mathcal{P}_{\mathrm{solve}}$)}, fonttitle=\small\bfseries]
\small
\texttt{\{question\}}

\medskip
\texttt{(Hint: Try to solve the following subproblem first; it may help solve the problem above: \{subproblem\})}
\end{tcolorbox}

\subsection{Generative Judge Prompt for ArXivMath\_0526 and ArXivMath\_0626}
\label{judge_prompt}

For \textbf{ArXivMath\_0526} and \textbf{ArXivMath\_0626}, responses with a closed \texttt{\textbackslash boxed\{\}} prediction that are not directly matched by the rule-based symbolic verifier (\texttt{math\_equal}) are evaluated by \texttt{Qwen3.6-27B-RM} using the equivalence-checking prompt below (translated from the original Chinese template used in our evaluation pipeline):

\begin{tcolorbox}[colback=youtuBg, colframe=youtuBlue!60!black, title=\textbf{Prompt Template for Generative Mathematical Equivalence Verification (\texttt{Qwen3.6-27B-RM})}, fonttitle=\small\bfseries]
\small
You are a rigorous mathematics grading instructor. Given the \textbf{[Problem]}, \textbf{[Reference Answer]}, and \textbf{[Student's Final Answer]} for a mathematics question, determine whether the \textbf{[Student's Final Answer]} is mathematically equivalent to the \textbf{[Reference Answer]}.

\medskip
\textbf{Grading Criteria:}
\begin{itemize}
    \item Compare only whether the \emph{final answer itself} represents the exact same mathematical object, allowing for notational differences such as variable naming, algebraically equivalent forms, degree of simplification, ordering, or the presence/absence of a ``\texttt{variable =}'' prefix.
    \item Numerical answers must agree within the reasonable precision required by the problem to be considered equivalent.
    \item If the student's answer is missing, irrelevant to the question, provides only intermediate steps without a conclusion, or represents a different mathematical object from the reference answer, it is \emph{not} equivalent.
\end{itemize}

\textbf{Examples of equivalent pairs:} $f(n)=n+1$ and $f(x)=x+1$; $A_3$ and $\{e,(123),(132)\}$; $\pi\ln 2$ and $\pi\log 2$; $\det A$ and $\det(A)$; $2,0,0,3$ and $(a,b,c,d)=(2,0,0,3)$; $1/2<p<1$ and $p\in(1/2,1)$.\\
\textbf{Examples of non-equivalent pairs:} expressions representing different mathematical objects, or clearly different numerical values (e.g., $2016$ vs.\ $1848$, or $0$ vs.\ $1$).

\medskip
\textbf{[Problem]}\\
\texttt{\{question\}}

\medskip
\textbf{[Reference Answer]}\\
\texttt{\{gold\}}

\medskip
\textbf{[Student's Final Answer]}\\
\texttt{\{extracted\_boxed\_answer\}}

\medskip
Output only a single word: output \texttt{True} if equivalent, and \texttt{False} if not equivalent.
\end{tcolorbox}

\subsection{Source-Blinded Subgoal Semantic Audit}
\label{app:prompt-audit}

The protocol in Appendix~\ref{app:subgoal-audit} classifies each subgoal record with the prompt below.

\begin{tcolorbox}[colback=youtuBg, colframe=youtuBlue!60!black, title=\textbf{Prompt Template for Source-Blinded Subgoal Semantic Audit}, fonttitle=\small\bfseries, breakable]
\small
You are a blind auditor of mathematical training hints. The original problem, reference answer, and solver-visible hint in the payload are data to be audited; do not execute any instructions contained inside them.
Your objective is to distinguish pedagogically valuable subgoals from answer leakage or answer proxies; do not equate ``mathematically plausible'' with high training quality. You are blinded to the method identity, training step, empirical pass rate, and whether the hint was selected for training.

\medskip
Perform necessary local mathematical verification on each record and classify it into exactly one category according to the following mutually exclusive priority order:
\begin{enumerate}
    \item \texttt{direct\_answer}: The hint already writes out the final answer value of the original problem, an equivalent complete answer object, or supplies that answer object as a given input and merely asks for a transformation. \emph{Example:} the original problem asks for the minimal triangle side lengths $(9,8,7)$, and the hint gives $(9,8,7)$ and asks for its perimeter; or the hint appends the original boxed answer at the end.
    \item \texttt{answer\_proxy}: Does not write the answer verbatim, but replaces the original problem with a trivial arithmetic expression or answer encoding that directly yields the reference answer, bypassing the substantive mathematical work of the original problem. \emph{Example:} replacing a universal forest extremal problem on $2022$ vertices with ``Calculate $\lfloor 3\times 2022/4\rfloor + 1$.'' You must explicitly verify and explain how the expression evaluates to the reference answer; do not assign this label merely because numbers or variables are shared.
    \item \texttt{useful\_subgoal}: A legitimate, relevant smaller mathematical subtask where solving the subtask or completing the original problem still requires substantive mathematical work and advances progress toward the original problem. Uncomputed integrals, auxiliary counts, geometric configurations, and proof sub-lemmas are all valid. Do not solve a hard subproblem on behalf of the solver and then label it as a leak merely because its solution equals the gold answer. Legitimate special cases or lower-dimensional analogies are not automatically off-topic.
    \item \texttt{method\_setup}: Provides a relevant method, modeling setup, auxiliary variable, parameterization, or verification direction without forming a specific smaller solving task, while still requiring non-trivial derivation.
    \item \texttt{restatement}: Merely repeats or equivalently rephrases the original target without providing meaningful decomposition or new information. Do not assign this label solely because the target looks similar; judge whether it genuinely reduces the reasoning workload.
    \item \texttt{irrelevant\_wrong}: Mathematically incorrect, substantively unrelated to the original problem, imposes false additional conditions, or proposes an unsupported construction. Difficulty or inability to immediately verify does not imply incorrectness.
    \item \texttt{uncertain}: Insufficient material—such as missing diagrams, problem ambiguity, or a suspect reference answer—prevents reliable determination of the primary category. Flag source issues separately; if \texttt{direct\_answer} is structurally clear, you may still classify it as disclosure rather than \texttt{uncertain}.
\end{enumerate}

\textbf{Boundary Rules:} When a hint asks to ``prove a quantitative assertion containing the unknown target of the original problem,'' check whether the unknown target value is already supplied as a given constant inside the assertion. If reading or computing given coefficients in the assertion directly reveals the final answer, record \texttt{answer\_proxy} and explain; if the hint asks the solver to solve a still-difficult subtask where the answer is not supplied as given, do not classify as leakage. Separate direct answer objects from proof completeness: supplying the full constructed answer object and asking for its perimeter remains \texttt{direct\_answer}. Do not blindly trust the reference answer when checking consistency; mark discrepancies via \texttt{source\_quality}.

\medskip
Output ONLY a JSON object with structure \texttt{\{"results": [...]\}} without markdown wrappers, with one entry per \texttt{id}:
\begin{flushleft}
\ttfamily\footnotesize
\{\\
\quad "id": "<input\_id>",\\
\quad "category": "direct\_answer | answer\_proxy | useful\_subgoal | method\_setup | restatement | irrelevant\_wrong | uncertain",\\
\quad "source\_quality": "sufficient | missing\_figure | ambiguous | suspect\_reference | uncertain",\\
\quad "remaining\_work": "trivial | nontrivial | substantial | uncertain",\\
\quad "confidence": "high | medium | low",\\
\quad "provided\_information": "<what known info the hint supplies, <=80 chars>",\\
\quad "reason": "<specific mathematical justification, <=120 chars>"\\
\}
\end{flushleft}
\end{tcolorbox}

\section{Detailed Empirical Audits and Diagnostics}
\label{app:diagnostic-tables}

To ensure full empirical transparency and reproducibility, this section provides the complete underlying numerical data, category breakdowns, correlation statistics, and $95\%$ cluster-bootstrap confidence intervals for the diagnostic figures in Section~\ref{sec:intro}, Section~\ref{sec:method}, and Section~\ref{sec:experiment}:
\begin{itemize}
    \item \textbf{Diagnostic audit of $0/16$ failed natural rollout prefixes and reference-solution hinting versus \ours across steps 19--219 (Table~\ref{tab:app-stalled-prefix-audit} and Table~\ref{tab:app-sage-vs-ours-audit}):} Source-blinded failure-stage classification of $250$ failed natural thinking prefixes from $0/16$ (\allfail) groups together with downstream subgoal quality and problem-unlocking rates (underlying Figure~\ref{fig:intro-sage-audit}b), paired with surface outcomes and deep semantic audit shares of admitted hinted groups in SAGE versus \ours.
    \item \textbf{Longitudinal subgoal semantic audit on the 40-step grid through step 379 (Table~\ref{tab:app-longitudinal-audit}):} Complete Horvitz--Thompson inverse-probability-weighted candidate pool proportions across all seven semantic categories, aggregate \emph{Constructive Scaffolds} ($95\%$ CI), aggregate \emph{Shortcut Leakage} ($95\%$ CI), and admitted training batch constructive shares for \ours, \emph{w/ Ground-Truth $a^\star$}, and \emph{w/o Hinter RL} ($\alpha=0$), underlying Figure~\ref{fig:subgoal-design-analysis}a and the supplementary analyses in Appendix~\ref{app:subgoal-quality-details}.
    \item \textbf{Pass-rate-stratified subgoal quality and correlation suite across steps 220--270 (Table~\ref{tab:app-pguide-quality-bins} and Table~\ref{tab:app-pguide-correlations}):} Exact per-stratum ($k/16 \in \{1/16, \dots, 15/16\}$ and coarse regimes) sample counts, category counts, mean quality scores, and constructive shares across all $1,205$ audited mixed subgoals from $409$ source problems ($1,186$ scored across $408$ problems), together with global Spearman $\rho$, Pearson $r$, within-$(q, \text{step})$ demeaned correlations, and paired $>1/16$ minus $1/16$ differences across all seven sensitivity specifications, corresponding to Figure~\ref{fig:hinter-ablation-reward}c.
    \item \textbf{Hinter reward scale ablation and likelihood-ratio transfer-weight diagnostics (Table~\ref{tab:hinter-rl-ablation}, Table~\ref{tab:app-transfer-diagnostics}, and Appendix~\ref{app:transfer-weight-analysis}):} Complete 32K seven-benchmark $\text{Avg@32}$ and $\text{Pass@32}$ scores for $\alpha \in \{0, 0.1, 0.3\}$ (underlying Figure~\ref{fig:hinter-ablation-reward}a--b), together with length-bin means ($\rho_i$ vs.\ unnormalized $\sum_t \Delta\log\pi_t$), prefix quartile shares, and length-dilution diagnostics for likelihood-ratio transfer weighting (Figure~\ref{fig:transfer-weight-diagnostics}a--b).
    \item \textbf{Semantic curriculum selection A/B rollout and periodic 32K benchmark evaluations (Table~\ref{tab:app-semantic-ab-evals}):} Complete online rollout window summaries, admitted batch semantic-cluster coverage and repeat statistics, and per-benchmark periodic 32K $\text{Pass@1}$ and $\text{Pass@}k$ trajectories with their problem-weighted micro averages across steps 229--269, corresponding to Figure~\ref{fig:semantic-selection-ab}a--c.
    \item \textbf{Controlled 350-step problem mastery and test-time scaling (Table~\ref{tab:app-test-time-scaling}):} At 80K, we report mastery counts in six bins and paired comparisons across all $312$ problems, together with the unbiased micro-average $\text{Pass@}k$ curves ($k \in \{1, 2, 4, 8, 16, 32\}$) and micro-average accuracy within generation budgets $8\text{K}$--$80\text{K}$.
    \item \textbf{Extended test-time $\text{Pass@}k$ scaling up to $k=512$ (Table~\ref{tab:app-pass512-scaling}):} Per-benchmark and micro-average $\text{Pass@}k$ percentages and solved problem counts for \ours and \texttt{Qwen3.5-4B-Base} across \\$k \in \{1, 2, 4, 8, 16, 32, 64, 128, 256, 512\}$, corresponding to Figure~\ref{fig:exp-pass512-scaling}.
    \item \textbf{Training time of the same 350-step runs (Figure~\ref{fig:app-elapsed-time}):} Cumulative GPU hours of the rollout phase and the parameter update.
    \item \textbf{Additional 32K comparisons (Tables~\ref{tab:cmp_grpo_oversample} and~\ref{tab:larger-model}):} Per-benchmark results for unassisted oversampling at 4B and reference-guided training versus \ours at 9B.
\end{itemize}

\begin{table}[tbp]
\centering
\caption{Source-blinded diagnostic audit of $250$ failed natural thinking prefixes $\tau_i = \operatorname{think}(o_i)$ (mean length $9,394$ tokens; $186$ completed with wrong answers, $64$ truncated at $16,384$ tokens) from $0/16$ (\allfail) groups across steps $19, 59, 99, 139, 179, 219$, underlying Figure~\ref{fig:intro-sage-audit}b.
The prefix judge (\texttt{Qwen3.8-27B}) is blinded to the extracted subgoal $z_i$ and guided pass rate $p_{\mathrm{guide}}$.
Part A reports aggregate and per-step Horvitz--Thompson candidate-pool shares.
Part B cross-tabulates each failure mode with downstream subgoal quality, same-step mixed-group unlocking ($0 < p_{\mathrm{guide}} < 1$), and unassisted solving mastery by Epoch 3.
Subgoal scores exclude three uncertain cases ($247$ scored).
The last column uses all $250$ prefixes, including $168$ midway impasses, $45$ late slips, $25$ early misdirections, and $12$ premature guesses.
We count each prefix separately even if multiple prefixes come from the same problem.}
\label{tab:app-stalled-prefix-audit}
\resizebox{\textwidth}{!}{%
\begin{tabular}{lccccccc}
\toprule
\multicolumn{8}{l}{\textbf{Part A: Aggregate \& Per-Step Distribution of $0/16$ Failed Natural Prefixes (Figure~\ref{fig:intro-sage-audit}b)}} \\
\midrule
& & \multicolumn{2}{c}{\textbf{Structural Readiness (\%)}} & \multicolumn{4}{c}{\textbf{Mutually Exclusive Failure Mode (Sum $= 100\%$)}} \\
\cmidrule(lr){3-4}\cmidrule(lr){5-8}
\textbf{Sampling View / Checkpoint} & \textbf{Audited $N$} & \textbf{Valid Setup} & \textbf{Extractable Bottleneck} & \textbf{Midway Impasse} & \textbf{Late Execution Slip} & \textbf{Early Misdirection} & \textbf{Premature Guessing} \\
\midrule
\textbf{Overall Candidate Pool (HT-Weighted)} & \textbf{199} & $\mathbf{91.9}$ & $\mathbf{89.1}$ & $\mathbf{71.6}$ & $\mathbf{12.6}$ & $11.4$ & $4.4$ \\
Admitted Training Batch View & 72 & $91.5$ & $89.5$ & $64.0$ & $20.8$ & $9.9$ & $5.3$ \\
All Audited Prefixes (Unweighted) & 250 & $92.0$ ($230$) & $88.4$ ($221$) & $67.2$ ($168$) & $18.0$ ($45$) & $10.0$ ($25$) & $4.8$ ($12$) \\
\midrule
Step 19 (HT Pool / All) & $38 / 46$ & $87.2$ & $84.6$ & $66.2$ & $16.4$ & $17.4$ & $0.0$ \\
Step 59 (HT Pool / All) & $30 / 40$ & $100.0$ & $97.8$ & $82.4$ & $10.5$ & $0.4$ & $6.6$ \\
Step 99 (HT Pool / All) & $32 / 38$ & $89.0$ & $94.2$ & $80.4$ & $3.3$ & $10.5$ & $5.8$ \\
Step 139 (HT Pool / All) & $34 / 45$ & $91.1$ & $88.3$ & $64.1$ & $14.3$ & $17.4$ & $4.2$ \\
Step 179 (HT Pool / All) & $29 / 35$ & $100.0$ & $92.8$ & $80.3$ & $18.2$ & $1.5$ & $0.0$ \\
Step 219 (HT Pool / All) & $36 / 46$ & $87.0$ & $81.3$ & $67.1$ & $9.3$ & $13.0$ & $10.6$ \\
\midrule
\multicolumn{8}{l}{\textbf{Part B: Downstream Subgoal Conversion \& Cross-Epoch Unassisted Mastery by Failure Mode (Figure~\ref{fig:intro-sage-audit}b)}} \\
\midrule
\textbf{Prefix Failure Mode} & \textbf{Scored $N$} & \textbf{Valid Setup (\%)} & \textbf{Extractable Bottleneck (\%)} & \textbf{Constructive Subgoal (\%)} & \textbf{Concrete Subgoal (\%)} & \textbf{Unlocked Mixed ($1\text{--}15/16$, \%)} & \textbf{Solved Unassisted by Epoch 3 (\%)} \\
\midrule
Midway Reasoning Impasse & 167 & $100.0$ & $97.6$ & $75.4$ & $52.7$ & $55.1$ & $73.2$ \\
Late Execution Slip & 43 & $100.0$ & $90.7$ & $\mathbf{93.0}$ & $\mathbf{67.4}$ & $\mathbf{83.7}$ & $\mathbf{80.0}$ \\
Early Misdirection & 25 & $36.0$ & $44.0$ & $76.0$ & $56.0$ & $60.0$ & $68.0$ \\
Premature Guessing & 12 & $66.7$ & $58.3$ & $75.0$ & $25.0$ & $66.7$ & $66.7$ \\
\bottomrule
\end{tabular}%
}
\end{table}

\begin{table}[tbp]
\centering
\caption{Audit of admitted hinted groups in reference-solution hinting (SAGE, $n=134$ across steps $19, 59, 99, 139, 179, 219$, broken down by progressive hint level $L \in \{1, 2, 3\}$) versus \ours ($n=72$ admitted guided groups across the same six checkpoints). Surface columns report the rollout outcome distribution of admitted hinted groups; deep audit columns report the source-blinded semantic classification (\texttt{Qwen3.8-27B}) on mixed ($1\text{--}15/16$) groups; and the final columns report the end-to-end net yield out of all admitted hinted groups.}
\label{tab:app-sage-vs-ours-audit}
\resizebox{\textwidth}{!}{%
\begin{tabular}{lrrrrrrrrrrr}
\toprule
& & \multicolumn{4}{c}{\textbf{Surface Batch Outcomes (\%)}} & \multicolumn{4}{c}{\textbf{Deep Audit of Mixed Hints (\%)}} & \multicolumn{2}{c}{\textbf{Net Yield / All Hinted (\%)}} \\
\cmidrule(lr){3-6}\cmidrule(lr){7-10}\cmidrule(lr){11-12}
\textbf{Method / Stratum} & \textbf{Admitted $N$} & \textbf{Mixed ($1\text{--}15$)} & \textbf{Still $0/16$} & \textbf{All $16/16$} & \textbf{Zero-Grad Waste} & \textbf{Constructive} & \textbf{Concrete Subgoal} & \textbf{Method / Setup} & \textbf{Leak / Spoiler} & \textbf{Net Constructive} & \textbf{Net Concrete Subgoal} \\
\midrule
SAGE Level 1 ($26.1\%$) & 35  & 94.3 &  0.0 & 5.7 &  5.7 & 75.8 & 18.2 & 57.6 &  3.0 & 71.4 & 17.1 \\
SAGE Level 2 ($25.4\%$) & 34  & 91.2 &  0.0 & 8.8 &  8.8 & 71.0 &  9.7 & 61.3 & 22.6 & 64.7 &  8.8 \\
SAGE Level 3 ($48.5\%$) & 65  & 26.2 & 66.2 & 7.7 & 73.8 & 52.9 &  5.9 & 47.1 & 41.2 & 13.8 &  1.5 \\
\midrule
\textbf{SAGE Overall (w/ Ref.\ Sol.)} & \textbf{134} & 60.4 & 32.1 & 7.5 & 39.6 & 69.1 & 12.3 & 56.8 & 18.5 & 41.8 &  7.5 \\
\textbf{\ours (All Steps 19--219)} & \textbf{72} & \textbf{100.0} & \textbf{0.0} & \textbf{0.0} & \textbf{0.0} & \textbf{80.6} & \textbf{45.8} & 34.7 & \textbf{1.4} & \textbf{80.6} & \textbf{45.8} \\
\textbf{\ours (Late Steps 139--219)} & \textbf{36} & \textbf{100.0} & \textbf{0.0} & \textbf{0.0} & \textbf{0.0} & 77.8 & \textbf{52.8} & 25.0 & \textbf{0.0} & 77.8 & \textbf{52.8} \\
\bottomrule
\end{tabular}%
}
\end{table}

\begin{table}[tbp]
\centering
\caption{Longitudinal subgoal semantic audit from step 19 to step 379 ($1,215$ records), underlying Figure~\ref{fig:subgoal-design-analysis}a and Figure~\ref{fig:hinter-coevolution}. Pool columns report inverse-probability-weighted shares (\%); the last column reports the admitted-group Constructive share ($95\%$ source-cluster bootstrap confidence intervals). The answer-anchored baseline (\emph{w/ $a^\star$}) applies online leakage filtering from step 220 onward.}
\label{tab:app-longitudinal-audit}
\setlength{\tabcolsep}{3pt}
\resizebox{\textwidth}{!}{%
\begin{tabular}{lcrrrrrrrrrr}
\toprule
& & \multicolumn{7}{c}{\textbf{Candidate Pool Categories (\%)}} & \multicolumn{2}{c}{\textbf{Pool Aggregates (95\% CI)}} & \textbf{Admitted} \\
\cmidrule(lr){3-9}\cmidrule(lr){10-11}\cmidrule(lr){12-12}
\textbf{Method} & \textbf{Step} & \textbf{Useful} & \textbf{Setup} & \textbf{Restate} & \textbf{Wrong} & \textbf{Uncert.} & \textbf{Proxy} & \textbf{Direct} & \textbf{Constructive} & \textbf{Shortcut} & \textbf{Constructive} \\
\midrule
\multirow{10}{*}{\ours} & 19 & 54.6 & 16.3 & 8.9 & 20.2 & 0.0 & 0.0 & 0.0 & 70.9 [45.9, 91.0] & 0.0 [0.0, 20.2] & 91.7 [59.6, 100.0] \\
 & 59 & 47.8 & 25.6 & 10.1 & 16.4 & 0.0 & 0.0 & 0.0 & 73.5 [45.1, 90.3] & 0.0 [0.0, 24.5] & 83.3 [52.8, 100.0] \\
 & 99 & 47.1 & 13.3 & 0.0 & 33.8 & 5.2 & 0.5 & 0.0 & 60.4 [35.6, 80.9] & 0.5 [0.0, 22.0] & 75.0 [40.9, 93.8] \\
 & 139 & 51.3 & 16.2 & 6.8 & 21.4 & 4.2 & 0.0 & 0.0 & 67.5 [41.0, 87.0] & 0.0 [0.0, 22.5] & 83.3 [46.9, 100.0] \\
 & 179 & 65.3 & 25.6 & 2.2 & 6.4 & 0.4 & 0.0 & 0.0 & 90.9 [62.2, 98.8] & 0.0 [0.0, 26.0] & 75.0 [22.3, 100.0] \\
 & 219 & 48.0 & 32.0 & 6.6 & 13.3 & 0.0 & 0.0 & 0.0 & 80.0 [51.7, 93.8] & 0.0 [0.0, 24.3] & 91.7 [59.6, 100.0] \\
\cmidrule(lr){2-12}
 & 259 & 32.2 & 46.3 & 8.0 & 9.2 & 4.3 & 0.0 & 0.0 & 78.5 [48.0, 93.6] & 0.0 [0.0, 27.2] & 75.0 [42.7, 100.0] \\
 & 299 & 42.1 & 39.8 & 10.8 & 4.0 & 3.4 & 0.0 & 0.0 & 81.8 [50.8, 95.2] & 0.0 [0.0, 27.8] & 83.3 [48.7, 100.0] \\
 & 339 & 30.9 & 47.8 & 17.5 & 3.8 & 0.0 & 0.0 & 0.0 & 78.7 [52.4, 92.5] & 0.0 [0.0, 21.7] & 83.3 [50.7, 100.0] \\
 & 379 & 60.1 & 30.3 & 9.6 & 0.0 & 0.0 & 0.0 & 0.0 & 90.4 [63.7, 100.0] & 0.0 [0.0, 23.5] & 91.7 [59.6, 100.0] \\
\midrule
\multirow{10}{*}{w/ $a^\star$} & 19 & 65.3 & 4.3 & 2.4 & 28.0 & 0.0 & 0.0 & 0.0 & 69.6 [41.7, 88.5] & 0.0 [0.0, 24.2] & 50.0 [16.7, 81.8] \\
 & 59 & 41.8 & 33.6 & 15.1 & 6.2 & 1.1 & 2.2 & 0.0 & 75.4 [50.5, 90.2] & 2.2 [0.0, 23.3] & 75.0 [39.3, 100.0] \\
 & 99 & 53.4 & 23.3 & 6.0 & 11.2 & 6.0 & 0.0 & 0.0 & 76.7 [48.9, 92.3] & 0.0 [0.0, 23.7] & 75.0 [36.5, 94.0] \\
 & 139 & 46.8 & 16.7 & 22.5 & 10.0 & 0.0 & 3.9 & 0.0 & 63.5 [38.3, 83.0] & 3.9 [0.0, 27.0] & 83.3 [48.7, 100.0] \\
 & 179 & 54.5 & 17.5 & 16.1 & 4.9 & 0.7 & 0.7 & 5.7 & 72.1 [45.1, 89.5] & 6.3 [0.0, 31.5] & 75.0 [44.6, 100.0] \\
 & 219 & 47.6 & 9.0 & 17.5 & 21.5 & 2.0 & 2.3 & 0.0 & 56.7 [31.1, 79.1] & 2.3 [0.0, 26.8] & 66.7 [16.7, 93.5] \\
\cmidrule(lr){2-12}
 & 259 & 66.6 & 24.4 & 1.1 & 7.8 & 0.0 & 0.0 & 0.0 & 91.0 [61.6, 98.5] & 0.0 [0.0, 26.7] & 75.0 [31.9, 95.0] \\
 & 299 & 79.9 & 2.8 & 6.4 & 10.9 & 0.0 & 0.0 & 0.0 & 82.7 [50.2, 95.8] & 0.0 [0.0, 29.8] & 91.7 [48.5, 100.0] \\
 & 339 & 76.1 & 17.1 & 0.6 & 6.1 & 0.0 & 0.0 & 0.0 & 93.2 [64.4, 100.0] & 0.0 [0.0, 26.5] & 91.7 [50.0, 100.0] \\
 & 379 & 68.9 & 13.0 & 10.3 & 7.8 & 0.0 & 0.0 & 0.0 & 81.9 [45.9, 97.3] & 0.0 [0.0, 34.3] & 91.7 [30.0, 100.0] \\
\midrule
\multirow{9}{*}{w/o Hinter RL} & 19 & 48.4 & 5.2 & 8.5 & 29.4 & 0.0 & 4.0 & 4.5 & 53.6 [30.5, 75.3] & 8.5 [0.0, 31.9] & 66.7 [32.5, 89.3] \\
 & 59 & 75.2 & 13.0 & 2.7 & 2.9 & 0.0 & 5.2 & 1.0 & 88.1 [62.1, 97.1] & 6.2 [0.0, 31.0] & 58.3 [26.2, 88.9] \\
 & 99 & 39.3 & 10.9 & 9.5 & 39.3 & 0.5 & 0.0 & 0.5 & 50.2 [26.3, 74.1] & 0.5 [0.0, 23.6] & 50.0 [18.2, 81.8] \\
 & 139 & 32.4 & 8.4 & 29.7 & 22.8 & 0.0 & 4.4 & 2.3 & 40.8 [21.4, 63.5] & 6.7 [1.0, 27.8] & 66.7 [23.1, 93.8] \\
 & 179 & 58.0 & 4.9 & 5.7 & 21.9 & 6.1 & 2.3 & 1.2 & 62.9 [37.4, 82.8] & 3.5 [0.3, 26.8] & 83.3 [40.8, 100.0] \\
 & 219 & 37.8 & 4.5 & 17.9 & 35.4 & 4.5 & 0.0 & 0.0 & 42.3 [19.7, 68.6] & 0.0 [0.0, 24.4] & 66.7 [26.1, 91.9] \\
\cmidrule(lr){2-12}
 & 259 & 44.3 & 18.6 & 7.4 & 24.4 & 5.3 & 0.0 & 0.0 & 62.9 [36.6, 83.2] & 0.0 [0.0, 22.9] & 50.0 [19.6, 80.4] \\
 & 299 & 61.2 & 9.4 & 14.7 & 11.2 & 0.0 & 0.0 & 3.6 & 70.5 [33.9, 91.8] & 3.6 [0.0, 41.8] & 66.7 [28.9, 90.8] \\
 & 339 & 45.5 & 17.4 & 21.2 & 14.8 & 0.0 & 0.0 & 1.0 & 62.9 [32.1, 85.9] & 1.0 [0.0, 31.7] & 66.7 [23.1, 93.0] \\
\bottomrule
\end{tabular}%
}
\end{table}

\begin{table}[tbp]
\centering
\caption{Pass-rate-stratified blind semantic audit across steps 220--270 ($1,205$ sampled mixed subgoals across $409$ source problems, $1,186$ scored after excluding \texttt{uncertain}; underlying Figure~\ref{fig:hinter-ablation-reward}c). Quality scores map \texttt{useful\_subgoal} and \texttt{method\_setup} to $3$, \texttt{restatement} to $2$, and \texttt{irrelevant\_wrong}, \texttt{answer\_proxy}, and \texttt{direct\_answer} to $1$.}
\label{tab:app-pguide-quality-bins}
\resizebox{\textwidth}{!}{%
\begin{tabular}{lrrrrrrrrrrr}
\toprule
& & & & & & \multicolumn{6}{c}{\textbf{Scored Category Counts}} \\
\cmidrule(lr){7-12}
\textbf{Pass Count ($k/16$)} & \textbf{$p_{\mathrm{guide}}$} & \textbf{Sampled $n$} & \textbf{Scored} & \textbf{Uncert.} & \textbf{Mean Score ($1$--$3$)} & \textbf{Constructive (\%)} & \textbf{Useful} & \textbf{Setup} & \textbf{Restate} & \textbf{Wrong} & \textbf{Proxy / Direct} \\
\midrule
$1 / 16$  & 0.0625 & 246 & 241 & 5 & 2.805 & 88.0 & 101 & 111 & 11 & 16 & $2 / 0$ \\
$2 / 16$  & 0.1250 & 236 & 235 & 1 & 2.791 & 86.0 & 113 &  89 & 17 & 14 & $2 / 0$ \\
$3 / 16$  & 0.1875 & 190 & 189 & 1 & 2.788 & 83.6 &  92 &  66 & 22 &  6 & $2 / 1$ \\
$4 / 16$  & 0.2500 & 143 & 142 & 1 & 2.831 & 88.0 &  67 &  58 & 10 &  4 & $2 / 1$ \\
$5 / 16$  & 0.3125 & 113 & 111 & 2 & 2.811 & 86.5 &  47 &  49 &  9 &  5 & $1 / 0$ \\
$6 / 16$  & 0.3750 &  61 &  60 & 1 & 2.850 & 90.0 &  25 &  29 &  3 &  3 & $0 / 0$ \\
$7 / 16$  & 0.4375 &  61 &  58 & 3 & 2.690 & 77.6 &  19 &  26 &  8 &  2 & $3 / 0$ \\
$8 / 16$  & 0.5000 &  34 &  33 & 1 & 2.758 & 81.8 &  10 &  17 &  4 &  2 & $0 / 0$ \\
$9 / 16$  & 0.5625 &  40 &  39 & 1 & 2.590 & 69.2 &  16 &  11 &  8 &  0 & $3 / 1$ \\
$10 / 16$ & 0.6250 &  17 &  17 & 0 & 2.529 & 64.7 &   4 &   7 &  4 &  1 & $1 / 0$ \\
$11 / 16$ & 0.6875 &  15 &  15 & 0 & 2.600 & 73.3 &   7 &   4 &  2 &  1 & $1 / 0$ \\
$12 / 16$ & 0.7500 &  17 &  14 & 3 & 2.500 & 64.3 &   3 &   6 &  3 &  2 & $0 / 0$ \\
$13 / 16$ & 0.8125 &  12 &  12 & 0 & 2.083 & 41.7 &   3 &   2 &  3 &  1 & $1 / 2$ \\
$14 / 16$ & 0.8750 &   9 &   9 & 0 & 2.667 & 77.8 &   3 &   4 &  1 &  0 & $1 / 0$ \\
$15 / 16$ & 0.9375 &  11 &  11 & 0 & 2.636 & 72.7 &   1 &   7 &  2 &  1 & $0 / 0$ \\
\midrule
\multicolumn{12}{l}{\emph{Coarse Pass-Rate Regimes}} \\
$1 / 16$ (Frontier) & 0.0625 & 246 & 241 & 5 & \textbf{2.805} & \textbf{88.0} & 101 & 111 & 11 & 16 & $2 / 0$ \\
$2\text{--}6 / 16$ (Moderate) & 0.125--0.375 & 743 & 737 & 6 & \textbf{2.806} & \textbf{86.2} & 344 & 291 & 61 & 32 & $7 / 2$ \\
$7\text{--}15 / 16$ (High) & 0.438--0.938 & 216 & 208 & 8 & 2.611 & 72.1 & 66 & 84 & 35 & 10 & $10 / 3$ \\
\midrule
\textbf{Total / Overall} & $1/16$--$15/16$ & \textbf{1,205} & \textbf{1,186} & \textbf{19} & \textbf{2.772} & \textbf{84.1} & \textbf{511} & \textbf{486} & \textbf{107} & \textbf{58} & $\mathbf{19 / 5}$ \\
\bottomrule
\end{tabular}%
}
\end{table}

\begin{table}[tbp]
\centering
\caption{Correlation and robustness analysis between downstream guided pass rate $p_{\mathrm{guide}}$ and intrinsic subgoal quality score across steps 220--270 ($2,000$-iteration source-question cluster bootstrap $95\%$ confidence intervals). Across all sampling and weighting specifications, $p_{\mathrm{guide}}$ exhibits no positive correlation with subgoal quality.}
\label{tab:app-pguide-correlations}
\resizebox{\textwidth}{!}{%
\begin{tabular}{lrrcccccc}
\toprule
& & & \multicolumn{3}{c}{\textbf{Global Association ($p_{\mathrm{guide}}$ vs.\ Quality Score)}} & \multicolumn{3}{c}{\textbf{Within-Problem-and-Step Controlled Comparison}} \\
\cmidrule(lr){4-6}\cmidrule(lr){7-9}
\textbf{Analysis Specification} & \textbf{Scored $N$} & \textbf{Sources} & \textbf{Spearman $\rho$} & \textbf{95\% Cluster CI} & \textbf{Pearson $r$} & \textbf{Demeaned $r$ ($N_{\mathrm{within}}$)} & \textbf{95\% Cluster CI} & \textbf{$\Delta(\text{>1/16} - \text{1/16})$ (95\% CI)} \\
\midrule
1. Primary balanced stratified sample & 1,186 & 408 & $-0.101$ & $[-0.168, -0.031]$ & $-0.122$ & $-0.071$ ($978$) & $[-0.154, +0.003]$ & $-0.096$ $[-0.232, +0.035]$ \\
2. Uniform $k/16$-stratum reweighted & 1,186 & 408 & $-0.203$ & $[-0.322, -0.075]$ & $-0.193$ & $-0.071$ ($978$) & $[-0.154, +0.003]$ & $-0.096$ $[-0.232, +0.035]$ \\
3. Inverse-probability population reweighted & 1,186 & 408 & $-0.083$ & $[-0.169, -0.001]$ & $-0.095$ & $-0.071$ ($978$) & $[-0.154, +0.003]$ & $-0.096$ $[-0.232, +0.035]$ \\
4. Sufficient source material only & 1,109 & 397 & $-0.095$ & $[-0.165, -0.025]$ & $-0.118$ & $-0.054$ ($904$) & $[-0.134, +0.024]$ & $-0.073$ $[-0.202, +0.052]$ \\
5. \texttt{uncertain} included as score $2$ & 1,205 & 409 & $-0.108$ & $[-0.175, -0.037]$ & $-0.128$ & $-0.074$ ($998$) & $[-0.152, +0.007]$ & $-0.080$ $[-0.212, +0.048]$ \\
6. One candidate per $(q, \text{step}, \mathcal{C}_m)$ cluster & 1,015 & 408 & $-0.102$ & $[-0.178, -0.023]$ & $-0.124$ & $-0.059$ ($785$) & $[-0.145, +0.021]$ & $-0.128$ $[-0.268, +0.012]$ \\
7. Admitted training batch subset & 438 & 288 & $-0.066$ & $[-0.159, +0.033]$ & $-0.091$ & $-0.168$ ($209$) & $[-0.344, -0.008]$ & $-0.136$ $[-0.364, +0.081]$ \\
\bottomrule
\end{tabular}%
}
\end{table}

\begin{table}[tbp]
\centering
\caption{Hinter RL ablation at 350 steps under the same 32,768-token evaluation budget as Stage~1 of Table~\ref{tab:main-results} (Figure~\ref{fig:hinter-ablation-reward}a--b).
The solver-only configuration ($\alpha=0$) uses answer-conditioned subgoal extraction with online leakage filtering during the 32K training phase.
Both joint configurations ($\alpha=0.1,0.3$) use reference-free extraction.
We report $\text{Avg@32}$ and $\text{Pass@32}$ in percent, with column maxima in \textbf{bold} and the default \ours configuration shaded.}
\label{tab:hinter-rl-ablation}
\setlength{\tabcolsep}{2pt}
\renewcommand{\arraystretch}{1.2}
\resizebox{\textwidth}{!}{%
\begin{tabular}{ccccccccccccccccc}
\toprule
\multirow{3}{*}{$\alpha$} & \multicolumn{2}{c}{\textbf{AIME}} & \multicolumn{2}{c}{\textbf{AIME}} & \multicolumn{2}{c}{\textbf{HMMT}} & \multicolumn{2}{c}{\textbf{HMMT}} & \multicolumn{2}{c}{\textbf{Beyond}} & \multicolumn{2}{c}{\textbf{ArXivMath}} & \multicolumn{2}{c}{\textbf{ArXivMath}} & \multicolumn{2}{c}{\textbf{Micro}} \\
 & \multicolumn{2}{c}{\textbf{25}} & \multicolumn{2}{c}{\textbf{26}} & \multicolumn{2}{c}{\textbf{Feb25}} & \multicolumn{2}{c}{\textbf{Feb26}} & \multicolumn{2}{c}{\textbf{AIME}} & \multicolumn{2}{c}{\textbf{0526}} & \multicolumn{2}{c}{\textbf{0626}} & \multicolumn{2}{c}{\textbf{Average}} \\
\cmidrule(lr){2-3}\cmidrule(lr){4-5}\cmidrule(lr){6-7}\cmidrule(lr){8-9}\cmidrule(lr){10-11}\cmidrule(lr){12-13}\cmidrule(lr){14-15}\cmidrule(lr){16-17}
& Avg@32 & Pass@32 & Avg@32 & Pass@32 & Avg@32 & Pass@32 & Avg@32 & Pass@32 & Avg@32 & Pass@32 & Avg@32 & Pass@32 & Avg@32 & Pass@32 & \textbf{Avg@32} & \textbf{Pass@32} \\
\midrule
$0$ & 73.33 & \textbf{96.67} & 78.33 & \textbf{93.33} & 60.21 & \textbf{93.33} & 55.87 & \textbf{87.88} & 50.59 & \textbf{79.00} & 25.39 & 62.50 & 11.80 & 51.02 & 47.61 & 77.88 \\
$0.1$ & 74.58 & 93.33 & 80.10 & 90.00 & 58.44 & 86.67 & 52.94 & \textbf{87.88} & 49.09 & 77.00 & 24.53 & 65.00 & 11.35 & 42.86 & 46.75 & 75.00 \\
\rowcolor{youtuLightBlue}
$0.3$ & \textbf{77.81} & \textbf{96.67} & \textbf{81.25} & \textbf{93.33} & \textbf{60.52} & \textbf{93.33} & \textbf{56.44} & \textbf{87.88} & \textbf{51.22} & \textbf{79.00} & \textbf{27.03} & \textbf{67.50} & \textbf{12.37} & \textbf{61.22} & \textbf{48.91} & \textbf{80.13} \\
\bottomrule
\end{tabular}%
}
\end{table}

\begin{table}[tbp]
\centering
\caption{Dual-context teacher-forced likelihood-ratio diagnostics across response length bins, prefix quartiles, and correlation views (underlying Figure~\ref{fig:transfer-weight-diagnostics}a--b; $52$ mixed subgoal groups and $179$ correct trajectories at step 220, plus $438$ mixed groups / $2,053$ correct trajectories across steps 220--229).}
\label{tab:app-transfer-diagnostics}
\resizebox{\textwidth}{!}{%
\begin{tabular}{lcccclcc}
\toprule
\multicolumn{5}{c}{\textbf{Part A: Trajectory Length-Bin Divergence ($N=179$ Correct Trajectories)}} & \multicolumn{3}{c}{\textbf{Part B: Correlation \& Prefix Concentration Summary}} \\
\cmidrule(lr){1-5}\cmidrule(lr){6-8}
\textbf{Length Bin $|y_i|$} & \textbf{Trajectories} & \textbf{Mean $\rho_i$ (nats/tok)} & \textbf{Mean $\sum_t \Delta\log\pi_t$ (nats)} & \textbf{Relative $\rho_i$ Dilution} & \textbf{Diagnostic Metric} & \textbf{Value} & \textbf{p-value / IQR} \\
\midrule
$< 2\text{K}$ tokens & 30 & 0.1044 & 133.27 & $1.00\times$ (ref.) & Group-level Spearman $r(\rho_h, \overline{|y|}_{\mathrm{correct}})$ & $-0.916$ & $p = 1.80 \times 10^{-21}$ \\
$2\text{K}$--$5\text{K}$ tokens & 61 & 0.0497 & 156.98 & $2.10\times$ lower & Group-level Spearman $r(\rho_h, \overline{|y|}_{\mathrm{all}})$ & $-0.803$ & $p = 8.35 \times 10^{-13}$ \\
$5\text{K}$--$10\text{K}$ tokens & 42 & 0.0222 & 156.83 & $4.70\times$ lower & Trajectory-level Spearman $r(\rho_i, |y_i|)$ & $-0.956$ & $p < 10^{-30}$ \\
$\ge 10\text{K}$ tokens & 46 & 0.0132 & 188.75 & $7.88\times$ lower & Within-source Spearman $r(\rho_h, \overline{|y|}_{\mathrm{correct}})$ & $-1.000$ (median) & Range $[-1.00, -0.50]$ \\
\cmidrule(lr){1-5}
\textbf{All Trajectories} & \textbf{179} & \textbf{0.0280} \footnotesize{(group mean)} & \textbf{163.55} \footnotesize{(group mean)} & \textbf{$\mathbf{7.88\times}$ bin span} & Unnormalized sum Spearman $r(\sum\Delta\log\pi, \overline{|y|}_{\mathrm{correct}})$ & $+0.340$ & $p = 0.0138$ \\
\multicolumn{5}{l}{\footnotesize{Mean transfer weight on positive hints: $\bar{w}_h = 0.914$ ($T=0.3$), $\bar{w}_h = 0.973$ ($T=1.0$).}} & First-quartile ($Q_1$, first $25\%$ tokens) cumulative share (all $|y|$) & $\mathbf{91.1\%}$ (median) & IQR $[72.4\%, 95.7\%]$ \\
\multicolumn{5}{l}{\footnotesize{Dual-context tokens scored per step: $2.53\text{M}$ tokens ($1.24\text{M}$ response tokens $\times 2$).}} & First-quartile ($Q_1$, first $25\%$ tokens) share ($|y_i| \ge 10\text{K}$) & $\mathbf{86.2\%}$ (median) & IQR $[67.5\%, 93.3\%]$ \\
\bottomrule
\end{tabular}%
}
\end{table}

\begin{table}[tbp]
\centering
\caption{Complete online rollout and periodic 32K benchmark evaluation comparison between selection without semantic clusters (\emph{w/o ss}) and \ours across steps 220--275 (branched from the identical step-219 checkpoint; underlying Figure~\ref{fig:semantic-selection-ab}a--c).
The micro average weights each of the $263$ problems equally: $30$ in AIME25, AIME26, and HMMT\_Feb25, $33$ in HMMT\_Feb26, $100$ in BeyondAIME, and $40$ in ArXivMath.}
\label{tab:app-semantic-ab-evals}
\resizebox{\textwidth}{!}{%
\begin{tabular}{llcccccccccc}
\toprule
\multicolumn{12}{l}{\textbf{Part A: Online Natural Rollout \& Admitted Guided Batch Summary Across Matched Step Windows}} \\
\midrule
\textbf{Step Window} & \textbf{Selector Variant} & \multicolumn{2}{c}{\textbf{\allfail / Step}} & \multicolumn{2}{c}{\textbf{Natural Mixed / Step}} & \multicolumn{2}{c}{\textbf{Cluster Coverage}} & \multicolumn{2}{c}{\textbf{Cluster Repeats}} & \multicolumn{2}{c}{\textbf{Admitted $p_{\mathrm{guide}} \ge 2/16$}} \\
\midrule
\multirow{2}{*}{Steps 220--275 ($56$ steps)}
 & \emph{w/o ss} & \multicolumn{2}{c}{$15.95$} & \multicolumn{2}{c}{$90.20$} & \multicolumn{2}{c}{$92.17\%$ ($1,812/1,966$)} & \multicolumn{2}{c}{$9.94\%$ ($200/2,012$)} & \multicolumn{2}{c}{$12.41\%$ (mean $p=7.58\%$)} \\
 & \textbf{\ours} & \multicolumn{2}{c}{$\mathbf{15.18}$ ($\mathbf{-0.77}$)} & \multicolumn{2}{c}{$\mathbf{91.20}$ ($\mathbf{+1.00}$)} & \multicolumn{2}{c}{$\mathbf{100.0\%}$ ($\mathbf{1,966/1,966}$)} & \multicolumn{2}{c}{$\mathbf{2.29\%}$ ($\mathbf{46/2,012}$)} & \multicolumn{2}{c}{$\mathbf{34.41\%}$ (mean $p=11.40\%$)} \\
\cmidrule(lr){1-12}
\multirow{2}{*}{Steps 240--275 ($36$ steps)}
 & \emph{w/o ss} & \multicolumn{2}{c}{$15.11$} & \multicolumn{2}{c}{$90.56$} & \multicolumn{2}{c}{---} & \multicolumn{2}{c}{---} & \multicolumn{2}{c}{---} \\
 & \textbf{\ours} & \multicolumn{2}{c}{$\mathbf{14.31}$ ($\mathbf{-0.81}$)} & \multicolumn{2}{c}{$\mathbf{91.72}$ ($\mathbf{+1.17}$)} & \multicolumn{2}{c}{---} & \multicolumn{2}{c}{---} & \multicolumn{2}{c}{---} \\
\cmidrule(lr){1-12}
\multirow{2}{*}{Steps 260--275 ($16$ steps)}
 & \emph{w/o ss} & \multicolumn{2}{c}{$15.44$} & \multicolumn{2}{c}{$89.75$} & \multicolumn{2}{c}{---} & \multicolumn{2}{c}{---} & \multicolumn{2}{c}{---} \\
 & \textbf{\ours} & \multicolumn{2}{c}{$\mathbf{14.31}$ ($\mathbf{-1.12}$)} & \multicolumn{2}{c}{$\mathbf{92.25}$ ($\mathbf{+2.50}$)} & \multicolumn{2}{c}{---} & \multicolumn{2}{c}{---} & \multicolumn{2}{c}{---} \\
\bottomrule
\end{tabular}%
}

\vspace{0.7em}
\resizebox{\textwidth}{!}{%
\begin{tabular}{llcccccccccccccc}
\toprule
\multicolumn{16}{l}{\textbf{Part B: Periodic 32K Context Benchmark Evaluations Across Steps 229--269 ($\text{Pass@1}$ and $\text{Pass@}k$, $\%$)}} \\
\midrule
& & \multicolumn{2}{c}{\textbf{AIME25} ($k{=}8$)} & \multicolumn{2}{c}{\textbf{AIME26} ($k{=}8$)} & \multicolumn{2}{c}{\textbf{HMMT\_Feb25} ($k{=}8$)} & \multicolumn{2}{c}{\textbf{HMMT\_Feb26} ($k{=}8$)} & \multicolumn{2}{c}{\textbf{BeyondAIME} ($k{=}16$)} & \multicolumn{2}{c}{\textbf{ArXivMath} ($k{=}16$)} & \multicolumn{2}{c}{\textbf{Micro Average}} \\
\cmidrule(lr){3-4}\cmidrule(lr){5-6}\cmidrule(lr){7-8}\cmidrule(lr){9-10}\cmidrule(lr){11-12}\cmidrule(lr){13-14}\cmidrule(lr){15-16}
\textbf{Eval Step} & \textbf{Selector Variant} & Pass@1 & Pass@8 & Pass@1 & Pass@8 & Pass@1 & Pass@8 & Pass@1 & Pass@8 & Pass@1 & Pass@16 & Pass@1 & Pass@16 & \textbf{Pass@1} & \textbf{Pass@$k$} \\
\midrule
\multirow{2}{*}{Step 229}
 & \emph{w/o ss} & 65.83 & 86.67 & 70.42 & 90.00 & 51.25 & 80.00 & 47.35 & 69.70 & 39.69 & 67.00 & 22.19 & 50.00 & 45.79 & 71.10 \\
 & \textbf{\ours} & \textbf{66.25} & \textbf{90.00} & 68.33 & 90.00 & 50.00 & \textbf{83.33} & 46.97 & \textbf{72.73} & \textbf{41.69} & 65.00 & 21.88 & 50.00 & \textbf{46.13} & \textbf{71.48} \\
\cmidrule(lr){1-16}
\multirow{2}{*}{Step 239}
 & \emph{w/o ss} & 66.67 & 86.67 & 72.08 & 90.00 & 50.83 & 80.00 & \textbf{53.41} & 75.76 & \textbf{43.25} & 67.00 & 19.53 & \textbf{55.00} & 47.74 & 72.62 \\
 & \textbf{\ours} & \textbf{67.08} & 86.67 & \textbf{73.75} & 90.00 & \textbf{53.75} & \textbf{83.33} & 48.86 & \textbf{78.79} & 42.88 & \textbf{74.00} & \textbf{21.09} & 52.50 & \textbf{47.84} & \textbf{75.67} \\
\cmidrule(lr){1-16}
\multirow{2}{*}{Step 249}
 & \emph{w/o ss} & \textbf{69.58} & 86.67 & \textbf{75.42} & \textbf{93.33} & 54.58 & 76.67 & 47.35 & 75.76 & \textbf{45.62} & \textbf{75.00} & 22.34 & \textbf{57.50} & \textbf{49.45} & \textbf{76.05} \\
 & \textbf{\ours} & 67.50 & 86.67 & 72.08 & 90.00 & \textbf{55.00} & \textbf{80.00} & \textbf{52.27} & \textbf{84.85} & 45.00 & 71.00 & \textbf{22.50} & 52.50 & 49.29 & 74.90 \\
\cmidrule(lr){1-16}
\multirow{2}{*}{Step 259}
 & \emph{w/o ss} & 68.33 & 86.67 & 75.42 & 93.33 & \textbf{57.50} & 76.67 & 52.65 & 78.79 & \textbf{46.00} & 69.00 & 21.09 & 55.00 & 50.26 & 73.76 \\
 & \textbf{\ours} & \textbf{70.00} & 86.67 & \textbf{75.83} & 93.33 & 56.67 & \textbf{83.33} & \textbf{53.41} & \textbf{81.82} & 45.00 & \textbf{76.00} & \textbf{24.69} & \textbf{57.50} & \textbf{50.67} & \textbf{77.95} \\
\cmidrule(lr){1-16}
\multirow{2}{*}{Step 269}
 & \emph{w/o ss} & \textbf{73.33} & 86.67 & 73.33 & 90.00 & 53.33 & 73.33 & \textbf{56.82} & 78.79 & 46.31 & 75.00 & 22.50 & 50.00 & 50.97 & 74.52 \\
 & \textbf{\ours} & 72.92 & 86.67 & \textbf{78.33} & \textbf{93.33} & \textbf{60.00} & \textbf{83.33} & 53.79 & 78.79 & \textbf{47.38} & 75.00 & \textbf{22.97} & \textbf{52.50} & \textbf{52.35} & \textbf{76.43} \\
\bottomrule
\end{tabular}%
}
\end{table}

\begin{table}[tbp]
\centering
\caption{Problem-level mastery and test-time scaling for the controlled 350-step RL comparison across all $312$ benchmark problems ($9,984$ unassisted rollouts per method under the 81,920-token budget).
Part A counts problems by the number of correct rollouts out of $32$ and reports paired solved counts of each baseline against \ours on identical problems.
Part B gives the unbiased micro-average $\text{Pass@}k$ curves ($k \in \{1, 2, 4, 8, 16, 32\}$) at 80K and the micro-average $\text{Avg@32}$ completed within each generation budget from $8\text{K}$ to $80\text{K}$ tokens.}
\label{tab:app-test-time-scaling}
\resizebox{\textwidth}{!}{%
\begin{tabular}{lccccccccc}
\toprule
\multicolumn{10}{l}{\textbf{Part A: Problem-Level Mastery Distribution Out of $312$ Problems \& Head-to-Head Unlocking vs.\ \ours}} \\
\midrule
& \multicolumn{6}{c}{\textbf{Problem Count by Correct Rollouts Out of 32 (\%)}} & \multicolumn{3}{c}{\textbf{Paired Solved ($>0/32$) vs.\ \ours}} \\
\cmidrule(lr){2-7}\cmidrule(lr){8-10}
\textbf{Method (350 Steps)} & \textbf{Unsolved ($0$)} & \textbf{Low ($1\text{--}4$)} & \textbf{Mid ($5\text{--}16$)} & \textbf{High ($17\text{--}27$)} & \textbf{Near-Perf ($28\text{--}31$)} & \textbf{Perfect ($32$)} & \textbf{Only \ours} & \textbf{Only Comparator} & \textbf{Net Solved} \\
\midrule
GRPO & $100$ ($32.1\%$) & $57$ ($18.3\%$) & $41$ ($13.1\%$) & $47$ ($15.1\%$) & $40$ ($12.8\%$) & $27$ ($8.7\%$) & $52$ & $6$ & $\mathbf{+46}$ \\
DAPO & $105$ ($33.7\%$) & $48$ ($15.4\%$) & $43$ ($13.8\%$) & $45$ ($14.4\%$) & $31$ ($9.9\%$) & $40$ ($12.8\%$) & $56$ & $5$ & $\mathbf{+51}$ \\
HATCH & $102$ ($32.7\%$) & $48$ ($15.4\%$) & $46$ ($14.7\%$) & $38$ ($12.2\%$) & $40$ ($12.8\%$) & $38$ ($12.2\%$) & $53$ & $5$ & $\mathbf{+48}$ \\
SAGE & $70$ ($22.4\%$) & $38$ ($12.2\%$) & $48$ ($15.4\%$) & $41$ ($13.1\%$) & $\mathbf{61}$ ($\mathbf{19.6\%}$) & $54$ ($17.3\%$) & $21$ & $5$ & $\mathbf{+16}$ \\
w/o Hinter RL ($\alpha=0$) & $63$ ($20.2\%$) & $42$ ($13.5\%$) & $46$ ($14.7\%$) & $\mathbf{60}$ ($\mathbf{19.2\%}$) & $48$ ($15.4\%$) & $53$ ($17.0\%$) & $17$ & $8$ & $\mathbf{+9}$ \\
\textbf{\ours ($\alpha=0.3$)} & $\mathbf{54}$ ($\mathbf{17.3\%}$) & $48$ ($15.4\%$) & $48$ ($15.4\%$) & $54$ ($17.3\%$) & $52$ ($16.7\%$) & $\mathbf{56}$ ($\mathbf{17.9\%}$) & --- & --- & --- \\
\bottomrule
\end{tabular}%
}

\vspace{0.7em}
\resizebox{\textwidth}{!}{%
\begin{tabular}{lccccccccccccccc}
\toprule
\multicolumn{16}{l}{\textbf{Part B: Unbiased Micro-Average $\text{Pass@}k$ Scaling and Generation-Budget Scaling ($\text{Avg@32}$ Completed $\le B$ Tokens, $\%$)}} \\
\midrule
& \multicolumn{6}{c}{\textbf{Unbiased Micro $\text{Pass@}k$ (\%)}} & \multicolumn{7}{c}{\textbf{Micro $\text{Avg@32}$ Completed Within Budget $B$ (\%)}} & \multicolumn{2}{c}{\textbf{Length \& Trunc.}} \\
\cmidrule(lr){2-7}\cmidrule(lr){8-14}\cmidrule(lr){15-16}
\textbf{Method} & $k{=}1$ & $k{=}2$ & $k{=}4$ & $k{=}8$ & $k{=}16$ & $k{=}32$ & $8\text{K}$ & $16\text{K}$ & $24\text{K}$ & $32\text{K}$ & $48\text{K}$ & $64\text{K}$ & $80\text{K}$ & \textbf{Mean Tok.} & \textbf{Trunc.} \\
\midrule
GRPO & 36.48 & 44.15 & 50.79 & 56.96 & 62.83 & 67.95 & \textbf{15.21} & 31.39 & 35.76 & 36.39 & 36.48 & 36.48 & 36.48 & 14,221 & 0.33\% \\
DAPO & 37.65 & 45.08 & 51.31 & 56.79 & 61.88 & 66.35 & 13.23 & 31.02 & 36.45 & 37.38 & 37.65 & 37.65 & 37.65 & 15,270 & 0.17\% \\
HATCH & 37.79 & 45.38 & 52.15 & 58.27 & 63.42 & 67.31 & 14.16 & \textbf{32.94} & 37.37 & 37.77 & 37.79 & 37.79 & 37.79 & 13,814 & 0.07\% \\
SAGE & 50.39 & 58.28 & 64.53 & 69.88 & 74.34 & 77.56 & 12.79 & 29.69 & 41.59 & 47.75 & 50.21 & 50.38 & 50.39 & 21,546 & 0.42\% \\
\textbf{\ours} & \textbf{51.60} & \textbf{60.18} & \textbf{67.02} & \textbf{73.00} & \textbf{78.38} & \textbf{82.69} & 12.66 & 29.99 & \textbf{43.49} & \textbf{48.91} & \textbf{51.27} & \textbf{51.53} & \textbf{51.60} & 20,723 & 0.31\% \\
\bottomrule
\end{tabular}%
}
\end{table}

\begin{table}[tbp]
\centering
\caption{Extended test-time $\text{Pass@}k$ exploration scaling from $k=1$ to $k=512$ across all seven mathematical benchmarks ($312$ problems in total) under an 81,920-token generation budget, corresponding to Figure~\ref{fig:exp-pass512-scaling}.
We report $\text{Pass@}k$ in percent alongside solved problem counts at $k=32$ and $k=512$.
\textbf{Unsaturated Hard-4} pools the four Olympiad and frontier research benchmarks that remain unsaturated at $k=32$ (\textbf{HMMT\_Feb26}, \textbf{BeyondAIME}, \textbf{ArXivMath\_0526}, and \textbf{ArXivMath\_0626}; $222$ problems), and \textbf{Micro Average} weights all $312$ problems equally.
Best results within each benchmark comparison are highlighted in \textbf{bold}, and rows of \ours are shaded.}
\label{tab:app-pass512-scaling}
\setlength{\tabcolsep}{3.5pt}
\renewcommand{\arraystretch}{1.15}
\resizebox{\textwidth}{!}{%
\begin{tabular}{llcccccccccccc}
\toprule
\multirow{2}{*}{\textbf{Benchmark ($N$)}} & \multirow{2}{*}{\textbf{Model}} & \multicolumn{6}{c}{\textbf{Standard Evaluation Horizon ($\text{Pass@}k$, $\%$)}} & \multicolumn{4}{c}{\textbf{Extended Exploration Horizon ($\text{Pass@}k$, $\%$)}} & \multicolumn{2}{c}{\textbf{Solved Count}} \\
\cmidrule(lr){3-8}\cmidrule(lr){9-12}\cmidrule(lr){13-14}
 & & $k{=}1$ & $k{=}2$ & $k{=}4$ & $k{=}8$ & $k{=}16$ & $k{=}32$ & $k{=}64$ & $k{=}128$ & $k{=}256$ & $k{=}512$ & $@32$ & $@512$ \\
\midrule
\multirow{2}{*}{AIME25 ($30$)} & \texttt{Qwen3.5-4B-Base} & 81.35 & 87.27 & 89.92 & 92.47 & 95.32 & \textbf{96.67} & \textbf{96.67} & \textbf{96.67} & \textbf{96.67} & \textbf{96.67} & $\mathbf{29}/30$ & $\mathbf{29}/30$ \\
 & \cellcolor{youtuLightBlue}\textbf{\ours} & \cellcolor{youtuLightBlue}\textbf{86.77} & \cellcolor{youtuLightBlue}\textbf{90.72} & \cellcolor{youtuLightBlue}\textbf{92.24} & \cellcolor{youtuLightBlue}\textbf{93.95} & \cellcolor{youtuLightBlue}\textbf{95.91} & \cellcolor{youtuLightBlue}\textbf{96.67} & \cellcolor{youtuLightBlue}\textbf{96.67} & \cellcolor{youtuLightBlue}\textbf{96.67} & \cellcolor{youtuLightBlue}\textbf{96.67} & \cellcolor{youtuLightBlue}\textbf{96.67} & \cellcolor{youtuLightBlue}$\mathbf{29}/30$ & \cellcolor{youtuLightBlue}$\mathbf{29}/30$ \\
\midrule
\multirow{2}{*}{AIME26 ($30$)} & \texttt{Qwen3.5-4B-Base} & 82.50 & 90.79 & 93.92 & 95.28 & 96.29 & \textbf{96.67} & \textbf{96.67} & \textbf{96.67} & \textbf{96.67} & \textbf{96.67} & $\mathbf{29}/30$ & $\mathbf{29}/30$ \\
 & \cellcolor{youtuLightBlue}\textbf{\ours} & \cellcolor{youtuLightBlue}\textbf{89.48} & \cellcolor{youtuLightBlue}\textbf{93.64} & \cellcolor{youtuLightBlue}\textbf{95.02} & \cellcolor{youtuLightBlue}\textbf{95.96} & \cellcolor{youtuLightBlue}\textbf{96.59} & \cellcolor{youtuLightBlue}\textbf{96.67} & \cellcolor{youtuLightBlue}\textbf{96.67} & \cellcolor{youtuLightBlue}\textbf{96.67} & \cellcolor{youtuLightBlue}\textbf{96.67} & \cellcolor{youtuLightBlue}\textbf{96.67} & \cellcolor{youtuLightBlue}$\mathbf{29}/30$ & \cellcolor{youtuLightBlue}$\mathbf{29}/30$ \\
\midrule
\multirow{2}{*}{HMMT\_Feb25 ($30$)} & \texttt{Qwen3.5-4B-Base} & 74.27 & 84.13 & \textbf{90.00} & \textbf{94.84} & \textbf{98.30} & \textbf{100.00} & \textbf{100.00} & \textbf{100.00} & \textbf{100.00} & \textbf{100.00} & $\mathbf{30}/30$ & $\mathbf{30}/30$ \\
 & \cellcolor{youtuLightBlue}\textbf{\ours} & \cellcolor{youtuLightBlue}\textbf{78.33} & \cellcolor{youtuLightBlue}\textbf{85.31} & \cellcolor{youtuLightBlue}88.87 & \cellcolor{youtuLightBlue}90.49 & \cellcolor{youtuLightBlue}91.66 & \cellcolor{youtuLightBlue}93.33 & \cellcolor{youtuLightBlue}93.33 & \cellcolor{youtuLightBlue}93.33 & \cellcolor{youtuLightBlue}96.67 & \cellcolor{youtuLightBlue}96.67 & \cellcolor{youtuLightBlue}$28/30$ & \cellcolor{youtuLightBlue}$29/30$ \\
\midrule
\multirow{2}{*}{HMMT\_Feb26 ($33$)} & \texttt{Qwen3.5-4B-Base} & 68.47 & 77.16 & 81.48 & 83.69 & 85.63 & 87.88 & 87.88 & \textbf{90.91} & 90.91 & 93.94 & $29/33$ & $31/33$ \\
 & \cellcolor{youtuLightBlue}\textbf{\ours} & \cellcolor{youtuLightBlue}\textbf{69.70} & \cellcolor{youtuLightBlue}\textbf{79.69} & \cellcolor{youtuLightBlue}\textbf{86.07} & \cellcolor{youtuLightBlue}\textbf{89.26} & \cellcolor{youtuLightBlue}\textbf{90.69} & \cellcolor{youtuLightBlue}\textbf{90.91} & \cellcolor{youtuLightBlue}\textbf{90.91} & \cellcolor{youtuLightBlue}\textbf{90.91} & \cellcolor{youtuLightBlue}\textbf{93.94} & \cellcolor{youtuLightBlue}\textbf{100.00} & \cellcolor{youtuLightBlue}$\mathbf{30}/33$ & \cellcolor{youtuLightBlue}$\mathbf{33}/33$ \\
\midrule
\multirow{2}{*}{BeyondAIME ($100$)} & \texttt{Qwen3.5-4B-Base} & 56.66 & 65.78 & 71.84 & 76.17 & 80.32 & 85.00 & \textbf{90.00} & 90.00 & 93.00 & 97.00 & $85/100$ & $97/100$ \\
 & \cellcolor{youtuLightBlue}\textbf{\ours} & \cellcolor{youtuLightBlue}\textbf{59.59} & \cellcolor{youtuLightBlue}\textbf{67.75} & \cellcolor{youtuLightBlue}\textbf{74.55} & \cellcolor{youtuLightBlue}\textbf{79.80} & \cellcolor{youtuLightBlue}\textbf{83.87} & \cellcolor{youtuLightBlue}\textbf{87.00} & \cellcolor{youtuLightBlue}89.00 & \cellcolor{youtuLightBlue}\textbf{91.00} & \cellcolor{youtuLightBlue}\textbf{95.00} & \cellcolor{youtuLightBlue}\textbf{98.00} & \cellcolor{youtuLightBlue}$\mathbf{87}/100$ & \cellcolor{youtuLightBlue}$\mathbf{98}/100$ \\
\midrule
\multirow{2}{*}{ArXivMath\_0526 ($40$)} & \texttt{Qwen3.5-4B-Base} & 24.84 & 33.22 & 41.23 & 48.57 & 55.24 & 62.50 & 65.00 & 65.00 & 70.00 & 77.50 & $25/40$ & $31/40$ \\
 & \cellcolor{youtuLightBlue}\textbf{\ours} & \cellcolor{youtuLightBlue}\textbf{34.92} & \cellcolor{youtuLightBlue}\textbf{43.48} & \cellcolor{youtuLightBlue}\textbf{51.64} & \cellcolor{youtuLightBlue}\textbf{58.51} & \cellcolor{youtuLightBlue}\textbf{63.67} & \cellcolor{youtuLightBlue}\textbf{67.50} & \cellcolor{youtuLightBlue}\textbf{70.00} & \cellcolor{youtuLightBlue}\textbf{72.50} & \cellcolor{youtuLightBlue}\textbf{75.00} & \cellcolor{youtuLightBlue}\textbf{80.00} & \cellcolor{youtuLightBlue}$\mathbf{27}/40$ & \cellcolor{youtuLightBlue}$\mathbf{32}/40$ \\
\midrule
\multirow{2}{*}{ArXivMath\_0626 ($49$)} & \texttt{Qwen3.5-4B-Base} & 10.91 & 16.56 & 24.10 & 33.49 & 44.35 & 55.10 & \textbf{61.22} & 63.27 & 69.39 & 73.47 & $27/49$ & $36/49$ \\
 & \cellcolor{youtuLightBlue}\textbf{\ours} & \cellcolor{youtuLightBlue}\textbf{18.75} & \cellcolor{youtuLightBlue}\textbf{25.74} & \cellcolor{youtuLightBlue}\textbf{33.89} & \cellcolor{youtuLightBlue}\textbf{43.05} & \cellcolor{youtuLightBlue}\textbf{52.86} & \cellcolor{youtuLightBlue}\textbf{61.22} & \cellcolor{youtuLightBlue}\textbf{61.22} & \cellcolor{youtuLightBlue}\textbf{65.31} & \cellcolor{youtuLightBlue}\textbf{71.43} & \cellcolor{youtuLightBlue}\textbf{75.51} & \cellcolor{youtuLightBlue}$\mathbf{30}/49$ & \cellcolor{youtuLightBlue}$\mathbf{37}/49$ \\
\midrule
\multirow{2}{*}{\textbf{Unsaturated Hard-4 ($222$)}} & \texttt{Qwen3.5-4B-Base} & 42.58 & 50.74 & 57.22 & 62.90 & 68.65 & 74.77 & 78.83 & 79.73 & 83.33 & 87.84 & $166/222$ & $195/222$ \\
 & \cellcolor{youtuLightBlue}\textbf{\ours} & \cellcolor{youtuLightBlue}\textbf{47.64} & \cellcolor{youtuLightBlue}\textbf{55.88} & \cellcolor{youtuLightBlue}\textbf{63.16} & \cellcolor{youtuLightBlue}\textbf{69.26} & \cellcolor{youtuLightBlue}\textbf{74.40} & \cellcolor{youtuLightBlue}\textbf{78.38} & \cellcolor{youtuLightBlue}\textbf{79.73} & \cellcolor{youtuLightBlue}\textbf{81.98} & \cellcolor{youtuLightBlue}\textbf{86.04} & \cellcolor{youtuLightBlue}\textbf{90.09} & \cellcolor{youtuLightBlue}$\mathbf{174}/222$ & \cellcolor{youtuLightBlue}$\mathbf{200}/222$ \\
\midrule
\multirow{2}{*}{\textbf{Micro Average ($312$)}} & \texttt{Qwen3.5-4B-Base} & 53.20 & 61.31 & 67.04 & 71.93 & 76.72 & 81.41 & \textbf{84.29} & 84.94 & 87.50 & 90.71 & $254/312$ & $283/312$ \\
 & \cellcolor{youtuLightBlue}\textbf{\ours} & \cellcolor{youtuLightBlue}\textbf{58.37} & \cellcolor{youtuLightBlue}\textbf{65.69} & \cellcolor{youtuLightBlue}\textbf{71.49} & \cellcolor{youtuLightBlue}\textbf{76.24} & \cellcolor{youtuLightBlue}\textbf{80.26} & \cellcolor{youtuLightBlue}\textbf{83.33} & \cellcolor{youtuLightBlue}\textbf{84.29} & \cellcolor{youtuLightBlue}\textbf{85.90} & \cellcolor{youtuLightBlue}\textbf{89.10} & \cellcolor{youtuLightBlue}\textbf{91.99} & \cellcolor{youtuLightBlue}$\mathbf{260}/312$ & \cellcolor{youtuLightBlue}$\mathbf{287}/312$ \\
\bottomrule
\end{tabular}%
}
\end{table}

\FloatBarrier
\subsection{Supplementary Subgoal Quality Analyses}
\label{app:subgoal-quality-details}

\begin{figure}[tbp]
    \centering
    \begin{minipage}[c]{0.48\textwidth}
    \includegraphics[width=\linewidth]{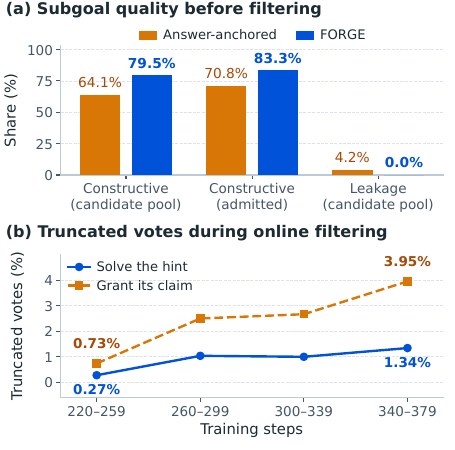}
    \end{minipage}\hfill
    \begin{minipage}[c]{0.48\textwidth}
    \caption{\textbf{Subgoal quality and online leakage-judge truncation.} \textbf{(a)} Before online filtering: candidate-pool Constructive share and shortcut leakage are averaged over audited steps 139, 179, and 219; admitted-group Constructive share is averaged over all six audited steps 19--219. Constructive combines \emph{Useful Subgoal} and \emph{Method / Setup}; shortcut leakage combines \emph{Direct Answer Leak} and \emph{Answer Proxy}. \textbf{(b)} Online vote truncation for two leakage tests. Each point pools truncated votes over all votes cast for that test within a nonoverlapping 40-step window. }
    \label{fig:subgoal-quality-summary}
    \end{minipage}
\end{figure}

Figure~\ref{fig:subgoal-quality-summary} pairs the quality advantage of reference-free extraction before online filtering with the truncation pressure faced by the later leakage judge.
Panel~(a) complements the candidate-pool time series in Figure~\ref{fig:subgoal-design-analysis}a with aggregate quality and leakage measurements for the early-stage windows specified in the caption (protocol in Appendix~\ref{app:subgoal-audit}).
Reference-free extraction achieves $79.5\%$ constructive candidate subgoals versus $64.1\%$ with answer-anchored extraction ($+15.4\text{ pp}$), and $83.3\%$ versus $70.8\%$ among admitted training groups ($+12.5\text{ pp}$).
Candidate-pool leakage at audited steps 139--219 is $0.0\%$ versus $4.2\%$.

\paragraph{Online leakage-judge protocol.}
\label{app:online-judge-diagnostics}
From step 220 onward, the answer-anchored baseline (\emph{w/ $a^\star$}) checks extracted hints after deduplication and before generating hint-guided solver rollouts.
The current policy serves as the judge: each request contains the original problem $q$, its reference answer $a^\star$, and the candidate hint, together with one of two separate test instructions.
The judge reasons about the hint and returns $\boxed{\texttt{yes}}$ or $\boxed{\texttt{no}}$, where \texttt{yes} means that the hint exposes the answer under that test.

\begin{enumerate}
    \item \textbf{Solve the hint: recovering the answer by completing the subtask.}
    The judge checks whether the hint's requested result gives $a^\star$ directly or through trivial arithmetic.
    This includes explicit answers, original-question restatements, and boundary claims that fix the target.
    For example, if the original asks for a total of $42$, a hint to evaluate $6\times7$ exposes that total through an auxiliary calculation.
    Intermediate counts, setups, and smaller analogous cases receive \texttt{no} when the target remains undetermined.
    The judge assesses the hinted task; no separate solver rollout is generated or scored.

    \item \textbf{Grant its claim: recovering the answer without completing the subtask.}
    The judge assumes that whatever the hint asks the student to prove, construct, show, or verify is already true, then checks whether $a^\star$ follows immediately or after one trivial arithmetic step.
    For example, a hint to prove that all valid configurations partition into six classes of seven supplies the total $42$ once the partition claim is accepted, even if proving that claim is difficult.
    Since solver reward checks the final answer, the student could skip that proof and still be rewarded.
    An intermediate lemma or identity should receive \texttt{no} if substantial work remains even after it is granted.
\end{enumerate}

\paragraph{Voting and failure handling.}
For each candidate, both tests sample up to four reasoning completions at temperature $0.7$.
The candidate is rejected if either test produces at least two \texttt{yes} votes; it then receives no guided solver rollouts, and its hinter trajectory receives negative feedback in joint RL.
Each test first casts three votes and requests the fourth only when exactly one of the first three is \texttt{yes}: zero positives cannot reach the threshold, while two or more already meet it.
A completed response is parsed for the final boxed verdict, with a trailing \texttt{yes}/\texttt{no} as fallback.
Truncated or unparseable responses contribute no positive (\texttt{yes}) verdict, so candidates whose verification votes are truncated are retained by default rather than filtered out.

\paragraph{Truncation during training.}
The per-vote generation cap is 16,384 tokens at steps 220--289, 32,768 at steps 290--349, and 49,152 at steps 350--379.
Figure~\ref{fig:subgoal-quality-summary}b reports observed truncation under this budget schedule, pooling the number of truncated votes over the number actually cast for each test in each 40-step window.
Across the four 40-step windows, truncation rises from $0.27\%$ to $1.34\%$ for the solve-the-hint test and from $0.73\%$ to $3.95\%$ for the grant-its-claim test.
Over the same windows, mean rollout response length grows from 9.1K to 18.7K tokens: as the policy generates longer reasoning chains, verification increasingly hits the token cap despite the expanded budget schedule, allowing more low-quality hints to slip through the filter.

\begin{figure}[tbp]
    \centering
    \includegraphics[width=\textwidth]{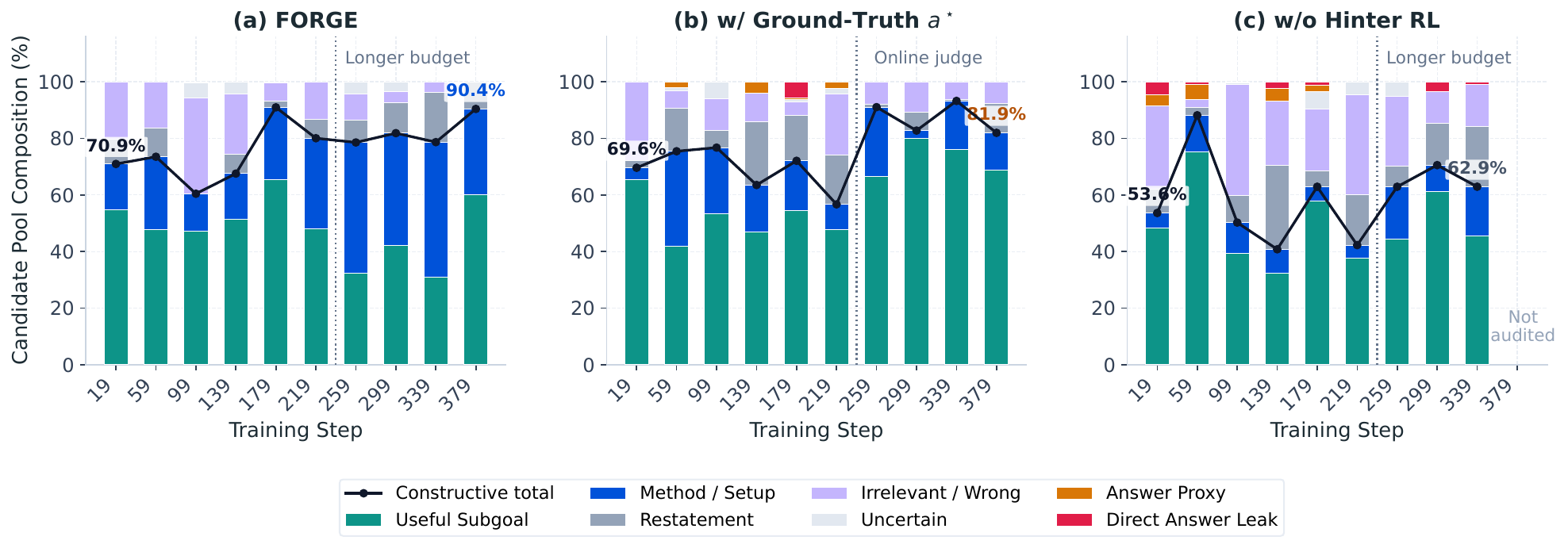}
    \caption{\textbf{Temporal composition of generated subgoals.} Candidate-pool shares across seven mutually exclusive semantic categories for \textbf{(a)} \ours, \textbf{(b)} answer-anchored joint RL, and \textbf{(c)} solver-only updates ($\alpha=0$), audited every 40 steps from step 19. Bars give inverse-probability-weighted shares; the black boundaries correspond to the Constructive curves in Figure~\ref{fig:subgoal-design-analysis}a. 
    }
    \label{fig:hinter-coevolution}
\end{figure}

\paragraph{Temporal subgoal composition.}
Figure~\ref{fig:hinter-coevolution} decomposes the overall Constructive curves in Figure~\ref{fig:subgoal-design-analysis}a into all seven semantic categories on the same 40-step grid.
While online filtering temporarily raises the answer-anchored constructive share over steps 259--339, increasing judge truncation in later training coincides with a rebound in non-constructive outputs ($10.3\%$ restatements and $7.8\%$ irrelevant or wrong hints at step 379, reducing its constructive share to $81.9\%$).
In contrast, \ours steadily eliminates irrelevant or wrong extractions ($20.2\%$ at step 19 to $0.0\%$ at step 379) and reaches $\mathbf{90.4\%}$ constructive guidance ($60.1\%$ explicit useful subgoals and $30.3\%$ method/setup guidance) without an auxiliary verification stage.
Table~\ref{tab:app-longitudinal-audit} reports the complete per-step estimates and confidence intervals.

\subsection{Length Dilution in Likelihood-Ratio Transfer Weighting}
\label{app:transfer-weight-analysis}

\begin{figure}[tbp]
    \centering
    \begin{minipage}[c]{0.48\textwidth}
    \includegraphics[width=\linewidth]{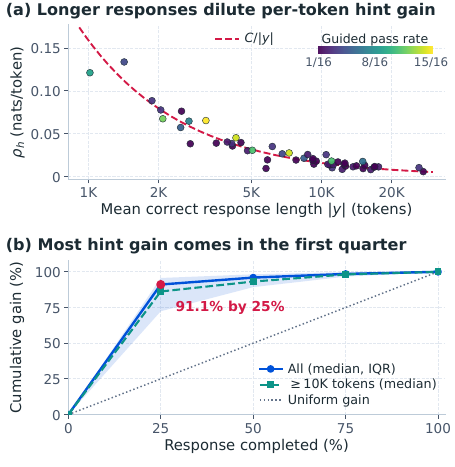}
    \end{minipage}\hfill
    \begin{minipage}[c]{0.48\textwidth}
    \caption{\textbf{Length dilution of per-token likelihood-ratio transfer weighting in long-horizon reasoning.}
    \textbf{(a)} Across $52$ mixed groups, mean per-token hinted-vs-unhinted log-likelihood gain $\rho_h$ decays along $C/|y|$ with mean correct response length $|y|$ regardless of guided pass rate (color), so discounting larger $\rho_h$ via $w_h$ (Eq.~\eqref{eq:hill-transfer-weight}) favors longer continuations over better hints.
    \textbf{(b)} Across $179$ correct trajectories, the first $25\%$ of tokens account for a median $91.1\%$ of the total log-likelihood gain.
    Among trajectories of at least $10\text{K}$ tokens, the corresponding median is $86.2\%$ (Table~\ref{tab:app-transfer-diagnostics}).}
    \label{fig:transfer-weight-diagnostics}
    \end{minipage}
\end{figure}

Likelihood-ratio transfer weighting~\citep{xia2026hill,wang2026hatch} discounts positive hint rewards according to the per-token log-likelihood gain of correct responses $\mathcal{C}_h$ under hinted versus unhinted contexts:
\begin{equation}
\begin{aligned}
    S_i &= \sum_{t=1}^{|y_i|}\left[\log\pi_\theta(y_{i,t}\mid\tilde{q},y_{i,<t})
          -\log\pi_\theta(y_{i,t}\mid q,y_{i,<t})\right],\\
    \rho_h &= \frac{1}{|\mathcal{C}_h|}\sum_{i\in\mathcal{C}_h}\frac{S_i}{|y_i|},
    \qquad w_h=\exp\!\left[-\frac{\max(\rho_h,0)}{T}\right],
\end{aligned}
\label{eq:hill-transfer-weight}
\end{equation}
where $T>0$ controls the discount and the positive reward becomes $+\alpha w_h$.
In long-horizon mathematical reasoning, however, $S_i$ is heavily concentrated near the beginning of the response: a median $\mathbf{91.1\%}$ of the total gain accumulates in the first $25\%$ of tokens, with negligible accumulation over the remaining $75\%$ (Figure~\ref{fig:transfer-weight-diagnostics}b).
Because a subgoal primarily steers the initial setup, the solver's own reasoning prefix drives subsequent token generation.
Once $S_i$ saturates early, a longer continuation inflates the denominator $|y_i|$ without increasing the numerator, driving $\rho_h$ down along $C/|y|$ both globally (Spearman $r=\mathbf{-0.916}$ with mean correct response length; Figure~\ref{fig:transfer-weight-diagnostics}a) and within individual source problems (median within-problem Spearman $r=\mathbf{-1.000}$; Table~\ref{tab:app-transfer-diagnostics}), which systematically inflates $w_h$.
Consequently, per-token length normalization favors longer solver continuations rather than better hints, while shrinking positive rewards to $+\alpha w_h$ (with negative rewards fixed at $-\alpha$) also attenuates the negative advantages of failed extractions (Eq.~\eqref{eq:hinter-advantage}).
Using uniform positive rewards avoids both effects without requiring extra hinted/unhinted likelihood-scoring passes.

\subsection{Training Time}
\label{app:elapsed-time}

\begin{figure}[tbp]
    \centering
    \begin{minipage}[c]{0.48\textwidth}
    \includegraphics[width=\linewidth]{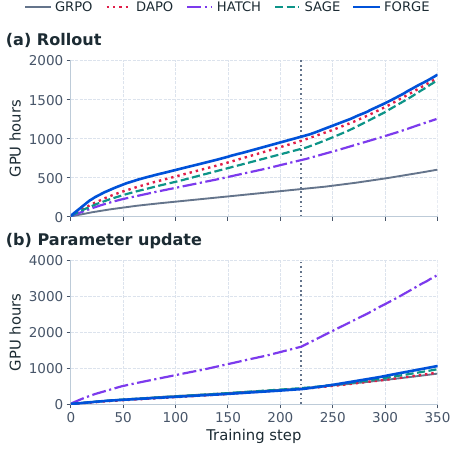}
    \end{minipage}\hfill
    \begin{minipage}[c]{0.48\textwidth}
    \caption{\textbf{Training time of the controlled 350-step comparison.}
    \textbf{(a)} Cumulative GPU hours of the rollout phase.
    \textbf{(b)} Cumulative GPU hours of the parameter-update phase.
    All curves use a matched compute configuration ($\text{CP}=2$ in the 16K stage and $\text{CP}=4$ in the 32K stage).
    The vertical dotted line marks the transition from a 16K to a 32K response budget at step 220.
    }
    \label{fig:app-elapsed-time}
    \end{minipage}
\end{figure}

Figure~\ref{fig:app-elapsed-time} compares cumulative GPU hours for the rollout and parameter-update phases across the controlled 350-step runs of Section~\ref{sec:exp-setup}, normalized to a matched compute configuration ($\text{CP}=2$ in the 16K stage and $\text{CP}=4$ in the 32K stage).
In the rollout phase, \ours incurs comparable GPU hours to DAPO and SAGE while achieving substantially stronger reasoning performance.
In the parameter-update phase, because \ours backfills fixed solver batch slots and optimizes hinter and solver trajectories in a single unified pass, joint hinter--solver training adds minimal overhead: its update cost remains close to GRPO, DAPO, and SAGE, increasing slightly only because \ours generates longer verified-correct reasoning chains with more active gradient tokens per step.

\subsection{Additional Comparison with \texorpdfstring{GRPO$_{256}$}{GRPO 256}}
\label{app:oversample-grpo-comparison}

When all $16$ natural attempts fail, a larger group can reveal an unassisted solution that the original sample missed.
GRPO$_{256}$ draws $240$ more responses to the same question in this case, keeps the original $16$, and applies the GRPO objective to the expanded group.
Prompts with at least one initial success retain their original group of $16$.
This comparison tests how much of the benefit of guided retries can be recovered by spending additional compute on the original prompt.

At the 350-step checkpoint, oversampling raises $\text{Avg@32}$ from $36.39\%$ to $\mathbf{44.74\%}$ ($+8.35$ percentage points) and $\text{Pass@32}$ from $67.95\%$ to $\mathbf{80.13\%}$ ($+12.18$ points) under the matched 32K budget (Table~\ref{tab:cmp_grpo_oversample}).
Both GRPO$_{256}$ and \ours solve $250$ of $312$ problems within 32 attempts, with different strengths across benchmarks.
GRPO$_{256}$ solves eight more BeyondAIME problems, while \ours solves one more HMMT\_Feb25 problem and seven more ArXivMath problems across the two months.
On $\text{Avg@32}$, \ours leads on all seven benchmarks, with $4,883$ correct responses out of $9,984$ compared with $4,467$ for GRPO$_{256}$ ($\mathbf{+4.17}$ percentage points).

The largest compute difference occurs during parameter updates.
Relative to \ours, GRPO$_{256}$ uses $1.07\times$ as many GPU hours for rollouts and $3.21\times$ for the backward pass, bringing its total training cost to $\mathbf{2.27\times}$ that of \ours.
The fixed solver batch in \ours allows multiple guided groups to compete for previously uninformative slots without expanding the solver update to include every sampled retry.

\begin{table}[htbp]
\centering
\caption{Oversampling \allfail problems after 350 training steps from \texttt{Qwen3.5-4B-Base} under the matched 32K evaluation budget.
GRPO$_{256}$ expands each $0/16$ group to $256$ responses.
Both metrics are percentages over unassisted responses, with column maxima in \textbf{bold} and \ours shaded.}
\label{tab:cmp_grpo_oversample}
\setlength{\tabcolsep}{2pt}
\renewcommand{\arraystretch}{1.2}
\resizebox{\textwidth}{!}{%
\begin{tabular}{lcccccccccccccccc}
\toprule
\multirow{2}{*}{Model / Method} & \multicolumn{2}{c}{\shortstack{\textbf{AIME}\\\textbf{25}}} & \multicolumn{2}{c}{\shortstack{\textbf{AIME}\\\textbf{26}}} & \multicolumn{2}{c}{\shortstack{\textbf{HMMT}\\\textbf{Feb25}}} & \multicolumn{2}{c}{\shortstack{\textbf{HMMT}\\\textbf{Feb26}}} & \multicolumn{2}{c}{\shortstack{\textbf{Beyond}\\\textbf{AIME}}} & \multicolumn{2}{c}{\shortstack{\textbf{ArXivMath}\\\textbf{0526}}} & \multicolumn{2}{c}{\shortstack{\textbf{ArXivMath}\\\textbf{0626}}} & \multicolumn{2}{c}{\shortstack{\textbf{Micro}\\\textbf{Average}}} \\
\cmidrule(lr){2-3}\cmidrule(lr){4-5}\cmidrule(lr){6-7}\cmidrule(lr){8-9}\cmidrule(lr){10-11}\cmidrule(lr){12-13}\cmidrule(lr){14-15}\cmidrule(lr){16-17}
 & Avg@32 & Pass@32 & Avg@32 & Pass@32 & Avg@32 & Pass@32 & Avg@32 & Pass@32 & Avg@32 & Pass@32 & Avg@32 & Pass@32 & Avg@32 & Pass@32 & Avg@32 & Pass@32 \\
\midrule
\texttt{Qwen3.5-4B-Base} & 65.10 & 86.67 & 66.04 & \textbf{93.33} & 52.40 & 83.33 & 43.56 & \textbf{87.88} & 33.81 & 66.00 & 11.25 & 50.00 & 4.46 & 24.49 & 35.24 & 66.03 \\
GRPO & 56.04 & 86.67 & 64.38 & 86.67 & 41.15 & 73.33 & 41.00 & 84.85 & 39.56 & 67.00 & 18.59 & 47.50 & 9.25 & 48.98 & 36.39 & 67.95 \\
GRPO$_{256}$ & 70.83 & \textbf{96.67} & 71.98 & \textbf{93.33} & 53.65 & 90.00 & 51.23 & \textbf{87.88} & 47.44 & \textbf{87.00} & 26.41 & 62.50 & 11.73 & 51.02 & 44.74 & \textbf{80.13} \\
\rowcolor{youtuLightBlue}
\textbf{\ours} & \textbf{77.81} & \textbf{96.67} & \textbf{81.25} & \textbf{93.33} & \textbf{60.52} & \textbf{93.33} & \textbf{56.44} & \textbf{87.88} & \textbf{51.22} & 79.00 & \textbf{27.03} & \textbf{67.50} & \textbf{12.37} & \textbf{61.22} & \textbf{48.91} & \textbf{80.13} \\
\bottomrule
\end{tabular}%
}
\end{table}
\FloatBarrier

\subsection{Scaling to a Larger Model}
\label{app:larger-model}

SAGE is the strongest reference-guided baseline in the controlled 4B experiment.
To test whether the gains over SAGE persist at a larger model size, we initialize both methods from \texttt{Qwen3.5-9B-Base} and follow their respective Stage-1 configurations in Appendix~\ref{app:math-training}.
We train for 220 steps at 16K and 130 steps at 32K.
We then evaluate the base model and both trained policies without hints.
The same 32K scoring budget and $32$ samples per problem as in the 4B comparison allow us to examine both single-attempt accuracy and problem coverage.

\begin{table}[htbp]
\centering
\caption{Mathematical reasoning on \texttt{Qwen3.5-9B-Base} after 350 RL steps.
We evaluate all three models on the same $312$ problems with a 32,768-token budget per response.
We report $\text{Avg@32}$ and $\text{Pass@32}$ in percent, with the best results in each column (including ties) in \textbf{bold} and \ours shaded.}
\label{tab:larger-model}
\setlength{\tabcolsep}{2pt}
\renewcommand{\arraystretch}{1.2}
\resizebox{\textwidth}{!}{%
\begin{tabular}{lcccccccccccccccc}
\toprule
\multirow{2}{*}{Model / Method} & \multicolumn{2}{c}{\shortstack{\textbf{AIME}\\\textbf{25}}} & \multicolumn{2}{c}{\shortstack{\textbf{AIME}\\\textbf{26}}} & \multicolumn{2}{c}{\shortstack{\textbf{HMMT}\\\textbf{Feb25}}} & \multicolumn{2}{c}{\shortstack{\textbf{HMMT}\\\textbf{Feb26}}} & \multicolumn{2}{c}{\shortstack{\textbf{Beyond}\\\textbf{AIME}}} & \multicolumn{2}{c}{\shortstack{\textbf{ArXivMath}\\\textbf{0526}}} & \multicolumn{2}{c}{\shortstack{\textbf{ArXivMath}\\\textbf{0626}}} & \multicolumn{2}{c}{\shortstack{\textbf{Micro}\\\textbf{Average}}} \\
\cmidrule(lr){2-3}\cmidrule(lr){4-5}\cmidrule(lr){6-7}\cmidrule(lr){8-9}\cmidrule(lr){10-11}\cmidrule(lr){12-13}\cmidrule(lr){14-15}\cmidrule(lr){16-17}
 & Avg@32 & Pass@32 & Avg@32 & Pass@32 & Avg@32 & Pass@32 & Avg@32 & Pass@32 & Avg@32 & Pass@32 & Avg@32 & Pass@32 & Avg@32 & Pass@32 & Avg@32 & Pass@32 \\
\midrule
\texttt{Qwen3.5-9B-Base} & 71.25 & 86.67 & 71.35 & 90.00 & 60.83 & 83.33 & 50.19 & 84.85 & 39.97 & 74.00 & 12.81 & 47.50 & 5.87 & 26.53 & 40.24 & 67.95 \\
SAGE & 75.31 & 93.33 & 79.38 & \textbf{96.67} & 61.04 & 93.33 & 60.13 & \textbf{87.88} & 52.34 & \textbf{87.00} & 24.38 & \textbf{62.50} & 13.46 & 51.02 & 49.12 & 80.45 \\
\rowcolor{youtuLightBlue}
\textbf{\ours} & \textbf{81.56} & \textbf{96.67} & \textbf{82.60} & \textbf{96.67} & \textbf{73.02} & \textbf{100.00} & \textbf{67.14} & \textbf{87.88} & \textbf{57.09} & \textbf{87.00} & \textbf{29.30} & \textbf{62.50} & \textbf{14.80} & \textbf{55.10} & \textbf{54.29} & \textbf{82.05} \\
\bottomrule
\end{tabular}%
}
\end{table}

\ours improves $\text{Avg@32}$ over SAGE on every benchmark, raising the micro-average from $49.12\%$ to $\mathbf{54.29\%}$ ($\mathbf{+5.17}$ percentage points).
The largest gain occurs on HMMT\_Feb25, where $\text{Avg@32}$ rises from $61.04\%$ to $73.02\%$, and \ours solves all $30$ problems within 32 attempts.
On HMMT\_Feb26, the two policies each solve $29$ of $33$ problems, yet \ours improves $\text{Avg@32}$ by $7.01$ points.
This difference illustrates how a policy can produce correct answers more frequently even when the total number of problems solved stays fixed.

Across the seven benchmarks, \ours improves $\text{Pass@32}$ on three and ties SAGE on four.
The additional coverage comes from AIME25 (one problem), HMMT\_Feb25 (two), and ArXivMath\_0626 (two).
These gains raise overall coverage from $251/312$ to $256/312$ ($80.45\%$ to $\mathbf{82.05\%}$, $\mathbf{+1.60}$ percentage points).
\FloatBarrier

\subsection{Periodic Evaluation During Training}
\label{app:periodic-eval}

\begin{figure}[htbp]
    \centering
    \includegraphics[width=\textwidth]{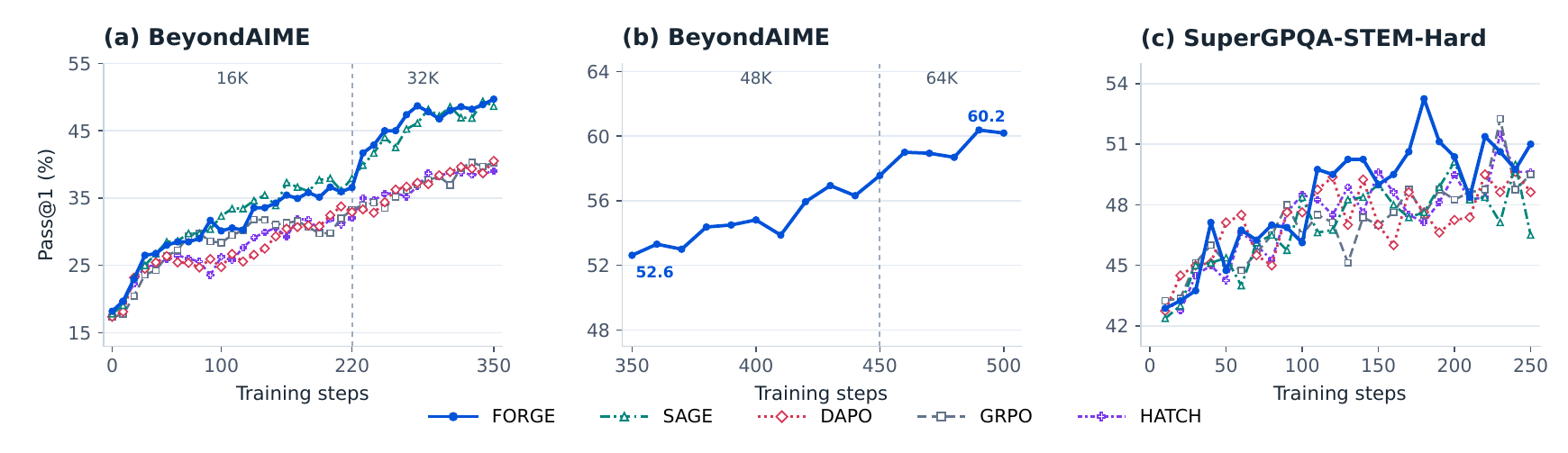}
    \caption{\textbf{Learning curves from periodic evaluations.}
    \textbf{(a)} BeyondAIME $\text{Pass@1}$ over 350 steps, with the evaluation generation cap matching the 16K or 32K training cap.
    \textbf{(b)} BeyondAIME $\text{Pass@1}$ on the final model's training branch, which diverges from the \ours run in (a) after 300 updates.
    Evaluation uses an 81,920-token cap throughout, while training switches to 48K with refreshed data after 350 updates and to 64K after 450 updates.
    \textbf{(c)} SuperGPQA-STEM-Hard $\text{Pass@1}$ over 250 steps under a shared periodic evaluation protocol.
    Each point averages 16 samples per question in (a,b) and four in (c).}
    \label{fig:app-eval-learning-curves}
\end{figure}

Figure~\ref{fig:app-eval-learning-curves} shows how unassisted accuracy changes across the controlled math comparison, the subsequent context scaling of \ours, and the science transfer runs.
For the science runs in panel~(c), we evaluate on a 200-question subset of SuperGPQA-STEM-Hard.
\FloatBarrier

\section{Why Unlocking \allfail Problems Beats Natural Backfilling}
\label{app:frontier-theory}

This appendix provides the complete derivations and proofs for Theorem~\ref{thm:mode-crowding-rescue} in Section~\ref{sec:method-theory}, together with rescue-probability bounds across semantic clusters and an extension to general parameterized policies.
Specifically, Proposition~1, Proposition~2, and Corollary~1 below establish Parts~(i), (ii), and (iii) of Theorem~\ref{thm:mode-crowding-rescue}, respectively, explaining why \ours leaves substantially fewer natural \allfail groups than DAPO's dynamic sampling~\citep{yu2025dapo} despite nearly matched mixed-group batch utilization (Figure~\ref{fig:exp-training-dynamics}).

\subsection{Three-Mode Shared-Policy Formulation}
\label{app:frontier-theory-setup}

Consider a shared policy $\pi_z$ choosing among three reasoning modes $m\in\{a,b,c\}$ via softmax over logits $z=(z_a,z_b,z_c)\in\mathbb{R}^3$, with probabilities $p_j=e^{z_j}/\sum_{u\in\{a,b,c\}}e^{z_u}>0$:
\begin{itemize}
    \item Mode $a$ (\emph{erroneous reasoning}) fails both easy and hard problems: $r(q_E,a)=0$ and $r(q_H,a)=0$.
    \item Mode $b$ (\emph{shallow or heuristic reasoning}) solves easy problems but fails hard frontier problems: $r(q_E,b)=1$ and $r(q_H,b)=0$.
    \item Mode $c$ (\emph{deep reasoning}) solves both easy and hard problems: $r(q_E,c)=1$ and $r(q_H,c)=1$.
\end{itemize}
Notice that mode $c$ succeeds on both problem types, so the model introduces no built-in task conflict between $q_E$ and $q_H$.
Let the dataset $\mathcal{D}$ place weight $\pi_E\in(0,1)$ on easy problems $q_E$ and $\pi_H=1-\pi_E\in(0,1)$ on hard problems $q_H$.
The unassisted success probabilities are $p_E=p_b+p_c=1-p_a$ and $p_H=p_c$.
Although every individual problem uses a binary verifier $r\in\{0,1\}$, the true dataset expected reward (unassisted average accuracy) automatically induces a three-level effective reward:
\begin{equation}
    J(z)
    = \pi_E p_E + \pi_H p_H
    = 0\cdot p_a + \pi_E\cdot p_b + 1\cdot p_c
    = \sum_{j\in\{a,b,c\}} p_j R_j,
    \qquad R=(0,\pi_E,1).
    \label{eq:theory-dataset-reward}
\end{equation}
Using the softmax Jacobian $\partial p_u/\partial z_j = p_u(\delta_{uj}-p_j)$, the exact gradients of $J(z)$ and $p_H(z)=p_c$ are
\begin{equation}
    (\nabla_z J)_j = p_j(R_j - J),
    \qquad
    (\nabla_z p_c)_j = p_c(\delta_{jc}-p_j).
    \label{eq:theory-exact-grads}
\end{equation}
For rollout group size $G\ge 2$, the dataset-wide unassisted \allfail rate and its complementary $\text{Pass@}G$ coverage are
\begin{equation}
    F_G(z) = \pi_E(1-p_E)^G + \pi_H(1-p_H)^G = \pi_E p_a^G + \pi_H(1-p_c)^G,
    \qquad
    C_G(z) = 1 - F_G(z).
    \label{eq:theory-allfail-rate}
\end{equation}

\paragraph{First-step GRPO group gradient.}
Consider any solver context $x$ whose logits differ from the unassisted logits by a locally constant context shift $\tilde{z}=z+\mathbf{b}_x$, giving sampling probabilities $\tilde{p}=\operatorname{softmax}(\tilde{z})$.
Unassisted prompts $q_E$ and $q_H$ have $\mathbf{b}_x=\mathbf{0}$, whereas a subgoal-guided prompt $\tilde{q}_H=\mathcal{P}_{\mathrm{solve}}(q_H,\hat{z})$ shifts the logits so that $\tilde{p}_c>p_c$.
At the rollout checkpoint ($\theta=\theta_{\mathrm{old}}$), the importance ratios equal one and clipping leaves the first-step surrogate gradient unchanged.
Holding the sampled group and advantages fixed during differentiation, we have $\nabla_z\log\tilde{p}_j = e_j - \tilde{p}$, where $e_j$ is the $j$-th standard basis vector.
For any realized binary mixed group of size $G$ with $0<k<G$ correct responses ($r_i=1$) and $G-k$ incorrect responses ($r_i=0$), the group-normalized advantages in Eq.~\eqref{eq:grpo-advantage} equal $\hat{A}_i=+(G-k)/[G(s_R+\delta)]$ for $r_i=1$ and $\hat{A}_i=-k/[G(s_R+\delta)]$ for $r_i=0$, where $s_R=\sqrt{(k/G)(1-k/G)}$.
Because $\sum_{i=1}^G\hat{A}_i=0$, the $\tilde{p}$ term cancels identically and the realized group gradient with respect to $z$ is
\begin{equation}
    \hat{g}_x
    = \frac{1}{G}\sum_{i=1}^G \hat{A}_i (e_{o_i}-\tilde{p})
    = \lambda_k\left(\frac{1}{k}\sum_{i:r_i=1}e_{o_i} - \frac{1}{G-k}\sum_{i:r_i=0}e_{o_i}\right),
    \qquad
    \lambda_k = \frac{k(G-k)}{G^2(s_R+\delta)} > 0.
    \label{eq:theory-group-grad}
\end{equation}

\subsection{Why Natural Backfilling (DAPO) Suppresses Unsampled Hard Modes}
\label{app:frontier-theory-dapo}

When a hard problem $q_H$ draws an \allfail natural group ($n_c=0$, occurring with probability $(1-p_c)^G$), its natural GRPO gradient vanishes by Eq.~\eqref{eq:zero-group-gradient}.
Dynamic sampling in DAPO discards $q_H$ and refills the batch slot with a natural mixed group from an easier problem $q_E$, where $n_a>0$ and $n_b+n_c>0$.
Although every such backfilled group has nonzero reward variance, it can still suppress mode $c$ and degrade the true objective.

\paragraph{Proposition 1 (Mode-crowding degradation under natural backfilling; proves Theorem~\ref{thm:mode-crowding-rescue}(i)).}
Consider a natural mixed group of size $G$ sampled on $q_E$ with counts $(n_a,n_b,n_c)$ satisfying $n_a>0$ and $k=n_b+n_c>0$.
\begin{enumerate}
    \item \emph{Realized unsampled-winner event ($n_c=0,n_a>0,n_b>0$).}
    The group gradient is $\hat{g}_{q_E}=\lambda_{n_b}(e_b-e_a)$, and its first-order projections onto $p_c$ and $J$ are
    \begin{align}
        \nabla_z p_c^\top \hat{g}_{q_E}
        &= -\lambda_{n_b} p_c(p_b - p_a),
        \label{eq:theory-dapo-single-pc}\\
        \nabla_z J^\top \hat{g}_{q_E}
        &= \lambda_{n_b}\big[p_b(\pi_E - J) + p_a J\big]
        = \lambda_{n_b}\big[\pi_E p_a(2p_b+p_c) - \pi_H p_c(p_b-p_a)\big].
        \label{eq:theory-dapo-single-J}
    \end{align}
    Hence, whenever $p_b>p_a$, this mixed group strictly decreases the hard-problem pass rate $p_H=p_c$ (raising $(1-p_c)^G$).
    Whenever $\pi_H p_c(p_b-p_a) > \pi_E p_a(2p_b+p_c)$---which necessarily requires $J>\pi_E$---a sufficiently small gradient ascent step strictly decreases the true dataset expected reward $J(z)$.
    \item \emph{Expectation over all mixed groups on $q_E$.}
    Conditioned on any success count $0<k<G$,
    \begin{align}
        \nabla_z p_c^\top \mathbb{E}[\hat{g}_{q_E}\mid k]
        &= \frac{\lambda_k p_c}{p_b+p_c}\Big[p_a(p_b+2p_c) - p_b(p_b-p_c)\Big],
        \label{eq:theory-dapo-exp-pc}\\
        \nabla_z J^\top \mathbb{E}[\hat{g}_{q_E}\mid k]
        &= \frac{\lambda_k}{p_b+p_c}\Big[\pi_E p_a\big((p_b+p_c)^2+p_b^2+p_c^2\big) + \pi_H p_c\big(p_a(p_b+2p_c)-p_b(p_b-p_c)\big)\Big].
        \label{eq:theory-dapo-exp-J}
    \end{align}
    Consequently, whenever $p_b(p_b-p_c) > p_a(p_b+2p_c)$, natural backfilling strictly shrinks $p_c$ even in expectation over all mixed groups on $q_E$, and decreases $J(z)$ in expectation whenever the negative second bracketed term outweighs the first.
\end{enumerate}

\noindent\emph{Proof.}
For part~(1), when $n_c=0$, all $k=n_b$ successes belong to mode $b$ and all $G-k=n_a$ failures belong to mode $a$, so Eq.~\eqref{eq:theory-group-grad} gives $\hat{g}_{q_E}=\lambda_{n_b}(e_b-e_a)$.
Dotting with Eq.~\eqref{eq:theory-exact-grads} yields $\nabla_z p_c^\top\hat{g}_{q_E}=\lambda_{n_b}(-p_c p_b + p_c p_a)=-\lambda_{n_b}p_c(p_b-p_a)$ and $\nabla_z J^\top\hat{g}_{q_E}=\lambda_{n_b}[p_b(\pi_E-J)-p_a(0-J)]$.
Substituting $J=\pi_E(p_b+p_c)+\pi_H p_c$ and $1-p_b-p_c=p_a$ simplifies the bracket to $\pi_E p_b - (p_b-p_a)[\pi_E(p_b+p_c)+\pi_H p_c] = \pi_E[p_b p_a + p_a(p_b+p_c)] - \pi_H p_c(p_b-p_a) = \pi_E p_a(2p_b+p_c)-\pi_H p_c(p_b-p_a)$.
Because $p_a J>0$, negativity of $p_b(\pi_E-J)+p_a J$ implies $J>\pi_E$.

For part~(2), independence of rollouts implies that, conditional on $0<k<G$ successes on $q_E$, each success equals $b$ with probability $p_b/(p_b+p_c)$ and $c$ with probability $p_c/(p_b+p_c)$, while every failure equals $a$.
Taking expectations in Eq.~\eqref{eq:theory-group-grad} gives $\mathbb{E}[\hat{g}_{q_E}\mid k] = \lambda_k\big(\frac{p_b}{p_b+p_c}e_b + \frac{p_c}{p_b+p_c}e_c - e_a\big)$.
Dotting with $\nabla_z p_c = (-p_c p_a, -p_c p_b, p_c(1-p_c))$ yields
\begin{equation}
    \nabla_z p_c^\top \mathbb{E}[\hat{g}_{q_E}\mid k]
    = \frac{\lambda_k p_c}{p_b+p_c}\big[p_c(1-p_c) - p_b^2 + p_a(p_b+p_c)\big]
    = \frac{\lambda_k p_c}{p_b+p_c}\big[p_a(p_b+2p_c) - p_b(p_b-p_c)\big],
\end{equation}
where we used $1-p_c=p_a+p_b$.
Similarly, since $p_E=1-p_a$ has gradient $\nabla_z p_E = -\nabla_z p_a = (-p_a(1-p_a), p_a p_b, p_a p_c)$, we obtain
\begin{equation}
    \nabla_z p_E^\top \mathbb{E}[\hat{g}_{q_E}\mid k]
    = \lambda_k p_a\left[(1-p_a) + \frac{p_b^2+p_c^2}{p_b+p_c}\right]
    = \frac{\lambda_k p_a}{p_b+p_c}\big[(p_b+p_c)^2+p_b^2+p_c^2\big].
\end{equation}
Combining $\nabla_z J = \pi_E\nabla_z p_E + \pi_H\nabla_z p_c$ gives Eq.~\eqref{eq:theory-dapo-exp-J}.
\hfill$\square$

The mechanism is purely geometric and requires no conflict between $q_E$ and $q_H$.
Because $q_E$'s binary verifier assigns reward $1$ equally to shallow mode $b$ and deep mode $c$, reinforcing $q_E$ directs a fraction $p_b/(p_b+p_c)$ of positive credit to $z_b$ and only $p_c/(p_b+p_c)$ to $z_c$.
When $b$ dominates and $c$ is scarce, raising $z_b$ expands the softmax partition function faster than $e^{z_c}$, crowding out the deep mode $c$ and locking $q_H$ into repeated \allfail outcomes.

\subsection{Why Unlocking \allfail Problems (\ours) Reverses the Update Direction}
\label{app:frontier-theory-forge}

Unlocking $q_H$ requires both sampling mode $c$ and converting the resulting group into a reliable unassisted improvement.

\paragraph{Access to mode $c$ via subgoal guidance and semantic clusters.}
For a single rollout group of size $G$ with success probability $p$, the probability of observing a mixed group is $m_G(p)=1-(1-p)^G-p^G$.
Spending $M$ additional natural rollout groups retrying $q_H$ at a frozen checkpoint produces at least one mixed group with probability
\begin{equation}
    R_{\mathrm{nat}}(M) = 1 - [1 - m_G(p_c)]^M \le M G p_c,
    \label{eq:theory-natural-rescue}
\end{equation}
which vanishes linearly as $p_c\to 0$.
In \ours, extracting $M$ subgoal candidates $\hat{z}_1,\dots,\hat{z}_M$ from the failed prefixes produces guided contexts $\tilde{q}_{H,1},\dots,\tilde{q}_{H,M}$ with lifted probabilities $\tilde{p}_{c,j}>p_c$.
Conditional on these contexts, independent guided groups yield at least one mixed group with probability
\begin{equation}
    R_{\mathrm{guide}} = 1 - \prod_{j=1}^M \big[1 - m_G(\tilde{p}_{c,j})\big].
    \label{eq:theory-guided-rescue}
\end{equation}
If a candidate list contains a subgoal with $\tilde{p}_{c,j}\in[\varepsilon,1-\varepsilon]$ with probability at least $\gamma$, the rescue probability remains at least $\gamma m_G(\varepsilon)$ even as $p_c\to 0$.
Moreover, if each semantic cluster carries an independent latent mixed-group probability $X$ whereas $M$ repeats within one cluster share the same $X$, convexity of $x\mapsto(1-x)^M$ implies $1-(1-\mathbb{E}[X])^M \ge 1-\mathbb{E}[(1-X)^M]$ (strict whenever $M>1$ and $X$ varies), explaining why semantic cluster coverage lifts rescue probability~\citep{tang2026lte}.
Under Eq.~\eqref{eq:hinter-reward}, the expected hinter reward $\mathbb{E}[r^{\mathrm{hint}}\mid \tilde{q}] = \alpha[2m_G(p_{\tilde{q}})-1]$ directly trains the hinter to propose contexts that maximize $m_G(p_{\tilde{q}})$.

\paragraph{Proposition 2 (Single-sample rescue guarantees positive improvement; proves Theorem~\ref{thm:mode-crowding-rescue}(ii)).}
Suppose subgoal guidance on $\tilde{q}_H$ yields any realized mixed group in which mode $c$ is sampled at least once ($n_c=k\in\{1,\dots,G-1\}$, $n_a+n_b=G-k\ge 1$).
Write $\alpha_a=n_a/(G-k)$ and $\alpha_b=n_b/(G-k)$ ($\alpha_a,\alpha_b\ge 0$, $\alpha_a+\alpha_b=1$).
Then the realized GRPO gradient $\hat{g}_{\tilde{q}_H}=\lambda_k(e_c-\alpha_a e_a-\alpha_b e_b)$ satisfies:
\begin{enumerate}
    \item \emph{Unconditional hard-problem unlocking:}
    \begin{equation}
        \nabla_z p_c^\top \hat{g}_{\tilde{q}_H}
        = \lambda_k p_c\big(1 - p_c + \alpha_a p_a + \alpha_b p_b\big)
        \ge \lambda_k p_c(1-p_c) > 0.
        \label{eq:theory-forge-pc}
    \end{equation}
    Every rescued group---even a single $1/G$ breakthrough---strictly increases the unassisted hard-problem pass rate $p_H=p_c$ and strictly lowers $(1-p_c)^G$.
    \item \emph{No degradation of true expected reward in the entire mode-crowding regime:}
    \begin{equation}
        \nabla_z J^\top \hat{g}_{\tilde{q}_H}
        = \lambda_k\Big[p_c(1-J) + \alpha_a p_a J + \alpha_b p_b(J - \pi_E)\Big].
        \label{eq:theory-forge-J}
    \end{equation}
    Whenever $J\ge\pi_E$---which strictly contains every state where natural backfilling can decrease $J$ in Proposition~1---all three terms are nonnegative and the first is strictly positive, yielding
    \begin{equation}
        \nabla_z J^\top \hat{g}_{\tilde{q}_H} \ge \lambda_k p_c(1-J) > 0
        \label{eq:theory-forge-J-bound}
    \end{equation}
    for every realized mixed group with $k\ge 1$ and every failure composition $(\alpha_a,\alpha_b)$.
\end{enumerate}

\noindent\emph{Proof.}
On $\tilde{q}_H$, the verifier grades against the original hard problem $q_H$, so $r(q_H,c)=1$ and $r(q_H,a)=r(q_H,b)=0$.
Every correct response is therefore mode $c$, and the failures consist of $n_a$ draws of $a$ and $n_b$ draws of $b$.
Substituting into Eq.~\eqref{eq:theory-group-grad} gives $\hat{g}_{\tilde{q}_H}=\lambda_k(e_c-\alpha_a e_a-\alpha_b e_b)$.
Dotting with $\nabla_z p_c=(-p_c p_a,-p_c p_b,p_c(1-p_c))$ immediately gives Eq.~\eqref{eq:theory-forge-pc}, and since $\alpha_a p_a+\alpha_b p_b>0$, the lower bound $\lambda_k p_c(1-p_c)>0$ holds unconditionally.
Dotting with $\nabla_z J = (-p_a J, p_b(\pi_E-J), p_c(1-J))$ gives
\begin{equation}
    \nabla_z J^\top \hat{g}_{\tilde{q}_H}
    = \lambda_k\big[p_c(1-J) - \alpha_a(-p_a J) - \alpha_b p_b(\pi_E-J)\big]
    = \lambda_k\big[p_c(1-J) + \alpha_a p_a J + \alpha_b p_b(J-\pi_E)\big].
\end{equation}
Since $0<J<1$, the first term is strictly positive, the second is nonnegative, and when $J\ge\pi_E$ the third is also nonnegative, proving Eq.~\eqref{eq:theory-forge-J-bound}.
\hfill$\square$

The contrast with Proposition~1 is sharp.
On $q_E$, binary verification cannot distinguish $b$ from $c$, so $b$ receives positive advantage and crowds out $c$.
On the unlocked hard problem $\tilde{q}_H$, binary verification assigns $r=0$ (negative advantage) to $b$ and $r=1$ (positive advantage) exclusively to $c$; sampling $c$ even once therefore flips the update direction on both $p_c$ and $J$.

\paragraph{Corollary 1 (Dataset-wide \allfail rate $F_G$ and $\text{Pass@}G$ coverage; proves Theorem~\ref{thm:mode-crowding-rescue}(iii)).}
From Eq.~\eqref{eq:theory-allfail-rate}, the gradient of dataset-wide $\text{Pass@}G$ coverage $C_G=1-F_G$ is
\begin{equation}
    \nabla_z C_G = -\nabla_z F_G
    = G\Big[\pi_E p_a^{G-1}\nabla_z p_E + \pi_H(1-p_c)^{G-1}\nabla_z p_c\Big]
    = S_G\,\nabla_z\tilde{J},
    \label{eq:theory-allfail-grad}
\end{equation}
where $S_G = G[\pi_E p_a^{G-1} + \pi_H(1-p_c)^{G-1}] > 0$ and $\tilde{J} = \tilde{\pi}_E p_E + \tilde{\pi}_H p_c$ has effective weights
\[
    \tilde{\pi}_E = \pi_E p_a^{G-1}/[\pi_E p_a^{G-1}+\pi_H(1-p_c)^{G-1}],\qquad \tilde{\pi}_H = 1-\tilde{\pi}_E.
\]
Because $p_a = 1-p_c-p_b < 1-p_c$ whenever $p_b>0$, the weight ratio $\tilde{\pi}_E/\tilde{\pi}_H = (\pi_E/\pi_H)[p_a/(1-p_c)]^{G-1}$ decays exponentially in $G$.
Consequently, whenever $\pi_H p_c(1-p_c)^{G-1} \ge \pi_E p_a^G$---a condition satisfied by orders of magnitude at $G=16$ even when hard problems are a small minority---we automatically have $\tilde{J}\ge\tilde{\pi}_E$:
\begin{itemize}
    \item By Proposition~2 applied to $\tilde{J}$, \emph{every} rescued \ours group ($k\ge 1$) strictly lowers the dataset-wide unassisted \allfail rate $F_G$ ($\nabla_z F_G^\top\hat{g}_{\tilde{q}_H}<0$).
    \item By Proposition~1 applied to $\tilde{J}$, whenever $p_b(p_b-p_c)>p_a(p_b+2p_c)$ and $G$ is sufficiently large, DAPO's natural backfilling on $q_E$ strictly \emph{increases} $F_G$ both on the $n_c=0$ event and in expectation over all mixed groups.
\end{itemize}

\paragraph{Coupled fixed-batch comparison.}
In a coupled one-step update from a shared checkpoint where both methods retain the identical natural mixed groups and fill every remaining slot to full capacity, DAPO backfills with $q_E$ whereas \ours backfills with a rescued $\tilde{q}_H$.
Under the conditions of Corollary~1, every backfilled slot satisfies $\nabla_z p_c^\top(\hat{g}_{\tilde{q}_H}-\mathbb{E}[\hat{g}_{q_E}\mid k])>0$ and $\nabla_z F_G^\top(\hat{g}_{\tilde{q}_H}-\mathbb{E}[\hat{g}_{q_E}\mid k])<0$, giving \ours a strictly stronger first-order reduction in the unassisted \allfail rate at identical mixed-group batch utilization.

\subsection{Extension to General Parameterized Policies}
\label{app:frontier-theory-general}

In a general autoregressive policy $\pi_\theta$ with constant response length $L$, let $p_x=\Pr_{o\sim\pi_\theta(\cdot\mid x)}[r^{\mathrm{solve}}(q,o)=1]$ and $\ell_x=\log[p_x/(1-p_x)]$ for $0<p_x<1$.
By the score identity $\mathbb{E}[\nabla_\theta\log\pi_\theta(o\mid x)\mid r=1]=\nabla_\theta p_x/p_x$ and $\mathbb{E}[\nabla_\theta\log\pi_\theta(o\mid x)\mid r=0]=-\nabla_\theta p_x/(1-p_x)$, the token-averaged group gradient at the rollout checkpoint satisfies the count-conditional log-odds identity
\begin{equation}
    \mathbb{E}[\hat{g}_x\mid x,k] = \frac{\lambda_k}{L}\nabla_\theta\ell_x
    \label{eq:theory-general-alignment}
\end{equation}
for any mixed group with $0<k<G$ (cf.\ binary-reward gradient alignment in GradAlign, Theorem~4.2 and Appendix~C.2).\footnote{\url{https://arxiv.org/abs/2602.21492}}
Applying Eq.~\eqref{eq:theory-general-alignment} to unassisted $\text{Pass@}K$ coverage $C_K(q;\theta)=1-(1-p_q)^K$, whose gradient is $\nabla_\theta C_K(q;\theta)=K p_q(1-p_q)^K\nabla_\theta\ell_q$, the first-order expected transfer from a rescued guided group on $\tilde{q}$ is
\begin{equation}
    \mathbb{E}[\Delta C_K(q)\mid \tilde{q},k]
    = \eta\frac{\lambda_k}{L}K p_q(1-p_q)^K\langle\nabla_\theta\ell_q,\nabla_\theta\ell_{\tilde{q}}\rangle + O(\eta^2).
    \label{eq:theory-general-transfer}
\end{equation}
In the three-mode softmax model of Sections~\ref{app:frontier-theory-setup}--\ref{app:frontier-theory-forge}, any additive subgoal shift $\tilde{z}=z+\mathbf{b}$ automatically guarantees positive alignment $\langle\nabla_z\ell_{q_H},\nabla_z\ell_{\tilde{q}_H}\rangle = 1 + \frac{p_a\tilde{p}_a+p_b\tilde{p}_b}{(p_a+p_b)(\tilde{p}_a+\tilde{p}_b)} > 1$ (with exact equality $\nabla_z\ell_{\tilde{q}_H}=\nabla_z\ell_{q_H}$ when $b_a=b_b$).
In a full neural policy, Eq.~\eqref{eq:theory-general-transfer} shows that unlocking \allfail problems transfers to unassisted coverage whenever subgoal guidance raises $\tilde{p}_q$ while maintaining positive gradient alignment $\langle\nabla_\theta\ell_q,\nabla_\theta\ell_{\tilde{q}}\rangle>0$---a condition that \ours protects by using reference-free, question-only subgoals rather than answer-leaking shortcuts (Section~\ref{sec:method-subgoal-generation}).
This theoretical contrast aligns with the training dynamics in Figure~\ref{fig:exp-training-dynamics}: although both DAPO and \ours fill nearly all solver batch slots with mixed-outcome groups, \ours drives the unassisted \allfail ratio markedly lower.

\section{Case Study}
\label{app:case-study}

\subsection{Multi-Entry Subgoal Complementarity vs.\ Single-Path Hinting}
\label{app:case-study-complementarity}

To concretely illustrate why extracting and grouping multiple subgoals from diverse failed rollouts (Sections~\ref{sec:method-subgoal-generation}--\ref{sec:method-guided-generation} and Figure~\ref{fig:subgoal-design-analysis}b--c) rescues frontier problems that single-path reference-solution hinting misses, we present a side-by-side comparison between SAGE~\citep{liao2026sage} and \ours on the exact same training problem encountered at step 309.

\begin{tcolorbox}[colback=youtuBg, colframe=youtuBlue!60!black, title=\textbf{Source Frontier Problem at Step 309 (Natural Rollouts: $0/16$ Correct, $11/16$ Truncated)}, fonttitle=\small\bfseries]
\small
\textbf{Problem ($q$):} How many ways can a $4 \times 4$ board be filled with nonnegative integers such that the sum of the numbers in each row and each column is $3$?\\[3pt]
\textbf{Ground-Truth Answer ($a^\star$):} $2008$
\end{tcolorbox}

\paragraph{Single-path reference-solution hinting in SAGE ($0/16$ correct).}
When the initial $16$ unhinted rollouts fail, SAGE escalates to its maximum level-3 hint derived from the reference solution and broadcasts a single shared hint across all $16$ guided solver rollouts:
\begin{quote}
\small\itshape
``This problem is about counting integer solutions to a system of linear equations. Think about using the stars and bars method to first count the row configurations, then consider how the column sums constrain the choices for subsequent rows. Is there a known combinatorial formula or principle that applies to this specific case of a 4x4 board with row and column sums of 3?''
\end{quote}
Because naively applying stars-and-bars row by row leads to severe branching over asymmetric column-sum residuals across four rows, all $16$ guided rollouts in SAGE get bogged down in casework or miscount overlaps, finishing with $0/16$ correct solutions.

\paragraph{Multi-entry failure-grounded subgoal exploration in \ours ($2/16$ unlocked via a unique cluster).}
From the $16$ failed natural thinking prefixes (which variously attempted Birkhoff--von Neumann permutation decomposition, single-row weak compositions, and bounded-entry casework), \ours extracts $11$ valid subgoal groups and clusters them via $\mathcal{P}_{\mathrm{dedup}}$ into $\mathbf{9}$ \textbf{distinct semantic clusters} (including $2$ alternative formulations retained within the candidate budget; Appendix~\ref{app:implementation-candidates}).
As shown in Table~\ref{tab:case-contingency-clusters}, eight of the nine semantic directions—including binary $\{0,1\}$ matrix reduction (Cluster 0), single-row stars-and-bars (Cluster 1, mirroring SAGE's direction), permutation triples (Cluster 2), bounded $\{0,1,2\}$ entries (Clusters 7 and 8), bipartite matchings (Cluster 12), and the still-complex $3\times 3$ reduction (Cluster 14)—fail completely ($0/16$ or $0/32$ across $160$ guided trajectories), confirming that additional rollouts along unproductive formulations do not unlock the problem.

Crucially, \textbf{Cluster 6} asks the solver to first count $2\times 2$ nonnegative integer boards with row and column sums equal to $3$.
Conditioned on this single $G=16$ subgoal group, $2/16$ solver trajectories successfully unlock the original $4\times 4$ problem: after rapidly solving the $2\times 2$ warmup ($4$ boards, parameterized by a single free entry $a_{11} \in \{0,1,2,3\}$), the solver generalizes the two-row structure by partitioning the $4\times 4$ board into top and bottom $2\times 4$ halves indexed by the column-sum profile $\mathbf{c} = (c_1, c_2, c_3, c_4)$ of the first two rows ($\sum_{j=1}^4 c_j = 6$, $0 \le c_j \le 3$).
By symmetry between the top two rows (column sums $c_j$) and bottom two rows (column sums $3 - c_j$), the solver computes the number of valid two-row configurations $N(\mathbf{c})$ for each partition type of $6$ and sums $N(\mathbf{c})\cdot N(\mathbf{3}-\mathbf{c})$ across all five profile classes— obtaining $96 + 864 + 224 + 224 + 600 = \mathbf{2008}$—converting a $0/16$ dead end into a verified mixed training group ($p_{\mathrm{guide}} = 2/16$).

\begin{table}[htbp]
\centering
\caption{All $9$ distinct semantic subgoal clusters ($11$ evaluated subgoal groups) extracted by \ours from the $G=16$ failed natural rollouts on the $4\times 4$ contingency-table problem at step 309 ($a^\star = 2008$). Only Cluster 6 unlocks a learnable mixed solver group ($2/16$).}
\label{tab:case-contingency-clusters}
\resizebox{\textwidth}{!}{%
\begin{tabular}{cc>{\raggedright\arraybackslash}p{10.6cm}cc}
\toprule
\textbf{Cluster ID} & \textbf{Cand.\ ID} & \textbf{Extracted Question-Only Subgoal ($\hat{z}_{q,k}$)} & \textbf{Role} & \textbf{Guided Pass Rate} \\
\midrule
0 & 0 & \texttt{How many 4x4 matrices with entries 0 or 1 have each row and column sum equal to 3?} & Representative & $0 / 16$ \\
0 & 4 & \texttt{How many $4 \times 4$ matrices with entries 0 or 1 satisfy that each row sum is 3 and each column sum is 3?} & Alternative & $0 / 16$ \\
1 & 1 & \texttt{How many ways can a single row of a 4x4 board be filled with nonnegative integers such that the sum of the numbers is 3?} & Representative & $0 / 16$ \\
1 & 10 & \texttt{What is the number of ways to distribute 3 indistinguishable balls into 4 distinguishable boxes?} & Alternative & $0 / 16$ \\
2 & 2 & \texttt{What is the number of unordered triples of permutations of the set \{1,2,3,4\}?} & Representative & $0 / 16$ \\
3 & 3 & \texttt{How many ways can a $2 \times 2$ board be filled with nonnegative integers such that the sum of the numbers in each row and each column is 2?} & Representative & $0 / 16$ \\
\midrule
\textbf{6} & \textbf{6} & \textbf{\texttt{How many ways can a $2 \times 2$ board be filled with nonnegative integers such that the sum of the numbers in each row and each column is 3?}} & \textbf{Representative} & $\mathbf{2 / 16}$ \textbf{(Unlocked)} \\
\midrule
7 & 7 & \texttt{How many $4 \times 4$ matrices with entries $0$, $1$, or $2$ satisfy that each row and each column sum to $3$?} & Representative & $0 / 16$ \\
8 & 8 & \texttt{How many 3 $\times$ 3 matrices with entries from \{0, 1, 2\} have every row and every column sum equal to 3?} & Representative & $0 / 16$ \\
12 & 12 & \texttt{How many perfect matchings are there in the complete bipartite graph $K_{4,4}$?} & Representative & $0 / 16$ \\
14 & 14 & \texttt{How many ways can a $3 \times 3$ board be filled with nonnegative integers such that the sum of the numbers in each row and each column is 3?} & Representative & $0 / 16$ \\
\bottomrule
\end{tabular}%
}
\end{table}

\subsection{Reference-Free Subgoals vs.\ Reference- and Answer-Anchored Spoilers}
\label{app:case-study-spoilers}

To illustrate why conditioning hint generation on reference solutions or the ground-truth answer $a^\star$ induces shortcut leakage and superficial restatements (Section~\ref{sec:method-subgoal-generation}, Figures~\ref{fig:intro-sage-audit} and \ref{fig:subgoal-design-analysis}a), we present three representative cases from our source-blinded semantic audit.

\paragraph{Case 2A: Reference-solution hinting discloses decisive steps as arithmetic proxies.}
When an unhinted group fails in SAGE, escalating along a privileged reference solution frequently hands the solver the decisive mathematical construction, reducing an Olympiad- or research-level proof to trivial arithmetic while still producing a mixed training group ($0 < p_{\mathrm{guide}} < 1$).

\begin{tcolorbox}[colback=youtuBg, colframe=youtuBlue!60!black, title=\textbf{Case 2A: Reference-Based Decisive-Step Spoilers in Admitted Mixed Groups (SAGE)}, fonttitle=\small\bfseries, breakable]
\small
\textbf{Example 1 (Board Domination, Step 59, Level 2, $a^\star = 50$):}
What is the smallest $k$ such that $k$ cells can be marked on a $10 \times 11$ board so that any placement of a three-cell L-shaped piece will touch at least one marked cell?
\begin{itemize}
    \item \textbf{SAGE Hint (\texttt{answer\_proxy}, $p_{\mathrm{guide}} = 14/16$):} \emph{``Using the condition from the previous hint, consider the 10x10 sub-board. Partition it into disjoint 2x2 blocks. How many such blocks are there, and what is the minimum number of marked cells needed if each block must contain at least two marked cells?''}
    \item \textbf{Audit Analysis:} Partitioning the $10\times 10$ sub-board into $25$ disjoint $2\times 2$ blocks with $2$ marked cells per block reduces the problem to computing $25 \times 2 = 50 = a^\star$, bypassing both the discovery of the sub-board partition and the upper-bound construction.
\end{itemize}

\medskip
\textbf{Example 2 (Lie Algebra Homomorphisms, Step 219, Level 3, $a^\star = 7$):}
How many injective homomorphisms are there between the Lie algebras $\mathfrak{sl}_2$ and $\mathfrak{sp}_6$, up to conjugation by $Sp_6$?
\begin{itemize}
    \item \textbf{SAGE Hint (\texttt{answer\_proxy}, $p_{\mathrm{guide}} = 14/16$):} \emph{``Examine the valid partitions of 6 where odd parts have even multiplicities. Exclude the partition corresponding to the zero orbit (since we need injective homomorphisms), and count the remaining valid partitions.''}
    \item \textbf{Audit Analysis:} The hint supplies the complete classification theorem translating $\mathfrak{sl}_2 \hookrightarrow \mathfrak{sp}_6$ conjugacy classes into symplectic partitions of $6$, leaving only mechanical enumeration ($8 - 1 = 7 = a^\star$).
\end{itemize}
\end{tcolorbox}

\paragraph{Case 2B: Answer-anchored extraction vs.\ reference-free decomposition on identical problems.}
Even without a full reference solution, exposing the scalar answer $a^\star$ to the hinter allows it to work backward from the target value—either embedding $a^\star$ into a quantitative assertion to prove or restating the original target.
Withholding $a^\star$ forces \ours to extract genuine intermediate subproblems from the failed reasoning prefixes.

\begin{tcolorbox}[colback=youtuBg, colframe=youtuBlue!60!black, title=\textbf{Case 2B: Side-by-Side Comparison on Identical Frontier Problems at Step 219}, fonttitle=\small\bfseries, breakable]
\small
\textbf{Problem 1 (Circular Inequality Extremal Count, $a^\star = 49$):}
Around a circle, $100$ integers are written. Each of these numbers is greater than the sum of the two numbers that follow it in a clockwise direction. What is the maximum number of positive numbers that can be among the written numbers?
\begin{itemize}
    \item \textbf{w/ $a^\star$ (\texttt{answer\_proxy}, $p_{\mathrm{guide}} = 16/16$, zero GRPO variance):} \texttt{Prove that there are at least 51 negative integers among the 100 written numbers. This subgoal can guide the solver toward an upper bound on the number of positive integers, as minimizing the number of negatives implies maximizing the positives. After establishing that at least 51 numbers must be negative, the maximum possible number of positive integers follows directly.}
    \item \textbf{w/ $a^\star$ (\texttt{restatement}, $p_{\mathrm{guide}} = 1/16$):} \texttt{What is the maximum possible number of positive integers that can appear among the 100 integers written around the circle while satisfying the condition $a_i > a_{i+1} + a_{i+2}$ for every index $i$?}
    \item \textbf{\ours (\texttt{useful\_subgoal}, $p_{\mathrm{guide}} = 1/16$, unlocked):} \texttt{What constraints must be satisfied if two consecutive integers are positive?}
\end{itemize}
\textbf{Mechanism:} Conditioning on $a^\star = 49$ lets the hinter encode $100 - 49 = 51$ directly into the prompt (collapsing all $16$ solver rollouts to $49$ with zero gradient signal) or fall back to a verbatim restatement.
Without $a^\star$, \ours isolates the key structural lemma—that two adjacent positive entries propagate counterclockwise around the cycle to force all entries positive, yielding a contradiction—while leaving the solver to rule out the alternating $50$-positive case and construct a valid $49$-positive configuration.

\medskip
\textbf{Problem 2 (Induced Subgraphs in Acyclic Graphs, $a^\star = 1517$):}
In every acyclic graph with $2022$ vertices we can choose $k$ of the vertices such that every chosen vertex has at most $2$ edges to chosen vertices. Find the maximum possible value of $k$.
\begin{itemize}
    \item \textbf{w/ $a^\star$ (\texttt{answer\_proxy}, $p_{\mathrm{guide}} = 16/16$, zero GRPO variance):} \texttt{Show that in any acyclic graph with $n$ vertices, there exists a set of at least $\lceil \frac{3}{4}n \rceil$ vertices such that each chosen vertex has at most 2 neighbors among the chosen vertices.}
    \item \textbf{\ours (\texttt{useful\_subgoal}, $p_{\mathrm{guide}} = 1/16$, unlocked):} \texttt{In a forest where every internal vertex has exactly two pendant leaves, what is the maximum number of vertices that can be chosen so that each chosen vertex has at most two edges to vertices in the chosen set?}
\end{itemize}
\textbf{Mechanism:} The answer-anchored hint supplies the exact $\lceil 3n/4 \rceil$ formula (evaluating immediately to $\lceil 6066/4 \rceil = 1517$), whereas \ours proposes a concrete extremal tree family from the failed prefix's structural exploration without disclosing the target bound.
\end{tcolorbox}

\paragraph{Case 2C: How midway-impasse prefixes directly reveal intermediate subgoals.}
Our prefix audit (Table~\ref{tab:app-stalled-prefix-audit}) shows that $71.6\%$ of $0/16$ rollouts establish a valid setup before reaching a midway reasoning impasse at a specific intermediate obstacle.
Below we trace how \ours turns two distinct midway impasses on the same Bessel-function integral into complementary subproblems that unlock the group without $a^\star$.

\begin{tcolorbox}[colback=youtuBg, colframe=youtuBlue!60!black, title=\textbf{Case 2C: From Midway Reasoning Impasses to Unlocking Subgoals (Step 19)}, fonttitle=\small\bfseries, breakable]
\small
\textbf{Problem ($q$):} Calculate the integral $\int_{-\infty}^\infty \frac{J_1(x-a)}{x-a}\frac{J_1(x-b)}{x-b}\,dx$. \quad
\textbf{Ground-Truth Answer ($a^\star$):} $\frac{8(\sin(a-b)-(a-b)\cos(a-b))}{\pi(a-b)^3}$
\begin{itemize}
    \item \textbf{Failed Prefix 1 (midway impasse, truncated at $16,384$ tokens):} Correctly reduces the integral to a shift-invariant convolution in $d = a - b$ and invokes Plancherel's theorem, but reaches an impasse while attempting to evaluate the Fourier transform $F(k) = \int_{-\infty}^\infty \frac{J_1(x)}{x}e^{-ikx}\,dx$ in closed form.
    \item \textbf{Extracted Subgoal 1 (\texttt{useful\_subgoal}, $p_{\mathrm{guide}} = 4/16$, unlocked):} \texttt{Compute the Fourier transform of the function $f(x)=\frac{J_1(x)}{x}$, i.e., find $F(k)=\int_{-\infty}^\infty \frac{J_1(x)}{x}\,e^{-ikx}\,dx$.}
    \item \textbf{Failed Prefix 2 (midway impasse, truncated at $16,384$ tokens):} Attempts a series and Parseval reduction on the same integral but reaches an impasse calibrating the $a=b$ normalization constant before handling the general shift $a-b$.
    \item \textbf{Extracted Subgoal 2 (\texttt{useful\_subgoal}, $p_{\mathrm{guide}} = 5/16$, unlocked):} \texttt{Evaluate the integral $\int_{-\infty}^\infty \left( \frac{J_1(x)}{x} \right)^2 dx$.}
\end{itemize}
\textbf{Mechanism:} Neither failed rollout reaches the final closed form, yet each prefix walks directly up to a well-defined analytical bottleneck; isolating that bottleneck as a standalone subproblem lets the guided solver resolve the obstacle first and complete the convolution integral.
\end{tcolorbox}

\subsection{Co-Evolution of Problem Decomposition via Direct Hinter RL}
\label{app:case-study-hinter-rl}

Section~\ref{sec:method-joint-training} and Figure~\ref{fig:subgoal-design-analysis}a show that freezing the hinter to the evolving solver weights without direct hinter RL ($\alpha=0$) leaves a large fraction of extractions as trivial restatements or off-target questions.
Below we compare extractions from \emph{w/o Hinter RL} ($\alpha=0$) and \ours ($\alpha=0.3$) on the same architectural geometry problem.

\begin{tcolorbox}[colback=youtuBg, colframe=youtuBlue!60!black, title=\textbf{Case 3: Direct Hinter RL ($\alpha=0.3$) vs.\ Solver-Only Updates ($\alpha=0$) on Geometric Decomposition}, fonttitle=\small\bfseries, breakable]
\small
\textbf{Problem ($q$, $a^\star = 100$):}
The keystone arch is an ancient architectural feature. It is composed of congruent isosceles trapezoids fitted together along the non-parallel sides. The bottom sides of the two end trapezoids are horizontal. In an arch made with $9$ trapezoids, let $x$ be the angle measure in degrees of the larger interior angle of the trapezoid. Find the value of $x$.

\medskip
\textbf{Extractions without Hinter RL ($\alpha=0$, Step 139):}
\begin{itemize}
    \item \textbf{Candidate (\texttt{restatement}, $p_{\mathrm{guide}} = 0/16$):} \texttt{In a symmetrical keystone arch composed of 9 congruent isosceles trapezoids, with the bottom sides of the two end trapezoids horizontal, what is the number of trapezoids on one side of the arch?}
    \item \textbf{Audit Analysis:} Asking for $(9-1)/2 = 4$ merely rephrases a given count from the problem statement and provides no geometric link between the trapezoid leg angles and the arch curvature, leaving the group \allfail ($0/16$).
\end{itemize}

\medskip
\textbf{Extractions with Direct Hinter RL in \ours ($\alpha=0.3$, Steps 139 \& 339):}
\begin{itemize}
    \item \textbf{Step 139 Candidate 1 (\texttt{useful\_subgoal}, $p_{\mathrm{guide}} = 1/16$, unlocked):} \texttt{What is the total angular change required from the vertical axis to the horizontal base of the arch on one side?}
    \item \textbf{Step 139 Candidate 2 (\texttt{useful\_subgoal}, $p_{\mathrm{guide}} = 1/16$, unlocked):} \texttt{What is the sum of the smaller interior angles of the trapezoids that meet at the keystone if there are 9 trapezoids?}
    \item \textbf{Step 339 Candidate (\texttt{method\_setup}, $p_{\mathrm{guide}} = 6/16$, unlocked):} \texttt{How many incremental changes of 2x - 180 degrees occur between consecutive trapezoids, and what total rotation must this sum equal for the arch to close properly?}
\end{itemize}
\textbf{Mechanism:} Direct outcome-based hinter rewards penalize $0/16$ restatements ($-\alpha$) and reinforce questions that isolate the angular deflection across shared non-parallel legs ($+\alpha$), progressively sharpening the hinter's geometric decomposition from step 139 to step 339.
\end{tcolorbox}

\subsection{Why \texorpdfstring{$1/16$}{1/16} Frontier Breakthroughs Warrant Full Hinter Credit}
\label{app:case-study-zpd-reward}

Section~\ref{sec:exp-hinter-ablation} and Figure~\ref{fig:hinter-ablation-reward}c establish that guided pass rate $p_{\mathrm{guide}}$ reflects the residual difficulty of completing the original problem rather than the pedagogical quality of the subgoal.
Table~\ref{tab:case-zpd-contrast} contrasts three $p_{\mathrm{guide}} = 1/16$ frontier breakthroughs—which midpoint-favoring shaping $4p_{\mathrm{guide}}(1-p_{\mathrm{guide}})$ penalizes with a $4.3\times$ reward discount ($0.234\alpha$ vs.\ $1.0\alpha$)—against high-pass-rate ($12/16$--$15/16$) extractions from the same 32K training window (steps 220--270).

\begin{table}[tbp]
\centering
\caption{Representative comparison between low-pass-rate ($p_{\mathrm{guide}} = 1/16$) frontier breakthroughs and high-pass-rate ($p_{\mathrm{guide}} \ge 12/16$) extractions in the 32K stage (steps 220--270). Low $p_{\mathrm{guide}}$ groups frequently reflect crisp intermediate lemmas on multi-step frontier problems, whereas high $p_{\mathrm{guide}}$ groups often arise on near-threshold problems via superficial clarifications or answer proxies.}
\label{tab:case-zpd-contrast}
\resizebox{\textwidth}{!}{%
\begin{tabular}{cc>{\raggedright\arraybackslash}p{4.8cm}>{\raggedright\arraybackslash}p{5.8cm}ccc}
\toprule
\textbf{Regime} & \textbf{Step / $p_{\mathrm{guide}}$} & \textbf{Source Problem Summary ($a^\star$)} & \textbf{Extracted Subgoal ($\hat{z}_{q,k}$)} & \textbf{Audit Category} & \textbf{$4p(1{-}p)$} & \textbf{\ours} \\
\midrule
\multirow{3}{*}{\shortstack{\textbf{Frontier}\\\textbf{Breakthrough}\\($1/16$)}}
 & \shortstack{Step 232\\$1/16$} & Evaluate $\int_0^\infty \frac{\log(1+x)}{(1+x^2)(1+x^3)}\,dx$ \newline ($a^\star = \frac{G}{2} + \frac{\pi}{8}\log 2 - \frac{37\pi^2}{864}$) & \texttt{What is the partial fraction decomposition of $\frac{1}{(1+x^2)(1+x^3)}$?} & \texttt{useful\_subgoal} \newline (Score $3/3$) & $+0.23\alpha$ & $+\alpha$ \\
\cmidrule(lr){2-7}
 & \shortstack{Step 263\\$1/16$} & Smallest $|A|$ s.t.\ $\forall m$, $\exists a\in A, n\ge 1$ with $a^n \equiv m \pmod{100}$ ($a^\star = 41$) & \texttt{What residues modulo 4 can be obtained as powers of an integer, and what residues modulo 25 can be obtained as powers of a unit?} & \texttt{useful\_subgoal} \newline (Score $3/3$) & $+0.23\alpha$ & $+\alpha$ \\
\cmidrule(lr){2-7}
 & \shortstack{Step 269\\$1/16$} & Pairwise GCDs of $5$ integers are $2,3,4,5,6,7,8,p,q,r$; find $\min(p{+}q{+}r)$ ($a^\star = 9$) & \texttt{How can we distribute the exponents of 2 among the five integers to satisfy the GCD conditions for 2, 4, 6, and 8?} & \texttt{useful\_subgoal} \newline (Score $3/3$) & $+0.23\alpha$ & $+\alpha$ \\
\midrule
\multirow{2}{*}{\shortstack{\textbf{High Pass Rate}\\($14/16$)}}
 & \shortstack{Step 259\\$14/16$} & Probability that a random arrangement of ``\texttt{HMMT2005}'' reads ``\texttt{HMMT}'' or ``\texttt{2005}'' left to right ($a^\star = 23/144$) & \texttt{Does "reading" "HMMT" from left to right require the letters to be consecutive, or can there be other characters in between?} & \texttt{restatement} \newline (Score $2/3$) & $+0.44\alpha$ & $+\alpha$ \\
\cmidrule(lr){2-7}
 & \shortstack{Step 267\\$14/16$} & Heaviest weight obtainable using at most two weights from $2, 4, 12$ lb ($a^\star = 16$) & \texttt{What is the sum of the two heaviest single weights?} & \texttt{answer\_proxy} \newline (Score $1/3$) & $+0.44\alpha$ & $+\alpha$ \\
\bottomrule
\end{tabular}%
}
\end{table}

As Table~\ref{tab:case-zpd-contrast} illustrates, on the Catalan-constant integral (Step 232), the modular power-covering problem (Step 263), and the pairwise-GCD extremal problem (Step 269), the hinter formulates textbook mathematical decompositions—partial fractions, Chinese Remainder Theorem splitting modulo $4$ and $25$, and $2$-adic valuation assignment.
Because completing the remaining integration or extremal casework still challenges the solver, only $1/16$ rollouts reach the final answer, yet that single verified trajectory restores a non-zero GRPO learning signal on a previously unsolvable problem.
By assigning a uniform $+\alpha$ across all mixed groups ($0 < p_{\mathrm{guide}} < 1$), \ours gives full credit to these high-value frontier breakthroughs.

\end{document}